\documentclass{article}
\usepackage{iclr2027_conference,times}

\usepackage{amsmath,amsfonts,bm}

\def\eqref#1{equation~\ref{#1}}

\def\1{\bm{1}}

\DeclareMathAlphabet{\mathsfit}{\encodingdefault}{\sfdefault}{m}{sl}
\SetMathAlphabet{\mathsfit}{bold}{\encodingdefault}{\sfdefault}{bx}{n}

\usepackage{hyperref}
\usepackage{url}
\usepackage{graphicx}
\usepackage{booktabs}
\usepackage{amsmath,amssymb}
\usepackage{bbm}
\usepackage{multirow}
\usepackage{booktabs}
\usepackage[table]{xcolor}
\usepackage{pifont}

\usepackage{subcaption}
\newcommand{\hd}[1]{\begin{tabular}{@{}c@{}}#1\end{tabular}}
\definecolor{cFSS}{HTML}{4c646d}
\definecolor{cGF}{HTML}{8A7250}
\definecolor{cINS}{HTML}{5F6CAE}
\definecolor{cM2C}{HTML}{7D5F8E}
\definecolor{cPOS}{HTML}{2F7D4F}
\definecolor{cNEG}{HTML}{B0402A}
\providecolor{cREF}{HTML}{8A867D}
\providecolor{cPOSL}{HTML}{6FAF87}
\newcommand{\ours}{AwSAM}

\iclrfinalcopy

\title{\ours: One-Shot Vocabulary-Free Segmentation of \textbf{A}nything \textbf{w}ith \textbf{SAM}-3}
\author{Deepank Kumar Singh, Anurag Nihal \& Vedhus Hoskere \\
Department of Civil and Environmental Engineering\\
University of Houston\\
\texttt{\{dksingh,anihal,vhoskere\}@uh.edu}}

\begin{document}
\maketitle

\begin{abstract}

Promptable vision foundation models (VFMs) such as SAM-3 can segment targets from text or geometric prompts, but each input creates distinct limitations for domain-specific applications. Text prompts fail for concepts outside the model’s learned semantic space, while geometric prompts incorporating points and boxes require specifying the target in every query image. Few-shot semantic segmentation (FSS) addresses this challenge by specifying a novel category at inference from a small set of annotated support examples. Existing FSS methods largely follow one of two routes: (i) converting support examples into geometric prompts by matching support and query patch features in a frozen VFM, which improves generalization but underperforms on fine-grained targets due to coarse patch features; or (ii) learning an explicit concept representation through meta-learning on base classes, tens of labeled images, or learned text-token conditioning, which improves performance but limits cross-domain generalization. Given these limitations, we revisit FSS and SAM-3 prompt conditioning approaches and ask \emph{whether a single annotated example can be used to define a transferable concept directly, without meta-learning, additional annotated data, or a class name to improve generalization?} In our study, we demonstrate that a frozen SAM-3 can hold such a concept in its prompt space, a shared token sequence into which its text, geometric, and visual-exemplar encoders write. Fitting concept tokens in this space bypasses the text encoder entirely, and thus the language prior that limits generalization. We introduce \ours{}, a vocabulary-free FSS framework that fits a set of concept tokens from a single annotated example by test-time optimization. We further study the contribution of external localization cues by pairing the fitted tokens with point prompts derived from a simple closed-form discriminant on VFM features. \ours{} sets a new state-of-the-art in one-shot vocabulary-free FSS across 12 diverse benchmarks, outperforming the strongest prior method by 11.3~mIoU.

\end{abstract}

\section{Introduction}
\label{sec:intro}
Despite success in fine-grained visual understanding, supervised semantic segmentation models remain fundamentally constrained by the concepts (classes) represented in their training data. Extending a model to new concepts requires additional pixel-level annotation and another round of training, and in specialized domains that annotation requires experts. To reduce this dependence on task-specific supervision, recent approaches built on vision foundation models (VFMs) have explored zero-shot, open-vocabulary, and promptable segmentation such as SAM-3\citep{carion2026sam3}, enabling models to segment previously unseen categories specified at inference time, typically through text prompts or geometric prompts. However, text-prompted segmentation also underperforms on rare or domain-specific concepts underrepresented in the model's learned vocabulary and cross-modal vision-language semantic space. 

Few-shot segmentation (FSS) offers another route for specifying novel concepts at inference time, using a small number of annotated examples rather than relying on a predefined class name or textual description. Classical few-shot segmentation (FSS) methods are trained on the base classes of a dataset, typically by meta-learning~\citep{shaban2017pascal5i}, and degrade under domain shift~\citep{lei2022patnet,cuttano2026insid3}. Other Existing exemplar-based FSS methods largely use these examples for two complementary functions: localizing \emph{where} the target appears and representing \emph{what} the target is. \emph{Feature-matching} methods, which include the in-context FSS methods Matcher~\citep{liu2024matcher}, GF-SAM~\citep{zhang2024gfsam} and INSID3~\citep{cuttano2026insid3}, primarily perform localization by comparing spatial patch features between the support and query images. This enables transfer to novel and out-of-domain targets, but the support must be matched against every query. Moreover, coarse patch features can miss fine-grained details and provide no explicit representation of the target concept. \emph{Prompt-conditioning} methods instead learn a representation of the target concept that directly conditions a pretrained segmentation model. Once learned, this representation can be reused across query images without requiring the support example at inference. Existing approaches, however, typically require prior meta-learning on base classes~\citep{sun2024vrpsam}, tens of labeled images~\citep{ptsam2025}, or textual description in addition to the exemplar~\citep{zhou2026m2c}. The latter reintroduces a semantic prior from SAM-3's pretrained vocabulary, so the target is no longer defined by the exemplar alone, limiting cross-domain generalization to concepts outside the pretrained vocabulary. We therefore ask whether a single annotated image can directly define a reusable, transferable concept representation without prior meta-training, additional target-specific data, or language input.

\begin{figure}
    \centering
    \includegraphics[width=\textwidth]{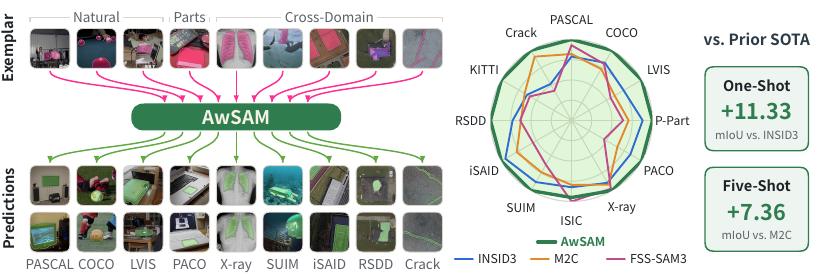}
    \caption{\textbf{One exemplar, any concept.} Given a single support Example, \ours{} segments the same concept in new images across natural, part and cross-domain benchmarks. \ours{} outperforms prior SOTA method across all benchmarks.}
    \label{fig:teaser-radar}
\end{figure}

In this study, we show that a frozen SAM-3 can represent a concept in its native prompt space, which is shared across its text, geometric, and exemplar inputs. We introduce \ours{}, a vocabulary-free FSS framework that fits concept tokens in this space from a single annotated example, bypassing the text encoder and its language prior. We further study the contribution of external localization by pairing the fitted tokens with point prompts generated from a closed-form discriminant on frozen C-RADIOv4~\citep{ranzinger2026cradiov4} features. The support therefore specifies \emph{what} to segment, while the external VFM provides a query-specific cue for \emph{where} it appears, without text supervision, a fixed vocabulary, or a learned support-to-prompt mapping. Our main contributions are:
\begin{itemize}
\item We introduce \ours{}, a vocabulary-free FSS dual-branch framework that fits concept tokens from a single annotated example directly in the native prompt space of a frozen SAM-3 via a concept branch, bypassing the text encoder. We combine these tokens with point prompts generated by a closed-form discriminant on frozen VFM features via a localization branch, explicitly separating \emph{what} to segment from \emph{where} it appears in the query.

\item A controlled study of exemplar, vocabulary, concept prompt, and localization. We evaluate all methods on identical episodes across 12 benchmarks spanning natural objects, object parts, and cross-domain targets. For SAM-3-based methods, we measure the contribution of vocabulary priors for in-distribution and out-of-distribution concepts and perform controlled ablations to isolate the contributions of concept and localization branches.

\item We achieve an 11.33-point improvement in one-shot mIoU over the strongest prior method with a single configuration, and a 7.36-point improvement in five-shot mIoU (Fig.~\ref{fig:teaser-radar}).

\end{itemize}
\section{Related Work}
\label{sec:related}

\paragraph{Prompting SAM with Feature Matching.}

Frozen SAM models rely on geometric prompts, such as points or boxes, to specify \emph{where} a mask should be produced, but these prompts do not explicitly encode \emph{what} concept should be segmented. Few-shot methods built on SAM therefore infer the target from support-query feature correspondence and convert the resulting localization into geometric prompts. PerSAM~\citep{zhang2024persam} builds a support-query similarity map from SAM features and takes its most and least similar locations as positive and negative point prompts. Matcher~\citep{liu2024matcher} instead matches DINOv2~\citep{oquab2024dinov2} features before converting the correspondences into point prompts. GF-SAM~\citep{zhang2024gfsam} groups the matched points with a graph built from the coverage of SAM's masks to obtain more reliable prompts, while PR-MaGIC~\citep{lee2026prmagic} refines the prompts at test time with gradients from SAM's mask decoder. These feature-matching methods rely on estimated coarse correspondences, so matching errors can misplace geometric prompts and cause SAM to segment the surrounding object rather than the intended concept. Other approaches match support and query features without SAM. INSID3~\citep{cuttano2026insid3}, for example, removes positional bias from frozen DINOv3-L~\citep{simeoni2025dinov3} features through SVD, clusters and matches the debiased features, and refines the prediction with a dense CRF~\citep{krahenbuhl2011crf}. However, its localization remains constrained by the spatial resolution of the underlying patch features. More recently, SAM-3~\citep{carion2026sam3} introduced concept prompts, given as short noun phrases or image exemplars, so the model can condition on \emph{what} to segment as well as \emph{where}. FSS-SAM3~\citep{tsai2026fsssam3} exploits this capability by placing the support and query images on a shared canvas and marking the support object with a box prompt. This provides direct concept-aware conditioning, but each added support leaves less resolution for every image on the canvas.

\paragraph{Learned and fitted concept representations.}
A second line of work conditions the segmentation model on a learned or fitted representation of the target concept rather than on spatial correspondence alone. VRP-SAM~\citep{sun2024vrpsam} learns a visual-reference prompt encoder on base classes that converts annotated reference images into prompt embeddings for SAM. SegIC~\citep{meng2024segic} trains a mask decoder conditioned on geometric, visual, and meta instructions extracted from a frozen vision foundation model. SANSA~\citep{cuttano2025sansa} trains lightweight adapters on base classes to make the features of a frozen SAM-2 more semantically aligned for few-shot segmentation. PTSAM~\citep{ptsam2025} learns task-specific prompt parameters for a frozen SAM from as few as sixteen annotated training images. Methods such as RePRI~\citep{boudiaf2021few}, DIaM~\citep{hajimiri2023strong}, CWT~\citep{lu2021simpler} and DGPNet~\citep{johnander2022dense} fit a classifier or a Gaussian process to the support at test time, on features trained on base classes. \ours{} trains no weights, and the closest method to ours is M2C~\citep{zhou2026m2c}. M2C~\citep{zhou2026m2c} optimizes a reusable concept embedding inside a frozen SAM-3, starting from the embedding of a text prompt and refining it on a few labeled images. These methods represent \emph{what} to segment more explicitly, but they obtain that representation through meta-learning or training on external labeled data, optimization over several labeled target images, or a language-derived starting point.

\section{Method}

\subsection{Preliminaries: SAM-3 with Concept}
SAM-3 keeps \emph{what} to segment separate from \emph{where} to segment through a shared prompt space. SAM-3 has three encoders: an image encoder reads the image, a text encoder reads the class name, and a geometry encoder reads points and boxes, including the boxes that mark image exemplars. The image and text encoders operate in a 1024-dimensional space, while the geometry encoder produces prompt features from point or box information and the corresponding image features. The outputs of these encoders are projected into a shared 256-dimensional prompt-token space, which SAM-3 passes to the decoder as a single concatenated sequence without any positional information. The rest of the network receives prompt information through this sequence, without explicitly distinguishing the encoder that produced each token providing a common prompt interface through which tokens from different encoders can condition the decoder. Existing FSS methods reach this space through SAM-3's geometric or text encoders. \ours{} instead conditions tokens directly into this shared projected prompt space, letting the support mask define the concept without text or clicks.

\subsection{Overview of AwSAM}

\begin{figure}
    \centering
    \includegraphics[width=1\linewidth]{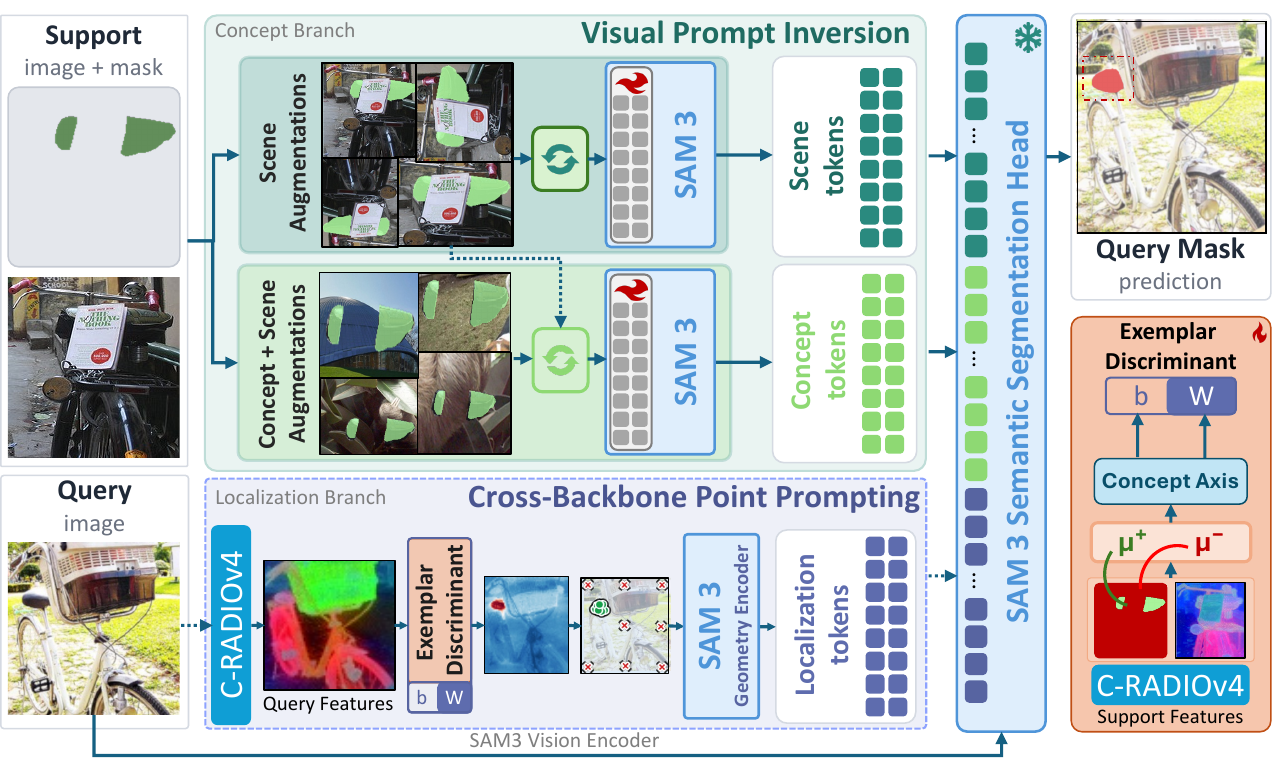}
    \caption{\textbf{Overview of \ours{}.} We perform few-shot segmentation via two complementary branches. The \emph{Concept Branch} fits two sets of prompt tokens through frozen SAM~3 to reproduce the support mask: scene tokens on scene augmentations of the support, and concept tokens on scene augmentations plus composites of the object on unrelated background. The \emph{Localization Branch} fits an exemplar discriminant C-RADIOv4 features, applies it to the query, and encodes the resulting points (+/-) with SAM~3's geometry encoder. The three token sets are concatenated and decoded by SAM~3 for each query image. }

    \label{fig:Architecture}
\end{figure}

We introduce \ours{} with two complementary branches: a Concept Branch that represents \emph{what} to segment and an optional Localization Branch that identifies \emph{where} the target appears in the query (Fig.~\ref{fig:Architecture}). Given a single support image $\mathbf{I}_s$ with mask $M_s$, the Concept Branch obtains a support-derived representation $P_s$ through Visual Prompt Inversion (VPI). VPI keeps SAM-3 frozen and optimizes noise-initialized prompt tokens so that its semantic segmentation head reconstructs the annotated support mask $M_s$. We decompose $P_s = [P_s^{\mathrm{co}}; P_s^{\mathrm{sc}}]$ into concept and scene tokens, which are optimized under complementary augmentation regimes. Scene tokens $P_s^{\mathrm{sc}}$ are fitted on views that preserve the target within its original scene and therefore retain contextual cues associated with the support concept. Concept tokens $P_s^{\mathrm{co}}$ are additionally fitted on views that place the target on unrelated backgrounds, which reduces dependence on scene context and encourages a target concept representation. The Localization Branch complements this representation with query-specific information about \emph{where} the target appears. A closed-form discriminant is fitted to separate the foreground and background C-RADIOv4 features of the support image and then applied to the query image $\mathbf{I}_q$ to identify the likely target and background regions. Positive and negative points sampled from these regions are converted by SAM-3's geometry encoder into localization tokens $L_q$. SAM-3 finally encodes the query image and predicts its mask using $P_s$ and localization tokens $L_q$.

\subsection{Concept Branch: Visual Prompt Inversion}

The Concept Branch learns \emph{what} the support concept is through two complementary augmentation regimes that differ in how they preserve scene context. The scene-view set $\mathcal{V}_{\mathrm{sc}}$ preserves the target within its original surroundings, whereas the concept-view set $\mathcal{V}_{\mathrm{co}}$ extends these views with composites that place the support foreground on unrelated backgrounds. This separation exposes $P_s^{\mathrm{sc}}$ to support-specific context while requiring $P_s^{\mathrm{co}}$ to remain effective when that context changes. We construct the scene-view set $\mathcal{V}_{\mathrm{sc}}$ by applying the same transformation $\tau_v$ to the support image and mask, $(I_v,M_v)=\bigl(\tau_v(I_s),\tau_v(M_s)\bigr)$. These views include the full support image, mask-centered crops under four rotations and one horizontal flip, and wide and tight crops around the support mask. To construct a composite view, we extract the masked foreground from the support image and paste it at a random position and scale onto a randomly selected unlabeled ImageNet image, with $M_v$ given by the corresponding pasted mask. We generate four such composite views, denoted $\mathcal{V}_{\mathrm{comp}}$, and define the concept-view set as  $\mathcal{V}_{\mathrm{co}} = \mathcal{V}_{\mathrm{sc}} \cup \mathcal{V}_{\mathrm{comp}}. $

Using these two view sets, we obtain the scene and concept tokens by optimizing prompt tokens against the corresponding support-view masks while keeping SAM-3 frozen. For each fit, we initialize $P \in \mathbb{R}^{16 \times 256}$ from $\mathcal{N}(0,I)$ and optimize only $P$, with no additional prompts, so that SAM-3 reproduces the corresponding view mask:
\begin{equation}
\mathcal{L}_{\mathrm{VPI}}
=
\mathcal{L}_{\mathrm{Dice}}(\hat{M}_v,M_v)
+
\mathcal{L}_{\mathrm{BCE}}(\hat{M}_v,M_v),
\qquad
\hat{M}_v=f(I_v;P),
\label{eq:vpi}
\end{equation}
where $f$ denotes the frozen SAM-3 segmentation pipeline. We optimize the prompt tokens with Adam optimizer while sampling one view at each step. From the same noise initialization, two optimizations over $\mathcal{V}_{\mathrm{sc}}$ and $\mathcal{V}_{\mathrm{co}}$ produce $P_s^{\mathrm{sc}}$ and $P_s^{\mathrm{co}}$, respectively. We concatenate the two optimized sets of tokens to form $P_s=[\,P_s^{\mathrm{co}};P_s^{\mathrm{sc}}\,]
\in\mathbb{R}^{32\times256}$, and reused across all query images without refitting.

\subsection{Localization Branch: Cross-Backbone Point Prompting}

The Localization Branch identifies \emph{where} the support concept appears in the query by transferring a support-derived \emph{exemplar discriminant} to the query features. Frozen C-RADIOv4 encodes the support and query images, each resized to $1152\times1152$ with patch size 16, into dense $72\times72$ feature grids, where $\mathbf{f}_s(u),\mathbf{f}_q(u)\in\mathbb{R}^{C}$, $C=1152$, is the feature at grid cell $u$. We $\ell_2$-normalize each cell, so the discriminant depends on feature direction rather than magnitude.

With the normalized support features, we max-pool the support mask onto the support feature grid to split its cells into foreground and background sets, pooling each set across supports when multiple examples are given. The set means $\boldsymbol{\mu}_s^{+}$ and $\boldsymbol{\mu}_s^{-}$ define the \emph{concept axis} $\mathbf{a}_s=\boldsymbol{\mu}_s^{+}-\boldsymbol{\mu}_s^{-}$. Centering each set on its own mean gives the within-group covariance $\boldsymbol{\Sigma}_s\in\mathbb{R}^{C\times C}$ over all support features. As in regularized discriminant analysis~\citep{friedman1989regularized}, we shrink $\boldsymbol{\Sigma}_s$ toward a scaled identity with strength $\lambda=0.8$. Applying this inverse to the concept axis gives the weight $\mathbf{w}_s$, which down-weights feature directions that vary strongly within either set. The decision threshold $b_s$ completes the exemplar discriminant in Eq.~\ref{eq:exemplarD}, where $\mathbf{I}_C$ is the $C\times C$ identity matrix.
\begin{equation}
\boldsymbol{\Sigma}_{s,\lambda} =
(1-\lambda)\boldsymbol{\Sigma}_s
+\lambda\frac{\operatorname{tr}(\boldsymbol{\Sigma}_s)}{C}\mathbf{I}_C,
\qquad
\mathbf{w}_s =
\boldsymbol{\Sigma}_{s,\lambda}^{-1}\mathbf{a}_s,
\qquad
b_s =
\frac{1}{2}\mathbf{w}_s^\top
\left(\boldsymbol{\mu}_s^{+}+\boldsymbol{\mu}_s^{-}\right)
\label{eq:exemplarD}
\end{equation}

The discriminant is then transferred to the query unchanged, scoring each query feature as $D_q(u)=\mathbf{w}_s^\top\mathbf{f}_q(u)-b_s$. Cells with $D_q(u)>0$ and $D_q(u)\leq0$ form the positive and negative regions, which localize the support concept on the query grid. Farthest-point sampling then picks up to $K=8$ spatially distributed points per region from cells at least two grid cells inside its boundary. SAM-3's frozen geometry encoder then maps these labeled query coordinates to up to 16 point tokens and appends its learned CLS token, giving up to 17 query-specific localization tokens $L_q$, which spatially guide the segmentation head.

\subsection{Inference}

For query inference, AwSAM combines the Concept and Localization branch outputs, $P_s$ and $L_q$, which provide complementary information about \emph{what} to segment and \emph{where} it appears in the query. For a query image $\mathbf{I}_q$, we concatenate the two prompt sequences as $[P_s;L_q]$ and provide them along with the query image features from SAM-3's vision encoder to the frozen semantic segmentation head, which predicts the query mask. AwSAM-lite follows the same inference procedure but uses only the concept representation $P_s$, without localization tokens $L_q$.

\section{Experiments}

We evaluate \ours{} for vocabulary-free one-shot and five-shot segmentation across 12 benchmarks, and analyze the contributions of the localization and concept branches and the effect of text prompts on in-distribution and out-of-distribution concepts. Each episode contains a query image and either one or five annotated support image-mask pairs of the same target concept.

\paragraph{Benchmarks and Baselines.}
The benchmarks span natural images, object parts, and cross-domain scenes. Natural-image benchmarks are COCO-20$^i$ (80 classes, 4 folds), PASCAL-5$^i$ (20, 4), KITTI (19), and LVIS-92$^i$ (920, 10) \citep{nguyen2019coco20i,shaban2017pascal5i,geiger2012kitti,gupta2019lvis}. Object-part benchmarks are PASCAL-Part (56 parts, 4 folds) and PACO-Part (303, 4) \citep{chen2014pascalpart,ramanathan2023paco}. Cross-domain benchmarks are Chest X-ray (lung fields), ISIC-2018 (3 lesion classes), SUIM (7 underwater classes), iSAID (15 remote-sensing classes, 3 folds), RSDD (7 roof-defect classes), and OmniCrack, which contains 16 crack datasets treated as separate single-class folds \citep{candemir2014xray,codella2019isic,islam2020suim,zamir2019isaid,roofdamagepaper,benz2024omnicrack}. We compare with PerSAM and PerSAM-F~\citep{zhang2024persam}, Matcher~\citep{liu2024matcher}, GF-SAM~\citep{zhang2024gfsam}, PR-MaGIC~\citep{lee2026prmagic}, INSID3~\citep{cuttano2026insid3}, M2C~\citep{zhou2026m2c}, and FSS-SAM3~\citep{tsai2026fsssam3} using their released code and published benchmark-specific settings. We also re-run SANSA~\citep{cuttano2025sansa} and SegIC~\citep{meng2024segic} from their public weights with visual prompts only.

\paragraph{Evaluation Metric and Protocol.}
We report mean intersection-over-union (mIoU), accumulating intersections and unions over episodes for each class before averaging across classes and folds. All methods are evaluated on the same fixed episodes and random seed and receive only the support image(s) and mask(s), without class names or text descriptions. For text-capable baselines, M2C uses SAM-3's default ``visual'' prompt and FSS-SAM3 is evaluated without text, avoiding additional supervision unavailable to the other methods. Text-conditioned comparisons, including AwSAM, are reported separately in Sec.\ref{classnamevsexemplar}. Additional details are available in supplementary.

\paragraph{Implementation Details.}
We use frozen SAM-3 at $1008\times1008$ as the segmenter and frozen C-RADIO-v4 (SO400M) at $1152\times1152$ as the localization backbone. The scene and concept branches each optimize 16 noise-initialized tokens for 100 Adam steps with learning rate $0.05$. For localization, we set $\lambda=0.8$ and sample eight positive and eight negative point prompts. The same configuration is used across all benchmarks without dataset-specific tuning. All experiments run on a single NVIDIA L40S GPU.

\subsection{Main Results}

\paragraph{One- and five-shot results.}
\ours{} is the only method that leads consistently across domains, at both one and five shots (Table~\ref{tab:main}). At one shot, it outperforms INSID3, the strongest prior, on all twelve benchmarks by 11.33 mIoU on average and beats the best prior of each benchmark on eleven, trailing only FSS-SAM3 on ISIC. The priors instead split by regime, so the best prior changes across benchmarks (INSID3 on five, FSS-SAM3 on three, GF-SAM and M2C on two each). The SAM-3-based FSS-SAM3 is best on PASCAL-5$^i$ but reaches only 20.63 on PACO-Part, whereas the feature-matching INSID3 leads on both part benchmarks while trailing FSS-SAM3 by 12.09 on PASCAL-5$^i$ and M2C by 12.92 on Crack. \ours{}, which pairs a fitted concept with feature-based localization, leads in both regimes. At one shot, its margin widens with target concept complexity on natural images, from 6.22 on PASCAL-5$^i$ to 17.16 on KITTI, and is smallest on large, centered targets such as X-ray (2.51). Even without localization, \ours{}-lite exceeds the strongest prior by 8.48 mIoU. With five shots, M2C gains the most (+15.26) and becomes the strongest prior, yet \ours{} still outperforms it on all twelve benchmarks by 7.36 mIoU, leads the best prior on eleven, and cuts its ISIC deficit from 3.32 to 0.91. One-shot \ours{} already exceeds every five-shot prior except M2C, which it trails by only 0.93 mIoU. SANSA reaches 51.10 at one shot and 57.16 at five, and SegIC 41.36 at one shot. Each leads \ours{} only on COCO-20$^i$, whose classes are in its training data. On the other benchmarks \ours{} leads, by 19.90 on RSDD and 19.61 on OmniCrack over SANSA.

\begin{figure}[t]
\centering
\includegraphics[width=\linewidth]{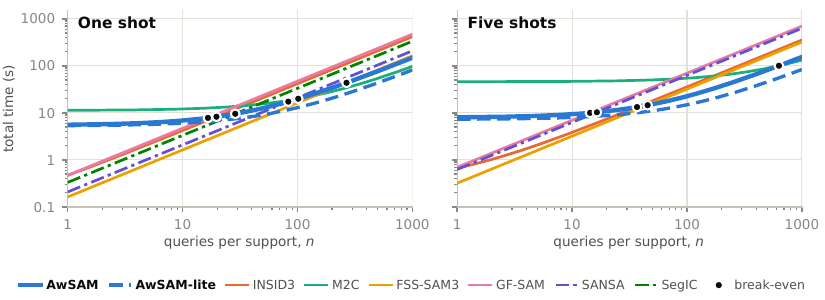}
\caption{\textbf{Total time against queries per support.} Dots mark the break-even points with \ours{}.}
\label{fig:cost-queries}
\end{figure}

\ours{} requires a one-time test-time optimization per support, which the per-query inference time (143~ms) does not include. Figure~\ref{fig:cost-queries} reports the total time for one support and $n$ queries. At one shot, \ours{} needs 5.60~s (5.5~s of optimization) at $n=1$, the setting of every reported mIoU, against 0.47~s for INSID3. The break-even point with INSID3 is 20 queries (37 at five shots). Against M2C, \ours{} needs less total time.

\begin{table}[t]
\providecolor{cSAN}{HTML}{863359}
\newcommand{\blsh}{\cellcolor{black!8}}%
\centering
\scriptsize
\setlength{\tabcolsep}{1.5pt}
\renewcommand{\arraystretch}{1.10}
\begin{tabular}{@{}cl cccc cc cccccc @{\hspace{6pt}} r@{}}
\toprule
 & & \multicolumn{4}{c}{\textit{\textbf{Natural}}} & \multicolumn{2}{c}{\textit{\textbf{Part}}} & \multicolumn{6}{c}{\textit{\textbf{Cross-domain}}} & \\
\cmidrule(lr){3-6}\cmidrule(lr){7-8}\cmidrule(lr){9-14}
 & Method & \hd{PASCAL 5$^i$} & \hd{COCO 20$^i$} & \hd{LVIS 92$^i$} & \hd{KITTI} & \hd{PASCAL} & \hd{PACO} & \hd{X-ray} & \hd{ISIC} & \hd{SUIM} & \hd{iSAID} & \hd{RSDD} & \hd{Crack} & Mean \\
\midrule
\multirow{16}{*}[-6.2pt]{\rotatebox{90}{\textit{\textbf{One-shot}}}} & PerSAM & 49.21 & 22.02 & 11.65 & 16.18 & 31.64 & 20.35 & 32.83 & 22.01 & 28.55 & 20.34 & 18.16 & 2.94 & 22.99 \\
 & PerSAM-F & 47.43 & 22.66 & 12.43 & 14.05 & 30.63 & 20.17 & 43.47 & 22.20 & 28.25 & 20.56 & 20.04 & 2.35 & 23.69 \\
 & PR-MaGIC & 65.39 & 44.80 & 24.05 & 19.86 & 42.82 & 30.34 & 76.42 & 39.90 & 40.69 & 33.62 & 28.44 & 9.33 & 37.97 \\
 & Matcher & 67.90 & 51.85 & 32.65 & 19.53 & 45.14 & 33.47 & 72.70 & 38.88 & 39.27 & 33.14 & 24.65 & 6.89 & 38.84 \\
 & SegIC & 86.64$^{\ast}$ & 70.83$^{\ast}$ & 39.97$^{\ast}$ & 36.51 & 39.83 & 25.92 & 30.80 & 27.51 & 61.18 & 46.80 & 24.92 & 5.39 & 41.36 \\
 & \textcolor{cGF}{GF-SAM} & \textcolor{cGF}{71.81} & \textcolor{cGF}{\underline{58.49}} & \textcolor{cGF}{35.05} & \textcolor{cGF}{27.99} & \textcolor{cGF}{46.12} & \textcolor{cGF}{36.01} & \textcolor{cGF}{54.47} & \textcolor{cGF}{48.87} & \textcolor{cGF}{\underline{55.20}} & \textcolor{cGF}{48.54} & \textcolor{cGF}{25.51} & \textcolor{cGF}{12.70} & \textcolor{cGF}{43.40} \\
 & \textcolor{cFSS}{FSS-SAM3} & \textcolor{cFSS}{\underline{80.57}} & \textcolor{cFSS}{55.53} & \textcolor{cFSS}{31.25} & \textcolor{cFSS}{30.74} & \textcolor{cFSS}{36.48} & \textcolor{cFSS}{20.63} & \textcolor{cFSS}{\underline{87.90}} & \textcolor{cFSS}{\textbf{{68.08}}} & \textcolor{cFSS}{39.29} & \textcolor{cFSS}{30.20} & \textcolor{cFSS}{29.63} & \textcolor{cFSS}{14.00} & \textcolor{cFSS}{43.69} \\
 & \textcolor{cM2C}{M2C} & \textcolor{cM2C}{71.21} & \textcolor{cM2C}{50.59} & \textcolor{cM2C}{34.43} & \textcolor{cM2C}{\underline{34.58}} & \textcolor{cM2C}{40.33} & \textcolor{cM2C}{29.05} & \textcolor{cM2C}{82.82} & \textcolor{cM2C}{54.13} & \textcolor{cM2C}{45.98} & \textcolor{cM2C}{43.00} & \textcolor{cM2C}{29.19} & \textcolor{cM2C}{\underline{30.11}} & \textcolor{cM2C}{45.45} \\
 & \textcolor{cINS}{INSID3} & \textcolor{cINS}{68.48} & \textcolor{cINS}{56.74} & \textcolor{cINS}{\underline{41.62}} & \textcolor{cINS}{32.81} & \textcolor{cINS}{\underline{50.23}} & \textcolor{cINS}{\underline{37.25}} & \textcolor{cINS}{80.36} & \textcolor{cINS}{56.12} & \textcolor{cINS}{54.62} & \textcolor{cINS}{\underline{51.95}} & \textcolor{cINS}{\underline{33.97}} & \textcolor{cINS}{17.19} & \textcolor{cINS}{\underline{48.45}} \\
 & \textcolor{cSAN}{SANSA} & \textcolor{cSAN}{86.67}$^{\ast}$ & \textcolor{cSAN}{75.63}$^{\ast}$ & \textcolor{cSAN}{50.39}$^{\ast}$ & \textcolor{cSAN}{48.11} & \textcolor{cSAN}{50.09} & \textcolor{cSAN}{42.13}$^{\ast}$ & \textcolor{cSAN}{84.87} & \textcolor{cSAN}{42.44} & \textcolor{cSAN}{52.88} & \textcolor{cSAN}{39.68} & \textcolor{cSAN}{26.82} & \textcolor{cSAN}{13.49} & \textcolor{cSAN}{51.10} \\
\cmidrule(l){2-15}
 & \blsh Points (SAM-3) & \blsh 60.92 & \blsh 38.32 & \blsh 21.54 & \blsh 25.07 & \blsh 45.54 & \blsh 29.12 & \blsh 88.13 & \blsh 49.39 & \blsh 45.85 & \blsh 42.88 & \blsh 32.72 & \blsh 11.89 & \blsh 40.95 \\
 & \blsh Points (DINOv3-L) & \blsh 69.63 & \blsh 50.61 & \blsh 37.42 & \blsh 30.58 & \blsh 47.81 & \blsh 33.76 & \blsh 84.85 & \blsh 39.64 & \blsh 55.09 & \blsh 46.91 & \blsh 33.67 & \blsh 15.29 & \blsh 45.44 \\
 & \textcolor{cPOSL}{AwSAM-lite} & \textcolor{cPOSL}{87.97} & \textcolor{cPOSL}{66.12} & \textcolor{cPOSL}{47.59} & \textcolor{cPOSL}{49.51} & \textcolor{cPOSL}{50.67} & \textcolor{cPOSL}{36.33} & \textcolor{cPOSL}{89.40} & \textcolor{cPOSL}{66.11} & \textcolor{cPOSL}{61.21} & \textcolor{cPOSL}{51.47} & \textcolor{cPOSL}{44.70} & \textcolor{cPOSL}{32.04} & \textcolor{cPOSL}{56.93} \\
 & \textcolor{cPOS}{\textbf{AwSAM}} & \textcolor{cPOS}{\textbf{86.79}} & \textcolor{cPOS}{\textbf{68.95}} & \textcolor{cPOS}{\textbf{56.03}} & \textcolor{cPOS}{\textbf{51.74}} & \textcolor{cPOS}{\textbf{57.17}} & \textcolor{cPOS}{\textbf{44.40}} & \textcolor{cPOS}{\textbf{90.42}} & \underline{64.76} & \textcolor{cPOS}{\textbf{62.18}} & \textcolor{cPOS}{\textbf{55.08}} & \textcolor{cPOS}{\textbf{46.72}} & \textcolor{cPOS}{\textbf{33.10}} & \textcolor{cPOS}{\textbf{59.78}}\\
\cmidrule(l){2-15}
 & \textit{$\Delta$ vs.\ best prior} & \textcolor{cFSS}{\textbf{+6.22}} & \textcolor{cGF}{\textbf{+10.45}} & \textcolor{cINS}{\textbf{+14.41}} & \textcolor{cM2C}{\textbf{+17.16}} & \textcolor{cINS}{\textbf{+6.94}} & \textcolor{cINS}{\textbf{+7.15}} & \textcolor{cFSS}{\textbf{+2.51}} & \textcolor{cNEG}{\textbf{-3.32}} & \textcolor{cGF}{\textbf{+6.98}} & \textcolor{cINS}{\textbf{+3.12}} & \textcolor{cINS}{\textbf{+12.75}} & \textcolor{cM2C}{\textbf{+2.99}} & \textcolor{cPOS}{\textbf{+7.28}} \\
 & \textit{$\Delta$ vs.\ INSID3} & \textcolor{cPOS}{\textbf{+18.31}} & \textcolor{cPOS}{\textbf{+12.20}} & \textcolor{cPOS}{\textbf{+14.41}} & \textcolor{cPOS}{\textbf{+18.94}} & \textcolor{cPOS}{\textbf{+6.94}} & \textcolor{cPOS}{\textbf{+7.15}} & \textcolor{cPOS}{\textbf{+10.05}} & \textcolor{cPOS}{\textbf{+8.64}} & \textcolor{cPOS}{\textbf{+7.56}} & \textcolor{cPOS}{\textbf{+3.12}} & \textcolor{cPOS}{\textbf{+12.75}} & \textcolor{cPOS}{\textbf{+15.92}} & \textcolor{cPOS}{\textbf{+11.33}} \\
\midrule
\midrule
\multirow{11}{*}[-6.2pt]{\rotatebox{90}{\textit{\textbf{Five-shot}}}} & \textcolor{cGF}{GF-SAM} & \textcolor{cGF}{82.29} & \textcolor{cGF}{67.00} & \textcolor{cGF}{44.39} & \textcolor{cGF}{37.70} & \textcolor{cGF}{53.85} & \textcolor{cGF}{41.02} & \textcolor{cGF}{53.11} & \textcolor{cGF}{59.03} & \textcolor{cGF}{61.93} & \textcolor{cGF}{54.91} & \textcolor{cGF}{25.50} & \textcolor{cGF}{14.48} & \textcolor{cGF}{49.60} \\
 & \textcolor{cFSS}{FSS-SAM3} & \textcolor{cFSS}{\underline{87.06}} & \textcolor{cFSS}{\underline{68.99}} & \textcolor{cFSS}{47.07} & \textcolor{cFSS}{42.63} & \textcolor{cFSS}{56.32} & \textcolor{cFSS}{38.37} & \textcolor{cFSS}{71.96} & \textcolor{cFSS}{\textbf{75.06}} & \textcolor{cFSS}{56.93} & \textcolor{cFSS}{45.20} & \textcolor{cFSS}{37.30} & \textcolor{cFSS}{20.89} & \textcolor{cFSS}{53.98} \\
 & \textcolor{cINS}{INSID3} & \textcolor{cINS}{80.04} & \textcolor{cINS}{64.66} & \textcolor{cINS}{45.89} & \textcolor{cINS}{41.24} & \textcolor{cINS}{58.92} & \textcolor{cINS}{44.86} & \textcolor{cINS}{78.90} & \textcolor{cINS}{66.12} & \textcolor{cINS}{\underline{63.22}} & \textcolor{cINS}{\underline{58.33}} & \textcolor{cINS}{35.74} & \textcolor{cINS}{18.06} & \textcolor{cINS}{54.66} \\
 & \textcolor{cSAN}{SANSA} & \textcolor{cSAN}{88.29}$^{\ast}$ & \textcolor{cSAN}{78.45}$^{\ast}$ & \textcolor{cSAN}{59.14}$^{\ast}$ & \textcolor{cSAN}{59.20} & \textcolor{cSAN}{57.24} & \textcolor{cSAN}{49.85}$^{\ast}$ & \textcolor{cSAN}{85.20} & \textcolor{cSAN}{49.88} & \textcolor{cSAN}{61.29} & \textcolor{cSAN}{48.76} & \textcolor{cSAN}{31.55} & \textcolor{cSAN}{17.01} & \textcolor{cSAN}{57.16} \\
 & \textcolor{cM2C}{M2C} & \textcolor{cM2C}{83.35} & \textcolor{cM2C}{65.59} & \textcolor{cM2C}{\underline{54.94}} & \textcolor{cM2C}{\underline{59.37}} & \textcolor{cM2C}{\underline{61.35}} & \textcolor{cM2C}{\underline{46.31}} & \textcolor{cM2C}{\underline{87.97}} & \textcolor{cM2C}{70.60} & \textcolor{cM2C}{60.80} & \textcolor{cM2C}{57.94} & \textcolor{cM2C}{\underline{47.30}} & \textcolor{cM2C}{\underline{33.03}} & \textcolor{cM2C}{\underline{60.71}} \\
\cmidrule(l){2-15}
 & \blsh Points (SAM-3) & \blsh 74.02 & \blsh 53.70 & \blsh 29.30 & \blsh 31.47 & \blsh 52.33 & \blsh 36.63 & \blsh 87.93 & \blsh 59.50 & \blsh 59.47 & \blsh 53.50 & \blsh 38.13 & \blsh 17.83 & \blsh 49.48 \\
 & \blsh Points (DINOv3-L) & \blsh 83.38 & \blsh 62.93 & \blsh 44.21 & \blsh 40.89 & \blsh 53.94 & \blsh 39.53 & \blsh 87.55 & \blsh 43.10 & \blsh 65.48 & \blsh 56.86 & \blsh 38.05 & \blsh 16.08 & \blsh 52.67 \\
 & \textcolor{cPOSL}{AwSAM-lite} & \textcolor{cPOSL}{91.87} & \textcolor{cPOSL}{73.96} & \textcolor{cPOSL}{60.43} & \textcolor{cPOSL}{60.39} & \textcolor{cPOSL}{60.63} & \textcolor{cPOSL}{47.67} & \textcolor{cPOSL}{91.09} & \textcolor{cPOSL}{76.32} & \textcolor{cPOSL}{70.35} & \textcolor{cPOSL}{63.09} & \textcolor{cPOSL}{51.86} & \textcolor{cPOSL}{38.41} & \textcolor{cPOSL}{65.51} \\
 & \textcolor{cPOS}{\textbf{AwSAM}} & \textcolor{cPOS}{\textbf{90.45}} & \textcolor{cPOS}{\textbf{75.67}} & \textcolor{cPOS}{\textbf{65.71}} & \textcolor{cPOS}{\textbf{64.51}} & \textcolor{cPOS}{\textbf{65.38}} & \textcolor{cPOS}{\textbf{54.16}} & \textcolor{cPOS}{\textbf{91.62}} & \underline{74.15} & \textcolor{cPOS}{\textbf{72.77}} & \textcolor{cPOS}{\textbf{67.23}} & \textcolor{cPOS}{\textbf{55.39}} & \textcolor{cPOS}{\textbf{39.85}} & \textcolor{cPOS}{\textbf{68.07}} \\
\cmidrule(l){2-15}
 & \textit{$\Delta$ vs.\ best prior} & \textcolor{cFSS}{\textbf{+3.39}} & \textcolor{cFSS}{\textbf{+6.68}} & \textcolor{cM2C}{\textbf{+10.77}} & \textcolor{cM2C}{\textbf{+5.14}} & \textcolor{cM2C}{\textbf{+4.03}} & \textcolor{cM2C}{\textbf{+7.86}} & \textcolor{cM2C}{\textbf{+3.65}} & \textcolor{cNEG}{\textbf{-0.91}} & \textcolor{cINS}{\textbf{+9.55}} & \textcolor{cINS}{\textbf{+8.90}} & \textcolor{cM2C}{\textbf{+8.10}} & \textcolor{cM2C}{\textbf{+6.82}} & \textcolor{cPOS}{\textbf{+6.16}} \\
 & \textit{$\Delta$ vs.\ M2C} & \textcolor{cPOS}{\textbf{+7.10}} & \textcolor{cPOS}{\textbf{+10.08}} & \textcolor{cPOS}{\textbf{+10.77}} & \textcolor{cPOS}{\textbf{+5.14}} & \textcolor{cPOS}{\textbf{+4.03}} & \textcolor{cPOS}{\textbf{+7.86}} & \textcolor{cPOS}{\textbf{+3.65}} & \textcolor{cPOS}{\textbf{+3.55}} & \textcolor{cPOS}{\textbf{+11.97}} & \textcolor{cPOS}{\textbf{+9.29}} & \textcolor{cPOS}{\textbf{+8.10}} & \textcolor{cPOS}{\textbf{+6.82}} & \textcolor{cPOS}{\textbf{+7.36}} \\
\bottomrule
\end{tabular}
\caption{\textbf{One-shot and five-shot mean IoU (\%, $\uparrow$)} across twelve benchmarks; \textbf{bold} best and \underline{underline} second best, with \ours{}-lite and the shaded rows shown but not ranked. Shaded rows: \ours{} with points only (matching on the named frozen encoder, no fitted concept prompt), the like-for-like baseline for the feature-matching priors. $^{\ast}$ indicates the model was trained on the corresponding train split of the dataset and not ranked.}
\label{tab:main}
\end{table}

\begin{figure}
    \centering
    \includegraphics[width=0.9\textwidth]{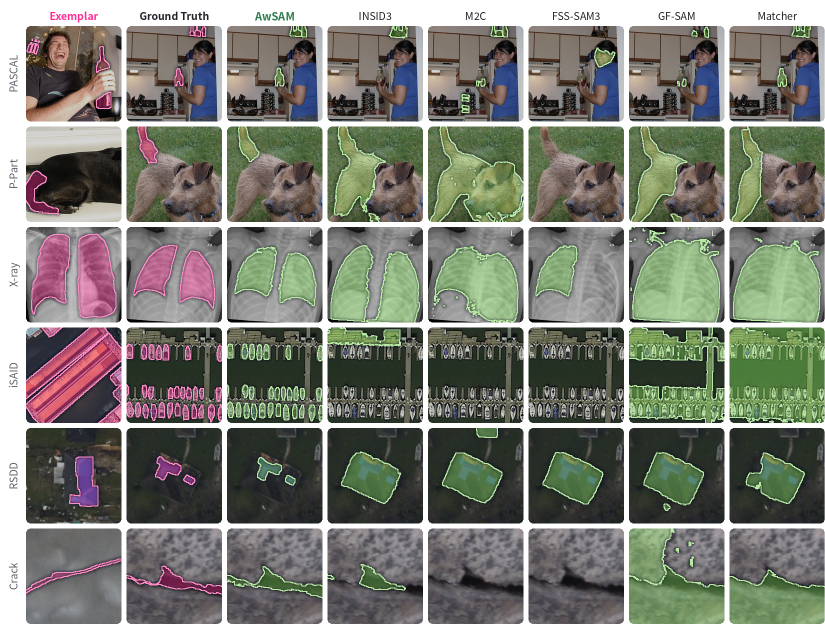}
    \caption{\textbf{Qualitative one-shot results.} Exemplar and ground truth in pink, predictions in green. \ours{} isolates the annotated target, including parts and thin structures, where the priors struggle.}
    \label{fig:qualitative}
\end{figure}

\paragraph{Parts, and Cross-domain.}
Part-level benchmarks evaluate fine-grained, non-salient targets within larger objects, exposing a limitation of SAM-based FSS methods that rely on sparse point prompts to specify the target. FSS-SAM3 reaches only 20.63 on PACO-Part, while localization-based INSID3 performs substantially better by identifying targets from feature clusters. \ours{} further improves over INSID3 by 6.94 on PASCAL-Part and 7.15 on PACO-Part, while also outperforming \textit{AwSAM-Lite}, which uses only the concept branch. These gains highlight the value of combining concept branch with localization branch to identify the target part within its surrounding object.

The six cross-domain benchmarks reveal three regimes. For large, centered targets (Chest X-ray, ISIC), support and query images are highly similar, leaving limited room for improvement. On ISIC the added localization cue lowers mIoU by 1.35, with oracle points drawn from the query's ground truth it raises it by 4.51, so the loss comes from point quality (supplementary). FSS-SAM3 leads on ISIC, the only benchmark where \ours{} trails. Notably, FSS-SAM3 outperforms the other prior methods only on the three benchmarks whose support and query images are most similar (Chest X-ray, ISIC and PASCAL-5$^i$), consistent with its shared canvas, which lets SAM~3 compare the two images directly. However, \ours{} still improves over INSID3 by 8.64 points. For scene-level targets, \ours{} gains 6.98 on SUIM and 3.12 on iSAID over the best prior method. For fine-grained or small targets, \ours{} leads by 12.75 on RSDD, where both SAM-based and localization-based methods struggle. On OmniCrack, localization methods such as INSID3 are limited by coarse patch-level features when segmenting thin cracks, highlighting the benefit of combining concept representation with query-specific localization.

\paragraph{Qualitative results.}
Figure~\ref{fig:qualitative} compares one-shot predictions across methods. On PASCAL, the small bottle in a cluttered kitchen is missed or only partially recovered by the priors, while \ours{} captures its full extent. Rows 2 and 5 show the part-level challenge: when the exemplar marks a dog’s tail or a tarp covering part of a damaged roof, the priors segment the entire object or extended target region, whereas \ours{} isolates the annotated region. Other cross-domain examples reveal a similar limitation: on Chest X-ray, the priors either recover only one lung field or leak into the ribcage. On iSAID, most priors fail or segment the dock instead of the individual boats. On the thin crack, insufficient reliable correspondences produce fragmented or empty predictions, while \ours{} follows the target across its full extent. Across all six examples, \ours{} recovers the target, consistent with its fitted prompt encoding the concept itself rather than relying on sparse coordinates or feature similarity.

\subsection{Contributions of the Concept and Localization Branches}
Table~\ref{tab:contrib} isolates the two branches of \ours{}. In both one-shot and five-shot setting, removing the concept branch reduces mean IoU by $13.70$ and $14.71$ points, whereas removing query-specific localization reduces it by $2.85$ and $2.57$ points. Thus, visual prompt inversion provides the primary support-defined representation of \emph{what} to segment, while the localization branch supplies complementary query-specific evidence of \emph{where} it appears. The concept branch improves every benchmark, while localization improves 10 of 12 benchmarks except PASCAL-5$^i$ and ISIC, where concept-only prompting is slightly stronger.

\paragraph{Points only.}
The points-only rows of Table~\ref{tab:contrib} use the Localization Branch with no fitted tokens, the closest analog of the feature-matching priors. No encoder matches INSID3 on the mean: points alone reach 46.07 with C-RADIOv4, 45.44 with DINOv3-L and 40.95 with SAM-3's trunk at one shot, against 48.45. The lead of \ours{} therefore comes from the fitted tokens, and \ours{}-lite, which uses no second encoder, leads INSID3 by 8.48.

\begin{table}[t]
\centering
\scriptsize
\setlength{\tabcolsep}{1.75pt}
\begin{tabular}{@{}c l cccc cc cccccc @{\hspace{6pt}} r@{}}
\toprule
 & & \multicolumn{4}{c}{\textit{\textbf{Natural}}} & \multicolumn{2}{c}{\textit{\textbf{Part}}} & \multicolumn{6}{c}{\textit{\textbf{Cross-domain}}} & \\
\cmidrule(lr){3-6}\cmidrule(lr){7-8}\cmidrule(lr){9-14}
 & Method & \hd{PASCAL 5$^i$} & \hd{COCO 20$^i$} & \hd{LVIS 92$^i$} & \hd{KITTI} & \hd{PASCAL} & \hd{PACO} & \hd{X-ray} & \hd{ISIC} & \hd{SUIM} & \hd{iSAID} & \hd{RSDD} & \hd{Crack} & Mean \\
\midrule
\multirow{8}{*}{\rotatebox[origin=c]{90}{\textit{\textbf{One-shot}}}} & \textcolor{cPOS}{\textbf{AwSAM}} & \textcolor{cPOS}{86.79} & \textcolor{cPOS}{68.95} & \textcolor{cPOS}{56.03} & \textcolor{cPOS}{51.74} & \textcolor{cPOS}{57.17} & \textcolor{cPOS}{44.40} & \textcolor{cPOS}{90.42} & \textcolor{cPOS}{64.76} & \textcolor{cPOS}{62.18} & \textcolor{cPOS}{55.08} & \textcolor{cPOS}{46.72} & \textcolor{cPOS}{33.10} & \textcolor{cPOS}{\textbf{59.78}} \\
 & \quad Only Points & 72.05 & 51.32 & 39.05 & 32.61 & 49.35 & 34.28 & 84.88 & 38.11 & 53.05 & 49.23 & 36.16 & 12.80 & 46.07 \\
 & \quad\quad DINOv3-L & 69.63 & 50.61 & 37.42 & 30.58 & 47.81 & 33.76 & 84.85 & 39.64 & 55.09 & 46.91 & 33.67 & 15.29 & 45.44 \\
 & \quad\quad SAM-3 trunk & 60.92 & 38.32 & 21.54 & 25.07 & 45.54 & 29.12 & 88.13 & 49.39 & 45.85 & 42.88 & 32.72 & 11.89 & 40.95 \\
 & \quad \textcolor{cINS}{INSID3} & \textcolor{cINS}{68.48} & \textcolor{cINS}{56.74} & \textcolor{cINS}{41.62} & \textcolor{cINS}{32.81} & \textcolor{cINS}{50.23} & \textcolor{cINS}{37.25} & \textcolor{cINS}{80.36} & \textcolor{cINS}{56.12} & \textcolor{cINS}{54.62} & \textcolor{cINS}{51.95} & \textcolor{cINS}{33.97} & \textcolor{cINS}{17.19} & \textcolor{cINS}{48.45} \\
 & \quad Only Concept & 87.97 & 66.12 & 47.59 & 49.51 & 50.67 & 36.33 & 89.40 & 66.11 & 61.21 & 51.47 & 44.70 & 32.04 & 56.93 \\
 & \textit{$\Delta_{\text{points}}$} & \textcolor{cNEG}{\textbf{-1.18}} & \textcolor{cPOS}{\textbf{+2.83}} & \textcolor{cPOS}{\textbf{+8.44}} & \textcolor{cPOS}{\textbf{+2.23}} & \textcolor{cPOS}{\textbf{+6.50}} & \textcolor{cPOS}{\textbf{+8.07}} & \textcolor{cPOS}{\textbf{+1.02}} & \textcolor{cNEG}{\textbf{-1.35}} & \textcolor{cPOS}{\textbf{+0.96}} & \textcolor{cPOS}{\textbf{+3.61}} & \textcolor{cPOS}{\textbf{+2.02}} & \textcolor{cPOS}{\textbf{+1.07}} & \textcolor{cPOS}{\textbf{+2.85}} \\
 & \textit{$\Delta_{\text{concept}}$} & \textcolor{cPOS}{\textbf{+14.74}} & \textcolor{cPOS}{\textbf{+17.63}} & \textcolor{cPOS}{\textbf{+16.98}} & \textcolor{cPOS}{\textbf{+19.13}} & \textcolor{cPOS}{\textbf{+7.82}} & \textcolor{cPOS}{\textbf{+10.12}} & \textcolor{cPOS}{\textbf{+5.53}} & \textcolor{cPOS}{\textbf{+26.66}} & \textcolor{cPOS}{\textbf{+9.12}} & \textcolor{cPOS}{\textbf{+5.85}} & \textcolor{cPOS}{\textbf{+10.56}} & \textcolor{cPOS}{\textbf{+20.31}} & \textcolor{cPOS}{\textbf{+13.70}} \\
\midrule
\multirow{8}{*}{\rotatebox[origin=c]{90}{\textit{\textbf{Five-shot}}}} & \textcolor{cPOS}{\textbf{AwSAM}} & \textcolor{cPOS}{90.45} & \textcolor{cPOS}{75.67} & \textcolor{cPOS}{65.71} & \textcolor{cPOS}{64.51} & \textcolor{cPOS}{65.38} & \textcolor{cPOS}{54.16} & \textcolor{cPOS}{91.62} & \textcolor{cPOS}{74.15} & \textcolor{cPOS}{72.77} & \textcolor{cPOS}{67.23} & \textcolor{cPOS}{55.39} & \textcolor{cPOS}{39.85} & \textcolor{cPOS}{\textbf{68.07}} \\
 & \quad Only Points & 84.11 & 64.04 & 44.79 & 40.49 & 55.48 & 40.55 & 86.50 & 41.84 & 65.91 & 59.03 & 40.71 & 16.95 & 53.37 \\
 & \quad\quad DINOv3-L & 83.38 & 62.93 & 44.21 & 40.89 & 53.94 & 39.53 & 87.55 & 43.10 & 65.48 & 56.86 & 38.05 & 16.08 & 52.67 \\
 & \quad\quad SAM-3 trunk & 74.02 & 53.70 & 29.30 & 31.47 & 52.33 & 36.63 & 87.93 & 59.50 & 59.47 & 53.50 & 38.13 & 17.83 & 49.48 \\
 & \quad \textcolor{cINS}{INSID3} & \textcolor{cINS}{80.04} & \textcolor{cINS}{64.66} & \textcolor{cINS}{45.89} & \textcolor{cINS}{41.24} & \textcolor{cINS}{58.92} & \textcolor{cINS}{44.86} & \textcolor{cINS}{78.90} & \textcolor{cINS}{66.12} & \textcolor{cINS}{63.22} & \textcolor{cINS}{58.33} & \textcolor{cINS}{35.74} & \textcolor{cINS}{18.06} & \textcolor{cINS}{54.66} \\
 & \quad Only Concept & 91.87 & 73.96 & 60.43 & 60.39 & 60.63 & 47.67 & 91.09 & 76.32 & 70.35 & 63.09 & 51.86 & 38.41 & 65.51 \\
 & \textit{$\Delta_{\text{points}}$} & \textcolor{cNEG}{\textbf{-1.41}} & \textcolor{cPOS}{\textbf{+1.71}} & \textcolor{cPOS}{\textbf{+5.28}} & \textcolor{cPOS}{\textbf{+4.12}} & \textcolor{cPOS}{\textbf{+4.75}} & \textcolor{cPOS}{\textbf{+6.50}} & \textcolor{cPOS}{\textbf{+0.53}} & \textcolor{cNEG}{\textbf{-2.17}} & \textcolor{cPOS}{\textbf{+2.42}} & \textcolor{cPOS}{\textbf{+4.14}} & \textcolor{cPOS}{\textbf{+3.53}} & \textcolor{cPOS}{\textbf{+1.44}} & \textcolor{cPOS}{\textbf{+2.57}} \\
 & \textit{$\Delta_{\text{concept}}$} & \textcolor{cPOS}{\textbf{+6.34}} & \textcolor{cPOS}{\textbf{+11.63}} & \textcolor{cPOS}{\textbf{+20.92}} & \textcolor{cPOS}{\textbf{+24.02}} & \textcolor{cPOS}{\textbf{+9.90}} & \textcolor{cPOS}{\textbf{+13.61}} & \textcolor{cPOS}{\textbf{+5.12}} & \textcolor{cPOS}{\textbf{+32.31}} & \textcolor{cPOS}{\textbf{+6.86}} & \textcolor{cPOS}{\textbf{+8.20}} & \textcolor{cPOS}{\textbf{+14.68}} & \textcolor{cPOS}{\textbf{+22.90}} & \textcolor{cPOS}{\textbf{+14.71}} \\
\bottomrule
\end{tabular}
\caption{\textbf{Complementary contributions of the concept and localization branches} in one- and five-shot segmentation. Only Points uses C-RADIOv4; indented rows swap the localization encoder. INSID3 is shown for reference.}
\label{tab:contrib}
\end{table}

\subsection{Class Name vs.\ Exemplar}\label{classnamevsexemplar}

\begin{table}[t]
\centering
\scriptsize
\setlength{\tabcolsep}{1.6pt}
\renewcommand{\arraystretch}{1.0}
\resizebox{\linewidth}{!}{%
\begin{tabular}{@{}c l r cccc !{\color{black!25}\vrule} c cccc !{\color{black!25}\vrule} c@{}}
\toprule
 & & \textit{\textbf{Name}} & \multicolumn{5}{c}{\textit{\textbf{Exemplar}}} & \multicolumn{5}{c}{\textit{\textbf{Exemplar + name}}} \\
\cmidrule(lr){3-3}\cmidrule(lr){4-8}\cmidrule(l){9-13}
 & Benchmark & \textcolor{cREF}{SAM-3} & \textcolor{cFSS}{FSS-SAM3} & \textcolor{cM2C}{M2C} & \textcolor{cPOSL}{AwSAM-lite} & \textcolor{cPOS}{AwSAM} & \textcolor{cPOS}{vs.\ M2C} & \textcolor{cFSS}{FSS-SAM3} & \textcolor{cM2C}{M2C} & \textcolor{cPOSL}{AwSAM-lite} & \textcolor{cPOS}{AwSAM} & \textcolor{cPOS}{vs.\ M2C} \\
\midrule
\multirow{5}{*}{\rotatebox{90}{\hd{\textit{\textbf{Known}}\\\textit{\textbf{vocabulary}}}}} & PASCAL-5$^i$ & \textcolor{cREF}{90.92} & \textcolor{cFSS}{80.57} & \textcolor{cM2C}{71.21} & \textcolor{cPOSL}{\textbf{87.97}} & \textcolor{cPOS}{\underline{86.79}} & \textcolor{cPOS}{\textbf{+15.58}} & \textcolor{cFSS}{89.11} & \textcolor{cM2C}{85.65} & \textcolor{cPOSL}{\textbf{90.23}} & \textcolor{cPOS}{\underline{89.39}} & \textcolor{cPOS}{\textbf{+3.73}} \\
 & COCO-20$^i$ & \textcolor{cREF}{78.81} & \textcolor{cFSS}{55.53} & \textcolor{cM2C}{50.59} & \textcolor{cPOSL}{\underline{66.12}} & \textcolor{cPOS}{\textbf{68.95}} & \textcolor{cPOS}{\textbf{+18.35}} & \textcolor{cFSS}{\underline{74.31}} & \textcolor{cM2C}{71.44} & \textcolor{cPOSL}{\textbf{74.47}} & \textcolor{cPOS}{74.15} & \textcolor{cPOS}{\textbf{+2.70}} \\
 & LVIS-92$^i$ & \textcolor{cREF}{70.80} & \textcolor{cFSS}{31.25} & \textcolor{cM2C}{34.43} & \textcolor{cPOSL}{\underline{47.59}} & \textcolor{cPOS}{\textbf{56.03}} & \textcolor{cPOS}{\textbf{+21.60}} & \textcolor{cFSS}{52.35} & \textcolor{cM2C}{57.68} & \textcolor{cPOSL}{\underline{59.58}} & \textcolor{cPOS}{\textbf{61.67}} & \textcolor{cPOS}{\textbf{+3.99}} \\
\cmidrule(l){2-13}
 & \textit{Mean} & \textcolor{cREF}{80.17} & \textcolor{cFSS}{55.78} & \textcolor{cM2C}{52.08} & \textcolor{cPOSL}{\underline{67.22}} & \textcolor{cPOS}{\textbf{70.59}} & \textcolor{cPOS}{\textbf{+18.51}} & \textcolor{cFSS}{71.92} & \textcolor{cM2C}{71.59} & \textcolor{cPOSL}{\underline{74.76}} & \textcolor{cPOS}{\textbf{75.07}} & \textcolor{cPOS}{\textbf{+3.47}} \\
\cmidrule(l){2-13}
 & $\Delta_{\text{SAM-3}}$ & \textcolor{cREF}{0.00} & \textcolor{cNEG}{-24.39} & \textcolor{cNEG}{-28.10} & \textcolor{cNEG}{-12.95} & \textcolor{cNEG}{-9.59} &  & \textcolor{cNEG}{-8.25} & \textcolor{cNEG}{-8.58} & \textcolor{cNEG}{-5.41} & \textcolor{cNEG}{-5.11} &  \\
\midrule
\multirow{5}{*}{\rotatebox{90}{\hd{\textit{\textbf{Unknown}}\\\textit{\textbf{vocabulary}}}}} & P-Part & \textcolor{cREF}{26.76} & \textcolor{cFSS}{36.48} & \textcolor{cM2C}{40.33} & \textcolor{cPOSL}{\underline{50.67}} & \textcolor{cPOS}{\textbf{57.17}} & \textcolor{cPOS}{\textbf{+16.84}} & \textcolor{cFSS}{6.51} & \textcolor{cM2C}{46.13} & \textcolor{cPOSL}{\underline{50.11}} & \textcolor{cPOS}{\textbf{57.02}} & \textcolor{cPOS}{\textbf{+10.89}} \\
 & PACO & \textcolor{cREF}{35.77} & \textcolor{cFSS}{20.63} & \textcolor{cM2C}{29.05} & \textcolor{cPOSL}{\underline{36.33}} & \textcolor{cPOS}{\textbf{44.40}} & \textcolor{cPOS}{\textbf{+15.35}} & \textcolor{cFSS}{11.48} & \textcolor{cM2C}{\underline{40.44}} & \textcolor{cPOSL}{38.73} & \textcolor{cPOS}{\textbf{45.90}} & \textcolor{cPOS}{\textbf{+5.46}} \\
 & RSDD & \textcolor{cREF}{29.61} & \textcolor{cFSS}{29.63} & \textcolor{cM2C}{29.19} & \textcolor{cPOSL}{\underline{44.70}} & \textcolor{cPOS}{\textbf{46.72}} & \textcolor{cPOS}{\textbf{+17.53}} & \textcolor{cFSS}{26.82} & \textcolor{cM2C}{34.92} & \textcolor{cPOSL}{\underline{45.54}} & \textcolor{cPOS}{\textbf{47.29}} & \textcolor{cPOS}{\textbf{+12.37}} \\
\cmidrule(l){2-13}
 & \textit{Mean} & \textcolor{cREF}{30.71} & \textcolor{cFSS}{28.91} & \textcolor{cM2C}{32.86} & \textcolor{cPOSL}{\underline{43.90}} & \textcolor{cPOS}{\textbf{49.43}} & \textcolor{cPOS}{\textbf{+16.57}} & \textcolor{cFSS}{14.94} & \textcolor{cM2C}{40.50} & \textcolor{cPOSL}{\underline{44.79}} & \textcolor{cPOS}{\textbf{50.07}} & \textcolor{cPOS}{\textbf{+9.57}} \\
\cmidrule(l){2-13}
 & $\Delta_{\text{SAM-3}}$ & \textcolor{cREF}{0.00} & \textcolor{cNEG}{-1.80} & \textcolor{cPOS}{+2.14} & \textcolor{cPOS}{+13.18} & \textcolor{cPOS}{+18.72} &  & \textcolor{cNEG}{-15.78} & \textcolor{cPOS}{+9.78} & \textcolor{cPOS}{+14.08} & \textcolor{cPOS}{+19.36} &  \\
\midrule
\multicolumn{2}{@{}l}{\textit{Mean (all six)}} & \textcolor{cREF}{55.44} & \textcolor{cFSS}{42.35} & \textcolor{cM2C}{42.47} & \textcolor{cPOSL}{\underline{55.56}} & \textcolor{cPOS}{\textbf{60.01}} & \textcolor{cPOS}{\textbf{+17.54}} & \textcolor{cFSS}{43.43} & \textcolor{cM2C}{56.05} & \textcolor{cPOSL}{\underline{59.78}} & \textcolor{cPOS}{\textbf{62.57}} & \textcolor{cPOS}{\textbf{+6.52}} \\
\bottomrule
\end{tabular}}
\caption{\textbf{Class name vs.\ exemplar at one shot (mIoU, \%, $\uparrow$)}; \textbf{bold} best and \underline{underline} second best per row within each prompt group, $\Delta_{\text{SAM-3}}$ relative to SAM-3 given the name alone, and \emph{vs.\ M2C} is \ours{} minus M2C under the same prompt.}
\label{tab:text}
\end{table}

We evaluate FSS-SAM3, M2C, and \ours{} under controlled text access to distinguish exemplar-driven performance from gains inherited from SAM-3's in-distribution vocabulary (Table~\ref{tab:text}). Since all three methods decode through SAM-3, their performance may partly reflect its learned vocabulary. We therefore evaluate each method with the exemplar alone and with the exemplar plus the class name, and compare both against name-only SAM-3. We group benchmarks as known or unknown vocabulary by name-only SAM~3 accuracy and whether class names are common object categories. Two findings emerge. First, \ours{} extracts substantially more information from a single exemplar regardless of vocabulary coverage: without the class name, it leads M2C by 18.51 mIoU on known benchmarks and 16.57 on unknown ones. On the unknown benchmarks at one shot, \ours{} also exceeds name-only SAM-3 (30.71 mIoU) by 18.72, whereas M2C and FSS-SAM3 remain within 2.2 mIoU of that baseline. Second, prior methods benefit much more from SAM-3's vocabulary. Adding the class name improves M2C by 19.51 mIoU on known benchmarks, reducing \ours{}'s lead to 3.47, but by only 7.64 on unknown benchmarks, where \ours{} remains 9.57 ahead; FSS-SAM3 instead drops by 13.97. In contrast, \ours{} changes by only 4.48 mIoU on known and 0.64 on unknown benchmarks. These results indicate that \ours{} derives the target concept primarily from the visual exemplar and can therefore exploit frozen SAM-3 even when the concept is not reliably accessible through its text vocabulary. The supplementary reports the full comparison across all twelve benchmarks and at the class name level.

\section{Conclusion}\label{sec:conclusion}
We introduced \ours{}, a vocabulary-free few-shot segmentation (FSS) framework that learns transferable concept tokens from one or more annotated support examples and segments the corresponding concept in unseen images without class names, text descriptions, or task-specific meta-training. \ours{} optimizes a concept token in the shared prompt space of frozen SAM-3 to encode \emph{what} to segment via a concept branch, while an optional localization branch transfers a foreground-background discriminant from frozen C-RADIOv4 support features to the query to indicate \emph{where} the target appears. We show that combining both branches enables better generalization across domains, with the concept branch driving most of the accuracy and the localization branch providing complementary gains, particularly for object parts and fine-grained, non-salient targets. We further investigate whether each method learns the concept from the exemplar or borrows it from SAM-3's vocabulary, by scoring it with and without the class name. The class name closes most of the gap between prior methods and \ours{} on concepts SAM-3 already knows, but not on concepts outside its vocabulary, where, at one shot, prior methods given only the exemplar stay within 2.2 mIoU of SAM-3 given the name alone, and \ours{} surpasses it by 18.72. Across twelve natural-image, part-segmentation and cross-domain benchmarks, \ours{} uses a single configuration and improves over the strongest vocabulary-free FSS prior by 11.33 and 7.36 mIoU at one and five shots, respectively. \ours{} ranks first on 11 of the 12 benchmarks at both one and five shots and outperforms the strongest prior method on every benchmark, despite variation in the best-performing baseline.

\section*{AI Use Statement}
We used generative AI tools to edit this paper for readability. We have reviewed all AI-assisted work and take responsibility for the final content of this work.

\section*{Acknowledgments}
This material is based upon work supported by the National Aeronautics and Space Administration (NASA) under Award No.~80NSSC25K0336. This work was supported in part by the National Science Foundation (NSF) under Award No.~2544659.

\bibliography{refs}

\begin{thebibliography}{34}
\providecommand{\natexlab}[1]{#1}
\providecommand{\url}[1]{\texttt{#1}}
\expandafter\ifx\csname urlstyle\endcsname\relax
  \providecommand{\doi}[1]{doi: #1}\else
  \providecommand{\doi}{doi: \begingroup \urlstyle{rm}\Url}\fi

\bibitem[Benz \& Rodehorst(2024)Benz and Rodehorst]{benz2024omnicrack}
Christian Benz and Volker Rodehorst.
\newblock {Omni-Crack30k}: A benchmark for crack segmentation and the
  reasonable effectiveness of transfer learning.
\newblock In \emph{Proceedings of the IEEE/CVF Conference on Computer Vision
  and Pattern Recognition (CVPR) Workshops}, pp.\  3876--3886, 2024.
\newblock \doi{10.1109/cvprw63382.2024.00392}.

\bibitem[Boudiaf et~al.(2021)Boudiaf, Kervadec, Masud, Piantanida, Ben~Ayed,
  and Dolz]{boudiaf2021few}
Malik Boudiaf, Hoel Kervadec, Ziko~Imtiaz Masud, Pablo Piantanida, Ismail
  Ben~Ayed, and Jose Dolz.
\newblock Few-shot segmentation without meta-learning: A good transductive
  inference is all you need?
\newblock In \emph{Proceedings of the IEEE/CVF conference on computer vision
  and pattern recognition}, pp.\  13979--13988, 2021.

\bibitem[Candemir et~al.(2014)Candemir, Jaeger, Palaniappan, Musco, Singh, Xue,
  Karargyris, Antani, Thoma, and McDonald]{candemir2014xray}
Sema Candemir, Stefan Jaeger, Kannappan Palaniappan, Jonathan~P. Musco,
  Rahul~K. Singh, Zhiyun Xue, Alexandros Karargyris, Sameer Antani, George
  Thoma, and Clement~J. McDonald.
\newblock Lung segmentation in chest radiographs using anatomical atlases with
  nonrigid registration.
\newblock \emph{IEEE Transactions on Medical Imaging}, 33\penalty0
  (2):\penalty0 577--590, 2014.
\newblock \doi{10.1109/tmi.2013.2290491}.

\bibitem[Carion et~al.(2026)Carion, Gustafson, Hu, Debnath, Hu, Coll-Vinent,
  Ryali, Alwala, Khedr, Huang, Lei, Ma, Guo, Kalla, Marks, Greer, Wang, Sun,
  R{\"a}dle, Afouras, Mavroudi, Xu, Wu, Zhou, Momeni, Hazra, Ding, Vaze,
  Porcher, Li, Li, Kamath, Cheng, Dollar, Ravi, Saenko, Zhang, and
  Feichtenhofer]{carion2026sam3}
Nicolas Carion, Laura Gustafson, Yuan-Ting Hu, Shoubhik Debnath, Ronghang Hu,
  Didac~Suris Coll-Vinent, Chaitanya Ryali, Kalyan~Vasudev Alwala, Haitham
  Khedr, Andrew Huang, Jie Lei, Tengyu Ma, Baishan Guo, Arpit Kalla, Markus
  Marks, Joseph Greer, Meng Wang, Peize Sun, Roman R{\"a}dle, Triantafyllos
  Afouras, Effrosyni Mavroudi, Katherine Xu, Tsung-Han Wu, Yu~Zhou, Liliane
  Momeni, Rishi Hazra, Shuangrui Ding, Sagar Vaze, Francois Porcher, Feng Li,
  Siyuan Li, Aishwarya Kamath, Ho~Kei Cheng, Piotr Dollar, Nikhila Ravi, Kate
  Saenko, Pengchuan Zhang, and Christoph Feichtenhofer.
\newblock {SAM} 3: Segment anything with concepts.
\newblock In \emph{International Conference on Learning Representations
  (ICLR)}, 2026.
\newblock URL \url{https://openreview.net/forum?id=r35clVtGzw}.

\bibitem[Chen et~al.(2014)Chen, Mottaghi, Liu, Fidler, Urtasun, and
  Yuille]{chen2014pascalpart}
Xianjie Chen, Roozbeh Mottaghi, Xiaobai Liu, Sanja Fidler, Raquel Urtasun, and
  Alan Yuille.
\newblock Detect what you can: Detecting and representing objects using
  holistic models and body parts.
\newblock In \emph{Proceedings of the IEEE Conference on Computer Vision and
  Pattern Recognition (CVPR)}, pp.\  1979--1986, 2014.
\newblock \doi{10.1109/cvpr.2014.254}.

\bibitem[Codella et~al.(2019)Codella, Rotemberg, Tschandl, Celebi, Dusza,
  Gutman, Helba, Kalloo, Liopyris, Marchetti, Kittler, and
  Halpern]{codella2019isic}
Noel Codella, Veronica Rotemberg, Philipp Tschandl, M.~Emre Celebi, Stephen
  Dusza, David Gutman, Brian Helba, Aadi Kalloo, Konstantinos Liopyris, Michael
  Marchetti, Harald Kittler, and Allan Halpern.
\newblock Skin lesion analysis toward melanoma detection 2018: A challenge
  hosted by the {International Skin Imaging Collaboration} ({ISIC}).
\newblock \emph{arXiv preprint arXiv:1902.03368}, 2019.

\bibitem[Cuttano et~al.(2025)Cuttano, Trivigno, Averta, and
  Masone]{cuttano2025sansa}
Claudia Cuttano, Gabriele Trivigno, Giuseppe Averta, and Carlo Masone.
\newblock {SANSA}: Unleashing the hidden semantics in {SAM2} for few-shot
  segmentation.
\newblock In \emph{Advances in Neural Information Processing Systems
  (NeurIPS)}, pp.\  131857--131891, 2025.
\newblock \doi{10.52202/085713-3969}.

\bibitem[Cuttano et~al.(2026)Cuttano, Trivigno, Reich, Cremers, Masone, and
  Roth]{cuttano2026insid3}
Claudia Cuttano, Gabriele Trivigno, Christoph Reich, Daniel Cremers, Carlo
  Masone, and Stefan Roth.
\newblock {INSID3}: Training-free in-context segmentation with {DINOv3}.
\newblock In \emph{Proceedings of the IEEE/CVF Conference on Computer Vision
  and Pattern Recognition (CVPR)}, pp.\  21638--21648, 2026.

\bibitem[Friedman(1989)]{friedman1989regularized}
Jerome~H Friedman.
\newblock Regularized discriminant analysis.
\newblock \emph{Journal of the American statistical association}, 84\penalty0
  (405):\penalty0 165--175, 1989.

\bibitem[Geiger et~al.(2012)Geiger, Lenz, and Urtasun]{geiger2012kitti}
A.~Geiger, P.~Lenz, and R.~Urtasun.
\newblock Are we ready for autonomous driving? the {KITTI} vision benchmark
  suite.
\newblock In \emph{Proceedings of the IEEE Conference on Computer Vision and
  Pattern Recognition (CVPR)}, pp.\  3354--3361, 2012.
\newblock \doi{10.1109/cvpr.2012.6248074}.

\bibitem[Gupta et~al.(2019)Gupta, Dollar, and Girshick]{gupta2019lvis}
Agrim Gupta, Piotr Dollar, and Ross Girshick.
\newblock {LVIS}: A dataset for large vocabulary instance segmentation.
\newblock In \emph{Proceedings of the IEEE/CVF Conference on Computer Vision
  and Pattern Recognition (CVPR)}, pp.\  5351--5359, 2019.
\newblock \doi{10.1109/cvpr.2019.00550}.

\bibitem[Hajimiri et~al.(2023)Hajimiri, Boudiaf, Ben~Ayed, and
  Dolz]{hajimiri2023strong}
Sina Hajimiri, Malik Boudiaf, Ismail Ben~Ayed, and Jose Dolz.
\newblock A strong baseline for generalized few-shot semantic segmentation.
\newblock In \emph{Proceedings of the IEEE/CVF conference on computer vision
  and pattern recognition}, pp.\  11269--11278, 2023.

\bibitem[Hamburger \& Kijewski-Correa(2025)Hamburger and
  Kijewski-Correa]{roofdamagepaper}
Rachel Hamburger and Tracy Kijewski-Correa.
\newblock Computer vision-enabled roof subassembly damage detection from
  hurricanes using aerial reconnaissance imagery.
\newblock \emph{Natural Hazards Review}, 26\penalty0 (1):\penalty0 04024057,
  2025.
\newblock \doi{10.1061/NHREFO.NHENG-2278}.
\newblock URL \url{https://ascelibrary.org/doi/abs/10.1061/NHREFO.NHENG-2278}.

\bibitem[Islam et~al.(2020)Islam, Edge, Xiao, Luo, Mehtaz, Morse, Enan, and
  Sattar]{islam2020suim}
Md~Jahidul Islam, Chelsey Edge, Yuyang Xiao, Peigen Luo, Muntaqim Mehtaz,
  Christopher Morse, Sadman~Sakib Enan, and Junaed Sattar.
\newblock Semantic segmentation of underwater imagery: Dataset and benchmark.
\newblock In \emph{Proceedings of the IEEE/RSJ International Conference on
  Intelligent Robots and Systems (IROS)}, pp.\  1769--1776, 2020.
\newblock \doi{10.1109/iros45743.2020.9340821}.

\bibitem[Johnander et~al.(2022)Johnander, Edstedt, Felsberg, Khan, and
  Danelljan]{johnander2022dense}
Joakim Johnander, Johan Edstedt, Michael Felsberg, Fahad~Shahbaz Khan, and
  Martin Danelljan.
\newblock Dense gaussian processes for few-shot segmentation.
\newblock In \emph{European Conference on Computer Vision}, pp.\  217--234.
  Springer, 2022.

\bibitem[Kr\"{a}henb\"{u}hl \& Koltun(2011)Kr\"{a}henb\"{u}hl and
  Koltun]{krahenbuhl2011crf}
Philipp Kr\"{a}henb\"{u}hl and Vladlen Koltun.
\newblock Efficient inference in fully connected {CRFs} with {Gaussian} edge
  potentials.
\newblock In \emph{Advances in Neural Information Processing Systems
  (NeurIPS)}, volume~24, 2011.

\bibitem[Lee et~al.(2026)Lee, Hur, Hwang, and Kim]{lee2026prmagic}
Minjae Lee, Sungwoo Hur, Soojin Hwang, and Won~Hwa Kim.
\newblock {PR-MaGIC}: Prompt refinement via mask decoder gradient flow for
  in-context segmentation.
\newblock In \emph{Proceedings of the IEEE/CVF Conference on Computer Vision
  and Pattern Recognition (CVPR)}, pp.\  21659--21668, 2026.

\bibitem[Lei et~al.(2022)Lei, Zhang, He, Chen, Du, and Lu]{lei2022patnet}
Shuo Lei, Xuchao Zhang, Jianfeng He, Fanglan Chen, Bowen Du, and Chang-Tien Lu.
\newblock Cross-domain few-shot semantic segmentation.
\newblock In \emph{Proceedings of the European Conference on Computer Vision
  (ECCV)}, pp.\  73--90, 2022.
\newblock \doi{10.1007/978-3-031-20056-4\_5}.

\bibitem[Liu et~al.(2024)Liu, Zhu, Li, Chen, Wang, and Shen]{liu2024matcher}
Yang Liu, Muzhi Zhu, Hengtao Li, Hao Chen, Xinlong Wang, and Chunhua Shen.
\newblock {Matcher}: Segment anything with one shot using all-purpose feature
  matching.
\newblock In \emph{International Conference on Learning Representations
  (ICLR)}, 2024.
\newblock URL \url{https://openreview.net/forum?id=yzRXdhk2he}.

\bibitem[Lu et~al.(2021)Lu, He, Zhu, Zhang, Song, and Xiang]{lu2021simpler}
Zhihe Lu, Sen He, Xiatian Zhu, Li~Zhang, Yi-Zhe Song, and Tao Xiang.
\newblock Simpler is better: Few-shot semantic segmentation with classifier
  weight transformer.
\newblock In \emph{2021 IEEE/CVF International Conference on Computer Vision
  (ICCV)}, pp.\  8721--8730. IEEE, 2021.

\bibitem[Meng et~al.(2024)Meng, Lan, Li, Alvarez, Wu, and Jiang]{meng2024segic}
Lingchen Meng, Shiyi Lan, Hengduo Li, Jose~M. Alvarez, Zuxuan Wu, and Yu-Gang
  Jiang.
\newblock {SegIC}: Unleashing the emergent correspondence for in-context
  segmentation.
\newblock In \emph{Proceedings of the European Conference on Computer Vision
  (ECCV)}, pp.\  203--220, 2024.
\newblock \doi{10.1007/978-3-031-72920-1\_12}.

\bibitem[Nguyen \& Todorovic(2019)Nguyen and Todorovic]{nguyen2019coco20i}
Khoi Nguyen and Sinisa Todorovic.
\newblock Feature weighting and boosting for few-shot segmentation.
\newblock In \emph{Proceedings of the IEEE/CVF International Conference on
  Computer Vision (ICCV)}, pp.\  622--631, 2019.
\newblock \doi{10.1109/iccv.2019.00071}.

\bibitem[Oquab et~al.(2024)Oquab, Darcet, Moutakanni, Vo, Szafraniec, Khalidov,
  Fernandez, Haziza, Massa, El-Nouby, Assran, Ballas, Galuba, Howes, Huang, Li,
  Misra, Rabbat, Sharma, Synnaeve, Xu, Jegou, Mairal, Labatut, Joulin, and
  Bojanowski]{oquab2024dinov2}
Maxime Oquab, Timoth{\'e}e Darcet, Th{\'e}o Moutakanni, Huy~V. Vo, Marc
  Szafraniec, Vasil Khalidov, Pierre Fernandez, Daniel Haziza, Francisco Massa,
  Alaaeldin El-Nouby, Mido Assran, Nicolas Ballas, Wojciech Galuba, Russell
  Howes, Po-Yao Huang, Shang-Wen Li, Ishan Misra, Michael Rabbat, Vasu Sharma,
  Gabriel Synnaeve, Hu~Xu, Herve Jegou, Julien Mairal, Patrick Labatut, Armand
  Joulin, and Piotr Bojanowski.
\newblock {DINOv2}: Learning robust visual features without supervision.
\newblock \emph{Transactions on Machine Learning Research}, 2024.
\newblock URL \url{https://openreview.net/forum?id=a68SUt6zFt}.

\bibitem[Piater et~al.(2025)Piater, Barz, and Freytag]{ptsam2025}
Tristan Piater, Björn Barz, and Alexander Freytag.
\newblock Prompt-tuning {SAM}: From generalist to specialist with only 2,048
  parameters and 16 training images.
\newblock In \emph{Proceedings of the IEEE/CVF Conference on Computer Vision
  and Pattern Recognition (CVPR) Workshops}, pp.\  4688--4698, 2025.
\newblock \doi{10.1109/cvprw67362.2025.00455}.

\bibitem[Ramanathan et~al.(2023)Ramanathan, Kalia, Petrovic, Wen, Zheng, Guo,
  Wang, Marquez, Kovvuri, Kadian, Mousavi, Song, Dubey, and
  Mahajan]{ramanathan2023paco}
Vignesh Ramanathan, Anmol Kalia, Vladan Petrovic, Yi~Wen, Baixue Zheng, Baishan
  Guo, Rui Wang, Aaron Marquez, Rama Kovvuri, Abhishek Kadian, Amir Mousavi,
  Yiwen Song, Abhimanyu Dubey, and Dhruv Mahajan.
\newblock {PACO}: Parts and attributes of common objects.
\newblock In \emph{Proceedings of the IEEE/CVF Conference on Computer Vision
  and Pattern Recognition (CVPR)}, pp.\  7141--7151, 2023.
\newblock \doi{10.1109/cvpr52729.2023.00690}.

\bibitem[Ranzinger et~al.(2026)Ranzinger, Heinrich, McCarthy, Kautz, Tao,
  Catanzaro, and Molchanov]{ranzinger2026cradiov4}
Mike Ranzinger, Greg Heinrich, Collin McCarthy, Jan Kautz, Andrew Tao, Bryan
  Catanzaro, and Pavlo Molchanov.
\newblock {C-RADIOv4} (tech report).
\newblock \emph{arXiv preprint arXiv:2601.17237}, 2026.

\bibitem[Shaban et~al.(2017)Shaban, Bansal, Liu, Essa, and
  Boots]{shaban2017pascal5i}
Amirreza Shaban, Shray Bansal, Zhen Liu, Irfan Essa, and Byron Boots.
\newblock One-shot learning for semantic segmentation.
\newblock In \emph{Proceedings of the British Machine Vision Conference
  (BMVC)}, 2017.
\newblock \doi{10.5244/c.31.167}.

\bibitem[Siméoni et~al.(2025)Siméoni, Vo, Seitzer, Baldassarre, Oquab, Jose,
  Khalidov, Szafraniec, Yi, Ramamonjisoa, Massa, Haziza, Wehrstedt, Wang,
  Darcet, Moutakanni, Sentana, Roberts, Vedaldi, Tolan, Brandt, Couprie,
  Mairal, Jégou, Labatut, and Bojanowski]{simeoni2025dinov3}
Oriane Siméoni, Huy~V. Vo, Maximilian Seitzer, Federico Baldassarre, Maxime
  Oquab, Cijo Jose, Vasil Khalidov, Marc Szafraniec, Seungeun Yi, Michaël
  Ramamonjisoa, Francisco Massa, Daniel Haziza, Luca Wehrstedt, Jianyuan Wang,
  Timothée Darcet, Théo Moutakanni, Leonel Sentana, Claire Roberts, Andrea
  Vedaldi, Jamie Tolan, John Brandt, Camille Couprie, Julien Mairal, Hervé
  Jégou, Patrick Labatut, and Piotr Bojanowski.
\newblock {DINOv3}.
\newblock \emph{arXiv preprint arXiv:2508.10104}, 2025.

\bibitem[Sun et~al.(2024)Sun, Chen, Zhang, Zhang, Chen, Zhang, Ding, Wang, and
  Li]{sun2024vrpsam}
Yanpeng Sun, Jiahui Chen, Shan Zhang, Xinyu Zhang, Qiang Chen, Gang Zhang,
  Errui Ding, Jingdong Wang, and Zechao Li.
\newblock {VRP-SAM}: {SAM} with visual reference prompt.
\newblock In \emph{Proceedings of the IEEE/CVF Conference on Computer Vision
  and Pattern Recognition (CVPR)}, pp.\  23565--23574, 2024.
\newblock \doi{10.1109/cvpr52733.2024.02224}.

\bibitem[Tsai et~al.(2026)Tsai, Lin, and Wang]{tsai2026fsssam3}
Yi-Jen Tsai, Yen-Yu Lin, and Chien-Yao Wang.
\newblock Few-shot semantic segmentation meets {SAM3}.
\newblock \emph{arXiv preprint arXiv:2604.05433}, 2026.

\bibitem[Waqas~Zamir et~al.(2019)Waqas~Zamir, Arora, Gupta, Khan, Sun,
  Shahbaz~Khan, Zhu, Shao, Xia, and Bai]{zamir2019isaid}
Syed Waqas~Zamir, Aditya Arora, Akshita Gupta, Salman Khan, Guolei Sun, Fahad
  Shahbaz~Khan, Fan Zhu, Ling Shao, Gui-Song Xia, and Xiang Bai.
\newblock {iSAID}: A large-scale dataset for instance segmentation in aerial
  images.
\newblock In \emph{Proceedings of the IEEE/CVF Conference on Computer Vision
  and Pattern Recognition (CVPR) Workshops}, 2019.

\bibitem[Zhang et~al.(2024{\natexlab{a}})Zhang, Gao, Jiao, Liu, and
  Wei]{zhang2024gfsam}
Anqi Zhang, Guangyu Gao, Jianbo Jiao, Chi~Harold Liu, and Yunchao Wei.
\newblock Bridge the points: Graph-based few-shot segment anything
  semantically.
\newblock In \emph{Advances in Neural Information Processing Systems
  (NeurIPS)}, 2024{\natexlab{a}}.
\newblock URL \url{https://openreview.net/forum?id=jYypS5VIPj}.

\bibitem[Zhang et~al.(2024{\natexlab{b}})Zhang, Jiang, Guo, Yan, Pan, Dong,
  Qiao, Gao, and Li]{zhang2024persam}
Renrui Zhang, Zhengkai Jiang, Ziyu Guo, Shilin Yan, Junting Pan, Hao Dong,
  Yu~Qiao, Peng Gao, and Hongsheng Li.
\newblock Personalize segment anything model with one shot.
\newblock In \emph{International Conference on Learning Representations
  (ICLR)}, 2024{\natexlab{b}}.
\newblock URL \url{https://openreview.net/forum?id=6Gzkhoc6YS}.

\bibitem[Zhou et~al.(2026)Zhou, Zhai, Hu, Chen, Li, and Wang]{zhou2026m2c}
Quan Zhou, Shaoqing Zhai, Qiang Hu, Jia Chen, Qiang Li, and Zhiwei Wang.
\newblock { Mask to Concept: Auto-Promptable SAM3 via Efficient Test-Time
  Concept Embedding Search for Few-Shot Annotation }.
\newblock In \emph{Medical Image Computing and Computer Assisted Intervention
  -- MICCAI 2026}, volume LNCS 16879. Springer Nature Switzerland, September
  2026.

\end{thebibliography}
\bibliographystyle{iclr2027_conference}

\end{document}


\maketitle

\tableofcontents
\clearpage

\renewcommand{\thesection}{\Alph{section}}
\renewcommand{\thetable}{S\arabic{table}}
\renewcommand{\thefigure}{S\arabic{figure}}
\renewcommand{\theequation}{S\arabic{equation}}
\renewcommand{\floatpagefraction}{0.7}

\section{Overview}
\label{app:overview}
\ours{} segments the concept marked in one or a few annotated support images with a frozen SAM~3 \citep{carion2026sam3}, without meta-learning, a target dataset or a class name. Its Concept Branch fits two sets of prompt tokens by Visual Prompt Inversion, so that SAM~3 reproduces the support mask on augmented views of the support. Together they form the prompt $P_s$, which is fitted once and reused for every query. Its optional Localization Branch fits a closed-form foreground-background discriminant on frozen C-RADIOv4 \citep{ranzinger2026cradiov4} support features and applies it to the query features. Points sampled from the resulting positive and negative regions become localization tokens $L_q$ through SAM~3's geometry encoder. SAM~3 then predicts the query mask from $[P_s; L_q]$, and \ours{}-lite uses $P_s$ alone.

This supplement follows the order of the main paper and adds additional details. Section~\ref{app:method} completes the method and also gives the implementation details of both branches. Section~\ref{app:protocol} specifies the evaluation: the benchmarks and frozen episodes, how each prior method is re-run.

Sections~\ref{app:main} to~\ref{app:vocab} extend the experiments. Section~\ref{app:main} reports the one- and five-shot results per fold, the OmniCrack results per dataset and the sensitivity to the initialization seed. Section~\ref{app:latency} times every method of main-paper Table~1. Section~\ref{app:ablations} measures what each branch components adds and ablates the design choices. Section~\ref{app:vocab} extends the class-name vs exemplar study of main-paper to all twelve benchmarks, both shot counts, individual classes and up to 15 exemplars. Section~\ref{app:Qualitative Results} shows qualitative results on every benchmark.

\section{Task and Method Details}
\label{app:method}
\label{app:motivation}

\subsection{Few-Shot Segmentation}
\label{app:problem}

Few-shot segmentation (FSS) segments a concept in a query image from a few annotated examples of that concept. An episode provides a support set $\mathcal{S}=\{(\mathbf{I}^k_s, M^k_s)\}_{k=1}^{n}$ of $n$ images with binary masks and a query image $\mathbf{I}_q$, and the goal is the mask $M_q$ of the same concept in $\mathbf{I}_q$. 

The support defines the concept, so FSS needs no text. Zero-shot and open-vocabulary segmentation instead name the target, and they depend on how well their vocabulary represents it. FSS extends to novel concepts that have no name or whose name the model has not learned, such as roof defects type or a skin lesion. The support mask also fixes the extent of the concept, for example a part rather than the whole object. The concept may be an object, a part of an object, a material or a structure.

We study FSS in a vocabulary-free setting. SAM~3 segments concepts from text as well as from exemplars, so FSS methods built on it can also receive the class name. Their accuracy may then partly reflect SAM~3's text vocabulary rather than what they extract from the support example, and the name helps much less, or even hurts, on concepts outside that vocabulary (main-paper Section~4.3). 

\subsection{\ours{} and SAM~3's Shared Prompt-Token Space}
\label{app:design-invariance}
\label{app:design}

\ours{} fits its tokens directly in SAM~3's shared 256-dimensional prompt-token space, downstream of the text and geometry encoders (Sec.~3.1). This choice is motivated by three properties of the shared prompt space. First, all prompt types converge here: text, points, and boxes are projected into the same token sequence consumed by the fusion encoder, decoder, instance and semantic segmentation head, so fitted tokens enter the same downstream pathway as encoder-produced prompts. Second, fitting after the encoder bottlenecks avoids restricting the representation to concepts expressible by text or geometry alone, allowing the support mask to define the target directly. Third, the fitted tokens occupy SAM~3's text-prompt slot, which carries no spatial position, so they encode what the concept is but not where it lies in the support image. So, they encode what the concept is but not where it lies in the support image, and transfer to any location in the query.

\subsection{Concept Branch: Image Augmentations}
\label{app:design-concept}

The scene-view set $\mathcal{V}_{\mathrm{sc}}$ (Sec.~3.3) contains eight views per support: the full image; mask-centered crops with a 40\% margin at $0^\circ$, $90^\circ$, $180^\circ$, and $270^\circ$; a horizontal flip of the $0^\circ$ crop; and wide and tight crops with 100\% and 10\% margins. Crops are squared and clipped to the image before resizing. Each of the four composite views in $\mathcal{V}_{\mathrm{co}}$ extracts the support foreground from the native frame, rescales it by a factor sampled uniformly from $[0.5,2]$ subject to fitting within the canvas, and pastes it at a random location onto a unlabeled ImageNet backgrounds sampled once per initialization seed. These backgrounds are drawn outside all evaluation benchmarks to avoid unlabeled target instances being treated as negatives. With multiple supports, all view sets are pooled into a single fit.

\subsubsection{Effect of Background Filtering}
\label{app:bg-filter}

The background pool contains no benchmark images, but it can contain instances of the target class. To measure the effect of these unlabeled instances, we refitted the prompts for affected episodes. We replaced backgrounds in which SAM~3 detected the target class with other images from the same pool, holding the initialization noise, view order, and composite draws fixed (Table~\ref{tab:supp-bgfilter}). For \ours{}, filtering changed one-shot mIoU by $-0.01$ on COCO-20$^i$, $+0.28$ on PASCAL-5$^i$, $+0.08$ on LVIS-92$^i$, $-0.05$ on PASCAL-Part, and $+0.22$ on PACO-Part.

\begin{table}[!htbp]
\centering
\scriptsize
\setlength{\tabcolsep}{3pt}
\renewcommand{\arraystretch}{1.08}
\resizebox{\linewidth}{!}{%
\begin{tabular}{@{}llcrrrcr@{}}
\toprule
Benchmark & \hd{Episodes /\\classes} & Decode & Default & Filtered & \hd{Filtered $-$ default\\{[}95\% CI{]}} & \hd{Classes\\up / down} & \hd{Rerun $-$ default\\{[}95\% CI{]}} \\
\midrule
\multirow{2}{*}{COCO-20$^i$} & \multirow{2}{*}{614 / 13} & \ours{}-lite & 56.27 & 56.15 & $-0.13$ [$-1.35$, $+1.37$] & 7 / 6 & $-0.80$ [$-1.68$, $+0.03$] \\
 &  & \ours{} & 59.82 & 59.81 & $-0.01$ [$-0.82$, $+1.16$] & 9 / 4 & $-0.65$ [$-1.08$, $+0.04$] \\
\midrule
\multirow{2}{*}{PASCAL-5$^i$} & \multirow{2}{*}{600 / 6} & \ours{}-lite & 90.04 & 90.05 & $+0.02$ [$-0.48$, $+0.45$] & 3 / 3 & $-0.02$ [$-0.04$, $0.00$] \\
 &  & \ours{} & 87.97 & 88.26 & $+0.28$ [$-0.25$, $+0.84$] & 5 / 1 & $0.00$ [$-0.08$, $+0.07$] \\
\midrule
\multirow{2}{*}{LVIS-92$^i$} & \multirow{2}{*}{2{,}500 / 100} & \ours{}-lite & 46.86 & 46.87 & $+0.01$ [$-0.48$, $+0.53$] & 45 / 55 & $+0.27$ [$-0.24$, $+0.65$] \\
 &  & \ours{} & 53.15 & 53.23 & $+0.08$ [$-0.29$, $+0.48$] & 46 / 54 & $+0.36$ [$-0.04$, $+0.63$] \\
\midrule
\multirow{2}{*}{PASCAL-Part} & \multirow{2}{*}{1{,}300 / 26} & \ours{}-lite & 43.08 & 43.46 & $+0.38$ [$-0.16$, $+0.95$] & 14 / 12 & $+0.08$ [$-0.34$, $+0.46$] \\
 &  & \ours{} & 53.32 & 53.26 & $-0.05$ [$-0.61$, $+0.46$] & 12 / 14 & $-0.22$ [$-0.82$, $+0.29$] \\
\midrule
\multirow{2}{*}{PACO-Part} & \multirow{2}{*}{2{,}436 / 99} & \ours{}-lite & 35.13 & 34.99 & $-0.14$ [$-0.58$, $+0.56$] & 47 / 52 & $+0.11$ [$-0.06$, $+0.24$] \\
 &  & \ours{} & 42.46 & 42.68 & $+0.22$ [$-0.14$, $+0.52$] & 50 / 48 & $-0.05$ [$-0.16$, $+0.05$] \\
\bottomrule
\end{tabular}}
\caption{\textbf{One-shot segmentation with default and filtered backgrounds.}
Class-mean IoU (\%) on episodes whose target class was detected in the background pool. The filtered run replaces backgrounds with detected target instances. The default-pool rerun measures run-to-run variation. Differences are reported with paired bootstrap 95\% confidence intervals.}
\label{tab:supp-bgfilter}
\end{table}

\section{Evaluation Protocol}
\label{app:protocol}

\subsection{Benchmarks and Frozen Episodes}
\label{app:benchmarks}

Table~\ref{tab:supp-benchmarks} lists the twelve benchmarks, and every method is evaluated on the same fixed episodes. For the nine benchmarks with an established few-shot protocol, we reproduce the episodes of the prior work that defined it, with the same folds and the random seed reset at the start of every fold. KITTI \citep{geiger2012kitti}, RSDD \citep{roofdamagepaper} and OmniCrack \citep{benz2024omnicrack} have no such protocol; for them each episode takes the next class in turn and draws its query and support at random from that class's images. Episodes at each shot count are drawn independently. On LVIS-92$^i$ \citep{gupta2019lvis} and PACO-Part \citep{ramanathan2023paco} a class is sampled only if it has more images than supports, so their five-shot episodes cover fewer classes than their one-shot episodes, and the five-shot columns of the main paper average over these smaller class sets. For a fair comparison, every method, including \ours{}, runs under one protocol: the same frozen episodes, only the support images and masks as input, and the same mIoU code at the ground truth's resolution.

\begin{table}
\centering
\scriptsize
\setlength{\tabcolsep}{5pt}
\renewcommand{\arraystretch}{1.08}
\begin{tabular}{@{}ll rr r r l@{}}
\toprule
 & & \multicolumn{2}{c}{Classes} & & \\
\cmidrule(lr){3-4}
Benchmark & Domain & 1-shot & 5-shot & Folds & Episodes \\
\midrule
PASCAL-5$^i$ & Natural & 20 & 20 & 4 & 4{,}000 \\
COCO-20$^i$ & Natural & 80 & 80 & 4 & 4{,}000 \\
LVIS-92$^i$ & Natural & 920 & 680 & 10 & 23{,}000 \\
KITTI & Natural & 19 & 19 & 1 & 2{,}068  \\
PASCAL-Part & Part & 56 & 56 & 4 & 10{,}000 \\
PACO-Part & Part & 303 & 198 & 4 & 10{,}000 \\
Chest X-ray & Cross-domain & 1 & 1 & 1 & 600 \\
ISIC & Cross-domain & 3 & 3 & 1 & 600 \\
SUIM & Cross-domain & 7 & 7 & 1 & 3{,}859 \\
iSAID & Cross-domain & 15 & 15 & 3 & 10{,}063 \\
RSDD & Cross-domain & 7 & 7 & 1 & 1{,}317\\
OmniCrack & Cross-domain & 16 & 16 & 16 & 2{,}921 \\
\midrule
\textit{Total} & & & & 50 & 72{,}428 & \\
\bottomrule
\end{tabular}
\caption{\textbf{Benchmarks.} Classes are counted over all folds (each OmniCrack fold is one crack dataset). Episodes per shot count.}
\label{tab:supp-benchmarks}
\end{table}

\subsection{Baselines}
\label{app:baselines}

We re-run eight prior methods from their released code: PerSAM and PerSAM-F~\citep{zhang2024persam}, PR-MaGIC~\citep{lee2026prmagic}, Matcher~\citep{liu2024matcher}, GF-SAM~\citep{zhang2024gfsam}, FSS-SAM3~\citep{tsai2026fsssam3}, M2C~\citep{zhou2026m2c} and INSID3~\citep{cuttano2026insid3}. Each uses the configuration its authors publish, parsed from their own argument defaults and run scripts rather than retyped. M2C starts its concept search from the text embedding of SAM~3's default prompt ``visual'' in every episode, and FSS-SAM3 \citep{tsai2026fsssam3} runs without its optional text. INSID3 \citep{cuttano2026insid3} is reported with its CRF refinement. Methods that train on labeled base classes, such as SegIC~\citep{meng2024segic} and SANSA~\citep{cuttano2025sansa}, are re-run for reference (Section~\ref{app:baselines-trained}).

\section{Main Results in Detail}
\label{app:main}
\label{app:experiments}

A benchmark mean averages folds that hold different classes. We report per-fold results for the benchmarks reported in Table~1 of main paper, per-dataset results for OmniCrack, and performance variance across initialization seeds. 

\subsection{One-Shot Results per Fold}
\label{app:main-1shot}

The one-shot lead is broad rather than concentrated (Tables~\ref{tab:supp-perfold1} and~\ref{tab:supp-omnicrack}). \ours{} is best on \sFoldWinsOne{} of \sFoldTotalOne{} folds and second on the other \sFoldSecondOne{}. The count is not a significance test. Several wins, such as iSAID fold 1 (+1.00) and PASCAL-5$^i$ fold 3 (+1.24), and the loss on PASCAL-Part fold 0 ($-0.35$) are smaller than the largest benchmark-level seed standard deviation (\sSeedSDmax{}, Section~\ref{app:seed}).

Across the natural-image folds, the rank correlation between the best prior's score and \ours{}'s margin is $\sFoldRhoNatOne$ at one shot and $\sFoldRhoNatFive$ at five. Most of it lies between the four benchmarks: with each fold centered on its benchmark's means, it is $\sFoldRhoNatWithinOne$ and $\sFoldRhoNatWithinFive$. At one shot, the priors score lowest on KITTI and LVIS-92$^i$ and highest on PASCAL-5$^i$, so this relation reproduces the complexity ordering of main-paper Section~4.1. At five shots, the relation persists but the ordering does not, because M2C rises on KITTI (Section~\ref{app:main-5shot}). The margin therefore follows how hard a benchmark is for the best prior rather than category complexity as such. Only KITTI separates the two.

Outside natural images, the relation holds only between benchmarks. The part and cross-domain folds of Tables~\ref{tab:supp-perfold1} and~\ref{tab:supp-perfold5} give $\sFoldRhoOthOne$ at one shot and $\sFoldRhoOthFive$ at five, but \sFoldRhoOthWithinOne{} and $\sFoldRhoOthWithinFive$ with each fold centered on its benchmark's means. The OmniCrack datasets show none at one shot (\sFoldRhoCrackOne{}). Pooled over all \sFolds{} folds, which mix these domains, the correlation is \sFoldRhoOne{} ($\sFoldRhoFive$ at five shots).

Among the benchmarks of Table~\ref{tab:supp-perfold1} with several folds, the margin stays large on every fold of the two with the most object categories and varies most on PASCAL-Part. It ranges from \sMargLvisMinOne{} to \sMargLvisMaxOne{} on LVIS-92$^i$ and \sMargCocoMinOne{} to \sMargCocoMaxOne{} on COCO-20$^i$. PASCAL-Part is the only one of these benchmarks where \ours{} loses a fold. Its margins range from $\sMargPpartMinOne$ to \sMargPpartMaxOne{} across folds with different part vocabularies. INSID3, the strongest prior on both part benchmarks, leads on folds 0 and 2 of PASCAL-Part.

\begin{table}[!htbp]
\centering
\scriptsize
\setlength{\tabcolsep}{2.4pt}
\renewcommand{\arraystretch}{1.08}
\resizebox{\linewidth}{!}{%
\begin{tabular}{@{}llrrrrrrrrrr r@{}}
\toprule
 & Fold & PerSAM & PerSAM-F & PR-MaGIC & Matcher & \textcolor{cGF}{GF-SAM} & \textcolor{cFSS}{FSS-SAM3} & \textcolor{cM2C}{M2C} & \textcolor{cINS}{INSID3} & \textcolor{cPOSL}{AwSAM-lite} & \textcolor{cPOS}{AwSAM} & $\Delta_{\text{prior}}$ \\
\midrule
\multirow{5}{*}{PASCAL-5$^i$} & 0 & 53.50 & 48.87 & 64.84 & 66.97 & \textcolor{cGF}{71.06} & \textcolor{cFSS}{\underline{75.98}} & \textcolor{cM2C}{70.91} & \textcolor{cINS}{64.17} & \textcolor{cPOSL}{86.95} & \textcolor{cPOS}{\textbf{84.70}} & \textcolor{cPOS}{+8.72} \\
 & 1 & 55.28 & 52.76 & 67.93 & 70.30 & \textcolor{cGF}{75.34} & \textcolor{cFSS}{\underline{79.28}} & \textcolor{cM2C}{76.12} & \textcolor{cINS}{72.68} & \textcolor{cPOSL}{89.85} & \textcolor{cPOS}{\textbf{88.70}} & \textcolor{cPOS}{+9.42} \\
 & 2 & 46.83 & 48.73 & 66.29 & 66.64 & \textcolor{cGF}{68.43} & \textcolor{cFSS}{\underline{82.30}} & \textcolor{cM2C}{72.14} & \textcolor{cINS}{69.64} & \textcolor{cPOSL}{87.97} & \textcolor{cPOS}{\textbf{87.77}} & \textcolor{cPOS}{+5.48} \\
 & 3 & 41.23 & 39.35 & 62.49 & 67.70 & \textcolor{cGF}{72.39} & \textcolor{cFSS}{\underline{84.72}} & \textcolor{cM2C}{65.68} & \textcolor{cINS}{67.43} & \textcolor{cPOSL}{87.10} & \textcolor{cPOS}{\textbf{85.97}} & \textcolor{cPOS}{+1.24} \\
 & \textit{SD} & 5.58 & 4.94 & 2.00 & 1.44 & \textcolor{cGF}{2.49} & \textcolor{cFSS}{3.28} & \textcolor{cM2C}{3.73} & \textcolor{cINS}{3.11} & \textcolor{cPOSL}{1.16} & \textcolor{cPOS}{1.56} & \\
\midrule
\multirow{5}{*}{COCO-20$^i$} & 0 & 22.17 & 21.63 & 41.33 & 51.34 & \textcolor{cGF}{56.46} & \textcolor{cFSS}{\underline{56.81}} & \textcolor{cM2C}{47.12} & \textcolor{cINS}{55.54} & \textcolor{cPOSL}{65.29} & \textcolor{cPOS}{\textbf{67.37}} & \textcolor{cPOS}{+10.57} \\
 & 1 & 23.58 & 24.03 & 46.63 & 52.25 & \textcolor{cGF}{\underline{61.45}} & \textcolor{cFSS}{55.49} & \textcolor{cM2C}{50.05} & \textcolor{cINS}{60.34} & \textcolor{cPOSL}{68.42} & \textcolor{cPOS}{\textbf{69.88}} & \textcolor{cPOS}{+8.43} \\
 & 2 & 21.60 & 22.89 & 45.52 & 51.47 & \textcolor{cGF}{\underline{59.00}} & \textcolor{cFSS}{53.98} & \textcolor{cM2C}{52.71} & \textcolor{cINS}{55.23} & \textcolor{cPOSL}{66.57} & \textcolor{cPOS}{\textbf{70.37}} & \textcolor{cPOS}{+11.37} \\
 & 3 & 20.73 & 22.11 & 45.70 & 52.36 & \textcolor{cGF}{\underline{57.06}} & \textcolor{cFSS}{55.85} & \textcolor{cM2C}{52.49} & \textcolor{cINS}{55.86} & \textcolor{cPOSL}{64.19} & \textcolor{cPOS}{\textbf{68.16}} & \textcolor{cPOS}{+11.11} \\
 & \textit{SD} & 1.04 & 0.91 & 2.05 & 0.46 & \textcolor{cGF}{1.95} & \textcolor{cFSS}{1.02} & \textcolor{cM2C}{2.26} & \textcolor{cINS}{2.09} & \textcolor{cPOSL}{1.57} & \textcolor{cPOS}{1.22} & \\
\midrule
\multirow{11}{*}{LVIS-92$^i$} & 0 & 12.94 & 12.11 & 22.68 & 31.12 & \textcolor{cGF}{30.96} & \textcolor{cFSS}{29.26} & \textcolor{cM2C}{32.28} & \textcolor{cINS}{\underline{39.45}} & \textcolor{cPOSL}{43.52} & \textcolor{cPOS}{\textbf{52.10}} & \textcolor{cPOS}{+12.65} \\
 & 1 & 13.51 & 13.70 & 24.33 & 30.74 & \textcolor{cGF}{38.13} & \textcolor{cFSS}{32.83} & \textcolor{cM2C}{37.89} & \textcolor{cINS}{\underline{40.56}} & \textcolor{cPOSL}{51.13} & \textcolor{cPOS}{\textbf{58.96}} & \textcolor{cPOS}{+18.40} \\
 & 2 & 11.17 & 12.27 & 23.18 & 34.21 & \textcolor{cGF}{36.71} & \textcolor{cFSS}{30.11} & \textcolor{cM2C}{34.52} & \textcolor{cINS}{\underline{42.51}} & \textcolor{cPOSL}{48.96} & \textcolor{cPOS}{\textbf{53.96}} & \textcolor{cPOS}{+11.45} \\
 & 3 & 11.68 & 12.73 & 28.57 & 37.36 & \textcolor{cGF}{39.60} & \textcolor{cFSS}{35.60} & \textcolor{cM2C}{38.74} & \textcolor{cINS}{\underline{44.88}} & \textcolor{cPOSL}{52.59} & \textcolor{cPOS}{\textbf{61.69}} & \textcolor{cPOS}{+16.81} \\
 & 4 & 8.86 & 9.89 & 20.17 & 29.87 & \textcolor{cGF}{30.30} & \textcolor{cFSS}{29.44} & \textcolor{cM2C}{33.06} & \textcolor{cINS}{\underline{37.31}} & \textcolor{cPOSL}{45.25} & \textcolor{cPOS}{\textbf{53.50}} & \textcolor{cPOS}{+16.19} \\
 & 5 & 12.01 & 12.66 & 25.37 & 33.40 & \textcolor{cGF}{36.78} & \textcolor{cFSS}{33.41} & \textcolor{cM2C}{35.86} & \textcolor{cINS}{\underline{43.98}} & \textcolor{cPOSL}{48.36} & \textcolor{cPOS}{\textbf{57.33}} & \textcolor{cPOS}{+13.35} \\
 & 6 & 12.31 & 12.66 & 26.13 & 34.84 & \textcolor{cGF}{39.17} & \textcolor{cFSS}{29.73} & \textcolor{cM2C}{32.36} & \textcolor{cINS}{\underline{44.06}} & \textcolor{cPOSL}{47.41} & \textcolor{cPOS}{\textbf{58.23}} & \textcolor{cPOS}{+14.16} \\
 & 7 & 11.18 & 12.30 & 24.68 & 33.37 & \textcolor{cGF}{35.44} & \textcolor{cFSS}{33.14} & \textcolor{cM2C}{33.32} & \textcolor{cINS}{\underline{42.84}} & \textcolor{cPOSL}{46.06} & \textcolor{cPOS}{\textbf{56.07}} & \textcolor{cPOS}{+13.23} \\
 & 8 & 12.40 & 13.35 & 22.86 & 32.43 & \textcolor{cGF}{32.70} & \textcolor{cFSS}{31.00} & \textcolor{cM2C}{36.29} & \textcolor{cINS}{\underline{41.76}} & \textcolor{cPOSL}{48.35} & \textcolor{cPOS}{\textbf{57.05}} & \textcolor{cPOS}{+15.29} \\
 & 9 & 10.44 & 12.64 & 22.52 & 29.21 & \textcolor{cGF}{30.74} & \textcolor{cFSS}{27.97} & \textcolor{cM2C}{29.96} & \textcolor{cINS}{\underline{38.89}} & \textcolor{cPOSL}{44.26} & \textcolor{cPOS}{\textbf{51.44}} & \textcolor{cPOS}{+12.55} \\
 & \textit{SD} & 1.26 & 0.96 & 2.20 & 2.37 & \textcolor{cGF}{3.41} & \textcolor{cFSS}{2.27} & \textcolor{cM2C}{2.61} & \textcolor{cINS}{2.37} & \textcolor{cPOSL}{2.76} & \textcolor{cPOS}{3.09} & \\
\midrule
\multirow{1}{*}{KITTI} & 0 & 16.18 & 14.05 & 19.86 & 19.53 & \textcolor{cGF}{27.99} & \textcolor{cFSS}{30.74} & \textcolor{cM2C}{\underline{34.58}} & \textcolor{cINS}{32.81} & \textcolor{cPOSL}{49.51} & \textcolor{cPOS}{\textbf{51.74}} & \textcolor{cPOS}{+17.16} \\
\midrule
\multirow{5}{*}{PASCAL-Part} & 0 & 22.30 & 19.75 & 29.97 & 39.04 & \textcolor{cGF}{34.49} & \textcolor{cFSS}{20.87} & \textcolor{cM2C}{31.91} & \textcolor{cINS}{\textbf{47.39}} & \textcolor{cPOSL}{37.77} & \textcolor{cPOS}{\underline{47.04}} & \textcolor{cNEG}{-0.35} \\
 & 1 & 48.76 & 47.74 & \underline{64.43} & 58.53 & \textcolor{cGF}{57.99} & \textcolor{cFSS}{50.49} & \textcolor{cM2C}{54.83} & \textcolor{cINS}{49.46} & \textcolor{cPOSL}{66.97} & \textcolor{cPOS}{\textbf{70.12}} & \textcolor{cPOS}{+5.69} \\
 & 2 & 22.02 & 22.08 & 31.24 & 35.03 & \textcolor{cGF}{37.96} & \textcolor{cFSS}{28.57} & \textcolor{cM2C}{25.85} & \textcolor{cINS}{\textbf{47.79}} & \textcolor{cPOSL}{39.77} & \textcolor{cPOS}{\underline{46.06}} & \textcolor{cNEG}{-1.74} \\
 & 3 & 33.48 & 32.94 & 45.66 & 47.94 & \textcolor{cGF}{54.02} & \textcolor{cFSS}{45.98} & \textcolor{cM2C}{48.75} & \textcolor{cINS}{\underline{56.30}} & \textcolor{cPOSL}{58.14} & \textcolor{cPOS}{\textbf{65.46}} & \textcolor{cPOS}{+9.16} \\
 & \textit{SD} & 10.91 & 11.06 & 13.91 & 9.04 & \textcolor{cGF}{10.07} & \textcolor{cFSS}{12.17} & \textcolor{cM2C}{11.85} & \textcolor{cINS}{3.59} & \textcolor{cPOSL}{12.32} & \textcolor{cPOS}{10.75} & \\
\midrule
\multirow{5}{*}{PACO-Part} & 0 & 20.16 & 19.03 & 27.57 & 30.85 & \textcolor{cGF}{32.78} & \textcolor{cFSS}{19.24} & \textcolor{cM2C}{25.99} & \textcolor{cINS}{\underline{33.66}} & \textcolor{cPOSL}{35.76} & \textcolor{cPOS}{\textbf{41.80}} & \textcolor{cPOS}{+8.14} \\
 & 1 & 19.09 & 19.17 & 30.04 & 34.95 & \textcolor{cGF}{34.77} & \textcolor{cFSS}{21.12} & \textcolor{cM2C}{29.68} & \textcolor{cINS}{\underline{40.38}} & \textcolor{cPOSL}{37.99} & \textcolor{cPOS}{\textbf{47.40}} & \textcolor{cPOS}{+7.02} \\
 & 2 & 21.99 & 20.81 & 33.23 & 35.15 & \textcolor{cGF}{\underline{39.38}} & \textcolor{cFSS}{21.63} & \textcolor{cM2C}{29.07} & \textcolor{cINS}{38.87} & \textcolor{cPOSL}{36.39} & \textcolor{cPOS}{\textbf{46.93}} & \textcolor{cPOS}{+7.54} \\
 & 3 & 20.14 & 21.66 & 30.50 & 32.92 & \textcolor{cGF}{\underline{37.10}} & \textcolor{cFSS}{20.53} & \textcolor{cM2C}{31.44} & \textcolor{cINS}{36.11} & \textcolor{cPOSL}{35.18} & \textcolor{cPOS}{\textbf{41.48}} & \textcolor{cPOS}{+4.38} \\
 & \textit{SD} & 1.04 & 1.11 & 2.01 & 1.75 & \textcolor{cGF}{2.48} & \textcolor{cFSS}{0.89} & \textcolor{cM2C}{1.97} & \textcolor{cINS}{2.58} & \textcolor{cPOSL}{1.05} & \textcolor{cPOS}{2.77} & \\
\midrule
\multirow{1}{*}{Chest X-ray} & 0 & 32.83 & 43.47 & 76.42 & 72.70 & \textcolor{cGF}{54.47} & \textcolor{cFSS}{\underline{87.90}} & \textcolor{cM2C}{82.82} & \textcolor{cINS}{80.36} & \textcolor{cPOSL}{89.40} & \textcolor{cPOS}{\textbf{90.42}} & \textcolor{cPOS}{+2.51} \\
\midrule
\multirow{1}{*}{ISIC} & 0 & 22.01 & 22.20 & 39.90 & 38.88 & \textcolor{cGF}{48.87} & \textcolor{cFSS}{\textbf{68.08}} & \textcolor{cM2C}{54.13} & \textcolor{cINS}{56.12} & \textcolor{cPOSL}{66.11} & \textcolor{cPOS}{\underline{64.76}} & \textcolor{cNEG}{-3.32} \\
\midrule
\multirow{1}{*}{SUIM} & 0 & 28.55 & 28.25 & 40.69 & 39.27 & \textcolor{cGF}{\underline{55.20}} & \textcolor{cFSS}{39.29} & \textcolor{cM2C}{45.98} & \textcolor{cINS}{54.62} & \textcolor{cPOSL}{61.21} & \textcolor{cPOS}{\textbf{62.18}} & \textcolor{cPOS}{+6.98} \\
\midrule
\multirow{4}{*}{iSAID} & 0 & 23.41 & 22.47 & 37.45 & 37.30 & \textcolor{cGF}{56.89} & \textcolor{cFSS}{32.30} & \textcolor{cM2C}{51.32} & \textcolor{cINS}{\underline{60.47}} & \textcolor{cPOSL}{57.88} & \textcolor{cPOS}{\textbf{63.43}} & \textcolor{cPOS}{+2.96} \\
 & 1 & 13.08 & 14.61 & 24.58 & 23.41 & \textcolor{cGF}{36.74} & \textcolor{cFSS}{23.51} & \textcolor{cM2C}{28.16} & \textcolor{cINS}{\underline{41.34}} & \textcolor{cPOSL}{37.84} & \textcolor{cPOS}{\textbf{42.33}} & \textcolor{cPOS}{+1.00} \\
 & 2 & 24.52 & 24.59 & 38.84 & 38.72 & \textcolor{cGF}{51.98} & \textcolor{cFSS}{34.79} & \textcolor{cM2C}{49.53} & \textcolor{cINS}{\underline{54.06}} & \textcolor{cPOSL}{58.69} & \textcolor{cPOS}{\textbf{59.47}} & \textcolor{cPOS}{+5.42} \\
 & \textit{SD} & 5.15 & 4.29 & 6.42 & 6.91 & \textcolor{cGF}{8.58} & \textcolor{cFSS}{4.84} & \textcolor{cM2C}{10.52} & \textcolor{cINS}{7.95} & \textcolor{cPOSL}{9.64} & \textcolor{cPOS}{9.16} & \\
\midrule
\multirow{1}{*}{RSDD} & 0 & 18.16 & 20.04 & 28.44 & 24.65 & \textcolor{cGF}{25.51} & \textcolor{cFSS}{29.63} & \textcolor{cM2C}{29.19} & \textcolor{cINS}{\underline{33.97}} & \textcolor{cPOSL}{44.70} & \textcolor{cPOS}{\textbf{46.72}} & \textcolor{cPOS}{+12.75} \\
\bottomrule
\end{tabular}}
\caption{\textbf{One-shot mIoU on every fold} of eleven benchmarks (OmniCrack, whose folds are separate datasets, is in Table~\ref{tab:supp-omnicrack}). \emph{SD} is the population standard deviation over folds; \textbf{bold} best and \underline{underline} second per fold, AwSAM-lite shown but not ranked; $\Delta_{\text{prior}}$ is AwSAM minus the best prior on that fold.}
\label{tab:supp-perfold1}
\end{table}

\subsection{Five-Shot Results per Fold}
\label{app:main-5shot}

\ours{} still leads all four priors on \sFoldWinsFive{} of \sFoldTotalFive{} folds and is second on the other \sFoldSecondFive{} (Table~\ref{tab:supp-perfold5}; Section~\ref{app:omnicrack}). Several margins also lie below the largest one-shot seed standard deviation, such as the wins on PASCAL-5$^i$ fold 0 (+0.23) and PASCAL-Part fold 2 (+0.70) and the loss on ISIC ($-0.91$).

More supports change the margins in both directions. They narrow most on KITTI, from +17.16 to +5.14, because M2C rises there from 34.58 to 59.37. KITTI's five-shot margin falls below every COCO-20$^i$ and LVIS-92$^i$ fold (Section~\ref{app:main-1shot}). The margins also narrow on RSDD (from +12.75 to +8.10) and on every LVIS-92$^i$ and COCO-20$^i$ fold, to five-shot margins from \sMargLvisMinFive{} to \sMargLvisMaxFive{} and from \sMargCocoMinFive{} to \sMargCocoMaxFive{}, respectively. They widen on SUIM (from +6.98 to +9.55), on every iSAID fold and on OmniCrack (from +2.99 to +6.82). On PASCAL-Part, they rise on folds 0 and 2 and fall on folds 1 and 3, to a range of $\sMargPpartMinFive$ to \sMargPpartMaxFive{}.

\begin{table}[!htbp]
\centering
\scriptsize
\setlength{\tabcolsep}{4pt}
\renewcommand{\arraystretch}{1.08}
\begin{tabular}{@{}llrrrrrr r@{}}
\toprule
 & Fold & \textcolor{cGF}{GF-SAM} & \textcolor{cFSS}{FSS-SAM3} & \textcolor{cINS}{INSID3} & \textcolor{cM2C}{M2C} & \textcolor{cPOSL}{AwSAM-lite} & \textcolor{cPOS}{AwSAM} & $\Delta_{\text{prior}}$ \\
\midrule
\multirow{5}{*}{PASCAL-5$^i$} & 0 & \textcolor{cGF}{81.23} & \textcolor{cFSS}{\underline{85.37}} & \textcolor{cINS}{79.47} & \textcolor{cM2C}{79.71} & \textcolor{cPOSL}{87.93} & \textcolor{cPOS}{\textbf{85.60}} & \textcolor{cPOS}{+0.23} \\
 & 1 & \textcolor{cGF}{86.22} & \textcolor{cFSS}{\underline{88.92}} & \textcolor{cINS}{82.86} & \textcolor{cM2C}{85.79} & \textcolor{cPOSL}{93.73} & \textcolor{cPOS}{\textbf{92.58}} & \textcolor{cPOS}{+3.66} \\
 & 2 & \textcolor{cGF}{79.57} & \textcolor{cFSS}{84.91} & \textcolor{cINS}{80.44} & \textcolor{cM2C}{\underline{85.30}} & \textcolor{cPOSL}{93.18} & \textcolor{cPOS}{\textbf{91.11}} & \textcolor{cPOS}{+5.81} \\
 & 3 & \textcolor{cGF}{82.13} & \textcolor{cFSS}{\underline{89.05}} & \textcolor{cINS}{77.38} & \textcolor{cM2C}{82.60} & \textcolor{cPOSL}{92.63} & \textcolor{cPOS}{\textbf{92.51}} & \textcolor{cPOS}{+3.45} \\
 & \textit{SD} & \textcolor{cGF}{2.45} & \textcolor{cFSS}{1.93} & \textcolor{cINS}{1.97} & \textcolor{cM2C}{2.43} & \textcolor{cPOSL}{2.31} & \textcolor{cPOS}{2.86} & \\
\midrule
\multirow{5}{*}{COCO-20$^i$} & 0 & \textcolor{cGF}{67.54} & \textcolor{cFSS}{\underline{69.63}} & \textcolor{cINS}{64.44} & \textcolor{cM2C}{66.55} & \textcolor{cPOSL}{75.12} & \textcolor{cPOS}{\textbf{76.40}} & \textcolor{cPOS}{+6.78} \\
 & 1 & \textcolor{cGF}{\underline{70.19}} & \textcolor{cFSS}{70.15} & \textcolor{cINS}{66.68} & \textcolor{cM2C}{65.84} & \textcolor{cPOSL}{73.99} & \textcolor{cPOS}{\textbf{76.30}} & \textcolor{cPOS}{+6.11} \\
 & 2 & \textcolor{cGF}{64.70} & \textcolor{cFSS}{\underline{68.26}} & \textcolor{cINS}{64.96} & \textcolor{cM2C}{64.27} & \textcolor{cPOSL}{73.63} & \textcolor{cPOS}{\textbf{75.65}} & \textcolor{cPOS}{+7.39} \\
 & 3 & \textcolor{cGF}{65.56} & \textcolor{cFSS}{\underline{67.93}} & \textcolor{cINS}{62.58} & \textcolor{cM2C}{65.71} & \textcolor{cPOSL}{73.10} & \textcolor{cPOS}{\textbf{74.33}} & \textcolor{cPOS}{+6.40} \\
 & \textit{SD} & \textcolor{cGF}{2.11} & \textcolor{cFSS}{0.92} & \textcolor{cINS}{1.46} & \textcolor{cM2C}{0.83} & \textcolor{cPOSL}{0.74} & \textcolor{cPOS}{0.83} & \\
\midrule
\multirow{11}{*}{LVIS-92$^i$} & 0 & \textcolor{cGF}{41.85} & \textcolor{cFSS}{42.59} & \textcolor{cINS}{44.43} & \textcolor{cM2C}{\underline{50.16}} & \textcolor{cPOSL}{55.07} & \textcolor{cPOS}{\textbf{62.62}} & \textcolor{cPOS}{+12.46} \\
 & 1 & \textcolor{cGF}{38.19} & \textcolor{cFSS}{43.97} & \textcolor{cINS}{40.26} & \textcolor{cM2C}{\underline{53.81}} & \textcolor{cPOSL}{56.17} & \textcolor{cPOS}{\textbf{61.51}} & \textcolor{cPOS}{+7.71} \\
 & 2 & \textcolor{cGF}{50.09} & \textcolor{cFSS}{55.07} & \textcolor{cINS}{50.57} & \textcolor{cM2C}{\underline{58.77}} & \textcolor{cPOSL}{64.31} & \textcolor{cPOS}{\textbf{68.12}} & \textcolor{cPOS}{+9.35} \\
 & 3 & \textcolor{cGF}{42.89} & \textcolor{cFSS}{46.49} & \textcolor{cINS}{44.86} & \textcolor{cM2C}{\underline{56.24}} & \textcolor{cPOSL}{59.26} & \textcolor{cPOS}{\textbf{66.11}} & \textcolor{cPOS}{+9.87} \\
 & 4 & \textcolor{cGF}{41.97} & \textcolor{cFSS}{44.55} & \textcolor{cINS}{44.20} & \textcolor{cM2C}{\underline{50.81}} & \textcolor{cPOSL}{58.43} & \textcolor{cPOS}{\textbf{62.74}} & \textcolor{cPOS}{+11.93} \\
 & 5 & \textcolor{cGF}{46.72} & \textcolor{cFSS}{49.12} & \textcolor{cINS}{48.13} & \textcolor{cM2C}{\underline{58.33}} & \textcolor{cPOSL}{64.47} & \textcolor{cPOS}{\textbf{68.57}} & \textcolor{cPOS}{+10.23} \\
 & 6 & \textcolor{cGF}{46.23} & \textcolor{cFSS}{49.66} & \textcolor{cINS}{45.79} & \textcolor{cM2C}{\underline{55.44}} & \textcolor{cPOSL}{61.82} & \textcolor{cPOS}{\textbf{67.91}} & \textcolor{cPOS}{+12.47} \\
 & 7 & \textcolor{cGF}{42.39} & \textcolor{cFSS}{48.00} & \textcolor{cINS}{43.18} & \textcolor{cM2C}{\underline{52.30}} & \textcolor{cPOSL}{57.58} & \textcolor{cPOS}{\textbf{64.24}} & \textcolor{cPOS}{+11.94} \\
 & 8 & \textcolor{cGF}{44.20} & \textcolor{cFSS}{43.04} & \textcolor{cINS}{46.76} & \textcolor{cM2C}{\underline{54.83}} & \textcolor{cPOSL}{61.48} & \textcolor{cPOS}{\textbf{66.04}} & \textcolor{cPOS}{+11.20} \\
 & 9 & \textcolor{cGF}{49.32} & \textcolor{cFSS}{48.24} & \textcolor{cINS}{50.75} & \textcolor{cM2C}{\underline{58.71}} & \textcolor{cPOSL}{65.74} & \textcolor{cPOS}{\textbf{69.24}} & \textcolor{cPOS}{+10.53} \\
 & \textit{SD} & \textcolor{cGF}{3.50} & \textcolor{cFSS}{3.60} & \textcolor{cINS}{3.10} & \textcolor{cM2C}{3.01} & \textcolor{cPOSL}{3.51} & \textcolor{cPOS}{2.64} & \\
\midrule
\multirow{1}{*}{KITTI} & 0 & \textcolor{cGF}{37.70} & \textcolor{cFSS}{42.63} & \textcolor{cINS}{41.24} & \textcolor{cM2C}{\underline{59.37}} & \textcolor{cPOSL}{60.39} & \textcolor{cPOS}{\textbf{64.51}} & \textcolor{cPOS}{+5.14} \\
\midrule
\multirow{5}{*}{PASCAL-Part} & 0 & \textcolor{cGF}{40.20} & \textcolor{cFSS}{43.84} & \textcolor{cINS}{53.36} & \textcolor{cM2C}{\textbf{54.17}} & \textcolor{cPOSL}{45.77} & \textcolor{cPOS}{\underline{53.95}} & \textcolor{cNEG}{-0.22} \\
 & 1 & \textcolor{cGF}{66.14} & \textcolor{cFSS}{70.45} & \textcolor{cINS}{63.34} & \textcolor{cM2C}{\underline{76.14}} & \textcolor{cPOSL}{78.92} & \textcolor{cPOS}{\textbf{78.64}} & \textcolor{cPOS}{+2.49} \\
 & 2 & \textcolor{cGF}{46.34} & \textcolor{cFSS}{44.74} & \textcolor{cINS}{\underline{55.20}} & \textcolor{cM2C}{47.82} & \textcolor{cPOSL}{50.28} & \textcolor{cPOS}{\textbf{55.90}} & \textcolor{cPOS}{+0.70} \\
 & 3 & \textcolor{cGF}{62.72} & \textcolor{cFSS}{66.26} & \textcolor{cINS}{63.76} & \textcolor{cM2C}{\underline{67.28}} & \textcolor{cPOSL}{67.55} & \textcolor{cPOS}{\textbf{73.02}} & \textcolor{cPOS}{+5.75} \\
 & \textit{SD} & \textcolor{cGF}{10.87} & \textcolor{cFSS}{12.13} & \textcolor{cINS}{4.68} & \textcolor{cM2C}{11.05} & \textcolor{cPOSL}{13.33} & \textcolor{cPOS}{10.66} & \\
\midrule
\multirow{5}{*}{PACO-Part} & 0 & \textcolor{cGF}{34.69} & \textcolor{cFSS}{32.68} & \textcolor{cINS}{38.64} & \textcolor{cM2C}{\underline{41.22}} & \textcolor{cPOSL}{41.59} & \textcolor{cPOS}{\textbf{47.08}} & \textcolor{cPOS}{+5.86} \\
 & 1 & \textcolor{cGF}{41.75} & \textcolor{cFSS}{39.65} & \textcolor{cINS}{49.46} & \textcolor{cM2C}{\underline{50.45}} & \textcolor{cPOSL}{48.34} & \textcolor{cPOS}{\textbf{55.81}} & \textcolor{cPOS}{+5.37} \\
 & 2 & \textcolor{cGF}{44.04} & \textcolor{cFSS}{40.89} & \textcolor{cINS}{44.39} & \textcolor{cM2C}{\underline{46.15}} & \textcolor{cPOSL}{50.00} & \textcolor{cPOS}{\textbf{57.98}} & \textcolor{cPOS}{+11.83} \\
 & 3 & \textcolor{cGF}{43.60} & \textcolor{cFSS}{40.28} & \textcolor{cINS}{46.96} & \textcolor{cM2C}{\underline{47.40}} & \textcolor{cPOSL}{50.75} & \textcolor{cPOS}{\textbf{55.79}} & \textcolor{cPOS}{+8.38} \\
 & \textit{SD} & \textcolor{cGF}{3.75} & \textcolor{cFSS}{3.32} & \textcolor{cINS}{4.02} & \textcolor{cM2C}{3.32} & \textcolor{cPOSL}{3.62} & \textcolor{cPOS}{4.19} & \\
\midrule
\multirow{1}{*}{Chest X-ray} & 0 & \textcolor{cGF}{53.11} & \textcolor{cFSS}{71.96} & \textcolor{cINS}{78.90} & \textcolor{cM2C}{\underline{87.97}} & \textcolor{cPOSL}{91.09} & \textcolor{cPOS}{\textbf{91.62}} & \textcolor{cPOS}{+3.65} \\
\midrule
\multirow{1}{*}{ISIC} & 0 & \textcolor{cGF}{59.03} & \textcolor{cFSS}{\textbf{75.06}} & \textcolor{cINS}{66.12} & \textcolor{cM2C}{70.60} & \textcolor{cPOSL}{76.32} & \textcolor{cPOS}{\underline{74.15}} & \textcolor{cNEG}{-0.91} \\
\midrule
\multirow{1}{*}{SUIM} & 0 & \textcolor{cGF}{61.93} & \textcolor{cFSS}{56.93} & \textcolor{cINS}{\underline{63.22}} & \textcolor{cM2C}{60.80} & \textcolor{cPOSL}{70.35} & \textcolor{cPOS}{\textbf{72.77}} & \textcolor{cPOS}{+9.55} \\
\midrule
\multirow{4}{*}{iSAID} & 0 & \textcolor{cGF}{63.02} & \textcolor{cFSS}{47.51} & \textcolor{cINS}{\underline{67.85}} & \textcolor{cM2C}{65.29} & \textcolor{cPOSL}{68.03} & \textcolor{cPOS}{\textbf{72.45}} & \textcolor{cPOS}{+4.60} \\
 & 1 & \textcolor{cGF}{41.61} & \textcolor{cFSS}{36.20} & \textcolor{cINS}{\underline{47.53}} & \textcolor{cM2C}{43.01} & \textcolor{cPOSL}{50.19} & \textcolor{cPOS}{\textbf{55.11}} & \textcolor{cPOS}{+7.58} \\
 & 2 & \textcolor{cGF}{60.11} & \textcolor{cFSS}{51.90} & \textcolor{cINS}{59.61} & \textcolor{cM2C}{\underline{65.51}} & \textcolor{cPOSL}{71.04} & \textcolor{cPOS}{\textbf{74.12}} & \textcolor{cPOS}{+8.61} \\
 & \textit{SD} & \textcolor{cGF}{9.48} & \textcolor{cFSS}{6.61} & \textcolor{cINS}{8.35} & \textcolor{cM2C}{10.56} & \textcolor{cPOSL}{9.20} & \textcolor{cPOS}{8.59} & \\
\midrule
\multirow{1}{*}{RSDD} & 0 & \textcolor{cGF}{25.50} & \textcolor{cFSS}{37.30} & \textcolor{cINS}{35.74} & \textcolor{cM2C}{\underline{47.30}} & \textcolor{cPOSL}{51.86} & \textcolor{cPOS}{\textbf{55.39}} & \textcolor{cPOS}{+8.10} \\
\bottomrule
\end{tabular}
\caption{\textbf{Five-shot mIoU on every fold} of eleven benchmarks (OmniCrack, whose folds are separate datasets, is in Table~\ref{tab:supp-omnicrack}). \emph{SD} is the population standard deviation over folds; \textbf{bold} best and \underline{underline} second per fold, AwSAM-lite shown but not ranked; $\Delta_{\text{prior}}$ is AwSAM minus the best prior on that fold.}
\label{tab:supp-perfold5}
\end{table}

\FloatBarrier

\subsubsection{Trained Methods (SANSA and SegIC)}
\label{app:baselines-trained}
SANSA~\citep{cuttano2025sansa} and SegIC~\citep{meng2024segic} are trained on labeled classes, so main-paper Table~1 shows them unranked. Each runs from its released code and its only public weights, with visual prompts only, on our frozen episodes, and is scored like every other method. SegIC's release has no multi-shot inference, so it runs at one shot only. Their training data overlaps four of our benchmarks (Table~\ref{tab:supp-generalists}). On COCO-20$^i$, every class is a training class, and 74\% (SANSA) and 87\% (SegIC) of the one-shot query images are training images. COCO-20$^i$ is also the only benchmark on which either leads \ours{}.

\begin{table}[!htbp]
\centering
\scriptsize
\setlength{\tabcolsep}{4pt}
\renewcommand{\arraystretch}{1.08}
\begin{tabular}{@{}ll ccc rrr@{}}
\toprule
 & & \multicolumn{3}{c}{Benchmark classes in training} & \multicolumn{3}{c}{Query image in training (\%)} \\
\cmidrule(lr){3-5}\cmidrule(l){6-8}
Method & Training data & COCO-20$^i$ & LVIS-92$^i$ & PACO-Part & COCO-20$^i$ & LVIS-92$^i$ & PACO-Part \\
\midrule
SANSA & COCO, LVIS, PACO, ADE20K & 80/80 & 906/920 & 250/303 & 74 & 51 & 53 \\
SegIC & COCO, LVIS, ADE20K & 80/80 & almost all & -- & 87 & 77 & 77 \\
Learned encoder & COCO (80 classes) & 80/80 & partly & -- & 87 & 77 & 76 \\
\bottomrule
\end{tabular}
\caption{\textbf{Training data of the trained methods against our benchmarks} (one shot). All 20 PASCAL-5$^i$ classes are COCO classes; its images are not in any training set.}
\label{tab:supp-generalists}
\end{table}

\subsection{OmniCrack by Dataset}
\label{app:omnicrack}

\ours{} is best on \sCrackWinsOne{} of the 16 OmniCrack datasets at one shot, and M2C leads on the other four (Table~\ref{tab:supp-omnicrack}). The datasets contains imagery from different surfaces and resolutions, from pavement (CRACK500, GAPS384) to masonry, ceramics and drone imagery (UAV75). Support and query always come from the same dataset. Five supports help unevenly. \ours{} gains \sCrackBestGain{} on \sCrackBestGainName{} but falls on \sCrackNegN{} datasets, which suggests that extra supports from the same dataset can show a different crack appearance than the query's.

\begin{table}[!htbp]
\centering
\scriptsize
\setlength{\tabcolsep}{3.2pt}
\renewcommand{\arraystretch}{1.08}
\resizebox{\linewidth}{!}{%
\begin{tabular}{@{}lrrrrrrrrrrr@{}}
\toprule
 & \multicolumn{7}{c}{\textit{one shot}} & \multicolumn{4}{c}{\textit{five shots}} \\
\cmidrule(lr){2-8}\cmidrule(l){9-12}
Dataset & \textcolor{cGF}{GF-SAM} & \textcolor{cFSS}{FSS-SAM3} & \textcolor{cM2C}{M2C} & \textcolor{cINS}{INSID3} & \textcolor{cPOSL}{AwSAM-lite} & \textcolor{cPOS}{AwSAM} & $\Delta_{\text{prior}}$ & \textcolor{cM2C}{M2C} & \textcolor{cPOSL}{AwSAM-lite} & \textcolor{cPOS}{AwSAM} & $\Delta_{\text{prior}}$ \\
\midrule
BCL & \textcolor{cGF}{16.25} & \textcolor{cFSS}{\underline{35.62}} & \textcolor{cM2C}{32.00} & \textcolor{cINS}{28.29} & \textcolor{cPOSL}{33.93} & \textcolor{cPOS}{\textbf{37.66}} & \textcolor{cPOS}{+2.04} & \textcolor{cM2C}{\underline{42.11}} & \textcolor{cPOSL}{42.72} & \textcolor{cPOS}{\textbf{46.24}} & \textcolor{cPOS}{+4.14} \\
CFD & \textcolor{cGF}{4.10} & \textcolor{cFSS}{15.58} & \textcolor{cM2C}{\underline{35.15}} & \textcolor{cINS}{4.65} & \textcolor{cPOSL}{41.30} & \textcolor{cPOS}{\textbf{45.98}} & \textcolor{cPOS}{+10.83} & \textcolor{cM2C}{\underline{30.37}} & \textcolor{cPOSL}{39.55} & \textcolor{cPOS}{\textbf{42.64}} & \textcolor{cPOS}{+12.28} \\
CRACK500 & \textcolor{cGF}{21.84} & \textcolor{cFSS}{20.58} & \textcolor{cM2C}{\textbf{42.09}} & \textcolor{cINS}{24.48} & \textcolor{cPOSL}{31.42} & \textcolor{cPOS}{\underline{33.69}} & \textcolor{cNEG}{-8.40} & \textcolor{cM2C}{\underline{42.48}} & \textcolor{cPOSL}{52.10} & \textcolor{cPOS}{\textbf{57.47}} & \textcolor{cPOS}{+14.99} \\
CSSC & \textcolor{cGF}{20.27} & \textcolor{cFSS}{19.90} & \textcolor{cM2C}{\textbf{39.27}} & \textcolor{cINS}{14.16} & \textcolor{cPOSL}{31.76} & \textcolor{cPOS}{\underline{32.96}} & \textcolor{cNEG}{-6.31} & \textcolor{cM2C}{\underline{25.55}} & \textcolor{cPOSL}{57.50} & \textcolor{cPOS}{\textbf{59.00}} & \textcolor{cPOS}{+33.45} \\
Ceramic & \textcolor{cGF}{17.51} & \textcolor{cFSS}{6.74} & \textcolor{cM2C}{\textbf{36.19}} & \textcolor{cINS}{8.10} & \textcolor{cPOSL}{21.50} & \textcolor{cPOS}{\underline{29.33}} & \textcolor{cNEG}{-6.86} & \textcolor{cM2C}{\underline{36.15}} & \textcolor{cPOSL}{32.77} & \textcolor{cPOS}{\textbf{37.57}} & \textcolor{cPOS}{+1.43} \\
CrSpEE & \textcolor{cGF}{6.01} & \textcolor{cFSS}{7.61} & \textcolor{cM2C}{15.85} & \textcolor{cINS}{\underline{20.27}} & \textcolor{cPOSL}{34.89} & \textcolor{cPOS}{\textbf{31.45}} & \textcolor{cPOS}{+11.18} & \textcolor{cM2C}{\underline{39.23}} & \textcolor{cPOSL}{45.10} & \textcolor{cPOS}{\textbf{44.72}} & \textcolor{cPOS}{+5.49} \\
CrackTree260 & \textcolor{cGF}{0.37} & \textcolor{cFSS}{0.57} & \textcolor{cM2C}{\underline{7.66}} & \textcolor{cINS}{0.76} & \textcolor{cPOSL}{15.59} & \textcolor{cPOS}{\textbf{13.82}} & \textcolor{cPOS}{+6.16} & \textcolor{cM2C}{\underline{8.11}} & \textcolor{cPOSL}{13.39} & \textcolor{cPOS}{\textbf{12.71}} & \textcolor{cPOS}{+4.60} \\
DIC & \textcolor{cGF}{7.21} & \textcolor{cFSS}{9.68} & \textcolor{cM2C}{\underline{51.23}} & \textcolor{cINS}{19.29} & \textcolor{cPOSL}{46.88} & \textcolor{cPOS}{\textbf{52.23}} & \textcolor{cPOS}{+0.99} & \textcolor{cM2C}{\textbf{56.53}} & \textcolor{cPOSL}{53.18} & \textcolor{cPOS}{\underline{56.41}} & \textcolor{cNEG}{-0.12} \\
DeepCrack & \textcolor{cGF}{42.52} & \textcolor{cFSS}{33.76} & \textcolor{cM2C}{\underline{56.33}} & \textcolor{cINS}{55.68} & \textcolor{cPOSL}{65.75} & \textcolor{cPOS}{\textbf{68.71}} & \textcolor{cPOS}{+12.38} & \textcolor{cM2C}{\underline{61.53}} & \textcolor{cPOSL}{71.81} & \textcolor{cPOS}{\textbf{73.34}} & \textcolor{cPOS}{+11.81} \\
GAPS384 & \textcolor{cGF}{0.22} & \textcolor{cFSS}{\underline{5.49}} & \textcolor{cM2C}{0.00} & \textcolor{cINS}{0.02} & \textcolor{cPOSL}{9.15} & \textcolor{cPOS}{\textbf{12.22}} & \textcolor{cPOS}{+6.73} & \textcolor{cM2C}{\underline{0.00}} & \textcolor{cPOSL}{15.52} & \textcolor{cPOS}{\textbf{14.97}} & \textcolor{cPOS}{+14.97} \\
Khanh11k & \textcolor{cGF}{5.27} & \textcolor{cFSS}{10.52} & \textcolor{cM2C}{\underline{36.72}} & \textcolor{cINS}{12.23} & \textcolor{cPOSL}{36.47} & \textcolor{cPOS}{\textbf{37.98}} & \textcolor{cPOS}{+1.26} & \textcolor{cM2C}{\underline{48.78}} & \textcolor{cPOSL}{45.25} & \textcolor{cPOS}{\textbf{51.92}} & \textcolor{cPOS}{+3.15} \\
LCW & \textcolor{cGF}{\underline{0.47}} & \textcolor{cFSS}{0.38} & \textcolor{cM2C}{0.44} & \textcolor{cINS}{0.45} & \textcolor{cPOSL}{2.20} & \textcolor{cPOS}{\textbf{1.39}} & \textcolor{cPOS}{+0.92} & \textcolor{cM2C}{\underline{2.76}} & \textcolor{cPOSL}{5.91} & \textcolor{cPOS}{\textbf{5.56}} & \textcolor{cPOS}{+2.80} \\
Masonry & \textcolor{cGF}{57.34} & \textcolor{cFSS}{48.89} & \textcolor{cM2C}{\underline{69.47}} & \textcolor{cINS}{68.16} & \textcolor{cPOSL}{69.79} & \textcolor{cPOS}{\textbf{79.49}} & \textcolor{cPOS}{+10.01} & \textcolor{cM2C}{\underline{56.37}} & \textcolor{cPOSL}{73.02} & \textcolor{cPOS}{\textbf{71.93}} & \textcolor{cPOS}{+15.56} \\
S2DS & \textcolor{cGF}{2.72} & \textcolor{cFSS}{6.50} & \textcolor{cM2C}{\underline{28.82}} & \textcolor{cINS}{15.65} & \textcolor{cPOSL}{41.79} & \textcolor{cPOS}{\textbf{31.99}} & \textcolor{cPOS}{+3.17} & \textcolor{cM2C}{\textbf{43.10}} & \textcolor{cPOSL}{38.39} & \textcolor{cPOS}{\underline{36.23}} & \textcolor{cNEG}{-6.87} \\
TopoDS & \textcolor{cGF}{0.87} & \textcolor{cFSS}{\underline{1.38}} & \textcolor{cM2C}{0.67} & \textcolor{cINS}{1.11} & \textcolor{cPOSL}{1.68} & \textcolor{cPOS}{\textbf{1.59}} & \textcolor{cPOS}{+0.21} & \textcolor{cM2C}{\underline{1.36}} & \textcolor{cPOSL}{2.30} & \textcolor{cPOS}{\textbf{2.61}} & \textcolor{cPOS}{+1.25} \\
UAV75 & \textcolor{cGF}{0.30} & \textcolor{cFSS}{0.83} & \textcolor{cM2C}{\textbf{29.93}} & \textcolor{cINS}{1.68} & \textcolor{cPOSL}{28.46} & \textcolor{cPOS}{\underline{19.15}} & \textcolor{cNEG}{-10.77} & \textcolor{cM2C}{\textbf{34.13}} & \textcolor{cPOSL}{26.08} & \textcolor{cPOS}{\underline{24.33}} & \textcolor{cNEG}{-9.80} \\
\midrule
\textit{Mean} & \textcolor{cGF}{12.70} & \textcolor{cFSS}{14.00} & \textcolor{cM2C}{30.11} & \textcolor{cINS}{17.19} & \textcolor{cPOSL}{32.04} & \textcolor{cPOS}{33.10} & \textcolor{cPOS}{+2.99} & \textcolor{cM2C}{33.03} & \textcolor{cPOSL}{38.41} & \textcolor{cPOS}{39.85} & \textcolor{cPOS}{+6.82} \\
\bottomrule
\end{tabular}}
\caption{\textbf{OmniCrack by dataset.} Each of the sixteen crack datasets is one fold with a single class; mIoU (\%). \textbf{Bold} best and \underline{underline} second per dataset and shot count, AwSAM-lite not ranked. The five-shot block shows the two strongest methods at that shot count; $\Delta_{\text{prior}}$ is AwSAM minus the best prior shown.}
\label{tab:supp-omnicrack}
\end{table}

\FloatBarrier
\subsection{Sensitivity to the Initialization Seed}
\label{app:seed}

Across eight initialization seeds on fold 0 of six benchmarks, the benchmark-level standard deviation is 0.24 to 1.31 mIoU (Table~\ref{tab:supp-seeds}). The seed fixes the Gaussian noise of the prompt tokens and the composite backgrounds. No seed changes the comparison with the prior methods. \ours{}'s margin over INSID3, the strongest prior in main-paper Table~1, is +12.48 with seed 0 and +11.23 with the eight-seed mean. Even the worst seed (60.04) exceeds FSS-SAM3, the strongest prior on these folds (50.40), by 9.64, and INSID3 (49.71) by 10.33. On every seed, \ours{} leads the best prior on five of the six benchmarks and trails FSS-SAM3 on ISIC, as with seed 0.

\begin{table}[!htbp]
\centering
\scriptsize
\setlength{\tabcolsep}{3pt}
\renewcommand{\arraystretch}{1.08}
\resizebox{\linewidth}{!}{%
\begin{tabular}{@{}lrrrrrrrrrrr@{}}
\toprule
Benchmark (fold 0) & 0 & 1 & 2 & 3 & 4 & 5 & 6 & 7 & Mean & SD \\
\midrule
COCO-20$^i$ & 67.37 & 65.95 & 64.75 & 66.11 & 64.90 & 66.64 & 66.63 & 66.26 & 66.08 & 0.89  \\
LVIS-92$^i$ & 52.10 & 51.33 & 49.88 & 50.31 & 50.40 & 50.96 & 51.21 & 51.49 & 50.96 & 0.72 \\
KITTI & 51.74 & 49.63 & 47.85 & 49.16 & 47.66 & 49.48 & 49.74 & 49.45 & 49.34 & 1.26  \\
Chest X-ray & 90.42 & 90.50 & 90.68 & 90.64 & 90.84 & 91.17 & 90.51 & 90.81 & 90.70 & 0.24 \\
ISIC & 64.76 & 62.82 & 64.48 & 63.18 & 61.24 & 61.78 & 61.96 & 61.76 & 62.75 & 1.31 \\
RSDD & 46.72 & 46.30 & 45.86 & 45.69 & 45.20 & 45.21 & 45.67 & 45.74 & 45.80 & 0.51 \\
\midrule
\textit{Mean} & 62.19 & 61.09 & 60.58 & 60.85 & 60.04 & 60.88 & 60.95 & 60.92 & 60.94 & 0.60 \\
\textit{$\Delta$ vs.\ INSID3} & \textcolor{cPOS}{+12.48} & \textcolor{cPOS}{+11.38} & \textcolor{cPOS}{+10.87} & \textcolor{cPOS}{+11.14} & \textcolor{cPOS}{+10.33} & \textcolor{cPOS}{+11.17} & \textcolor{cPOS}{+11.24} & \textcolor{cPOS}{+11.21} & & & \\
\bottomrule
\end{tabular}}
\caption{\textbf{Sensitivity to the noise initialization.} One-shot AwSAM mIoU on fold 0 with eight initialization seeds (seed 0 is the reported configuration); every other setting and every episode is identical. SD is the sample standard deviation over seeds; $\Delta$: the seed's six-benchmark mean minus INSID3 on the same folds.}
\label{tab:supp-seeds}
\end{table}

\section{Inference Cost}
\label{app:latency}
Table~\ref{tab:supp-latency} extends main-paper Figure~4 to every compared method, separating the one-time reference cost from the per-query cost. Once a concept is enrolled, \ours{} answers a query in 143~ms (\ours{}-lite in 76~ms), faster than every prior method except M2C, whose reference cost, however, grows from 11{,}235~ms at one shot to 45{,}838~ms at five, against 5{,}456~ms to 7{,}913~ms for \ours{}. The per-query time leaves out the reference cost, so the table also gives the total at one query, the setting of every reported accuracy: 5.60~s for \ours{} at one shot and 8.06~s at five, against 0.47~s and 0.67~s for INSID3.

\begin{table}[!htbp]
\centering
\scriptsize
\setlength{\tabcolsep}{4pt}
\renewcommand{\arraystretch}{1.08}
\begin{tabular}{@{}cl rrrcrr@{}}
\toprule
 & Method & \hd{Reference,\\once (ms)} & \hd{Per query\\(ms)} & \hd{Total at\\1 query (s)} & \hd{\ours{}\\cheaper for} & mIoU & \hd{AwSAM\\$\Delta$mIoU} \\
\midrule
\multirow{13}{*}{\rotatebox{90}{\textit{\textbf{One-shot}}}} & PerSAM & -- & 571 & 0.57 & $n \geq 13$ & 22.99 & \textcolor{cPOS}{+36.79} \\
 & PerSAM-F & -- & 4{,}124 & 4.12 & $n \geq 2$ & 23.69 & \textcolor{cPOS}{+36.09} \\
 & PR-MaGIC$^\dagger$ & -- & 6{,}651 & 6.65 & all $n$ & 37.97 & \textcolor{cPOS}{+21.81} \\
 & Matcher & -- & 5{,}128 & 5.13 & $n \geq 2$ & 38.84 & \textcolor{cPOS}{+20.94} \\
 & SegIC$^\ast$ & -- & 333 & 0.33 & $n \geq 29$ & 41.36 & \textcolor{cPOS}{+18.42} \\
 & \textcolor{cGF}{GF-SAM} & -- & 471 & 0.47 & $n \geq 17$ & 43.40 & \textcolor{cPOS}{+16.38} \\
 & \textcolor{cFSS}{FSS-SAM3} & -- & 163 & 0.16 & $n \geq 268$ & 43.69 & \textcolor{cPOS}{+16.09} \\
 & \textcolor{cM2C}{M2C} & 11{,}235 & 86 & 11.32 & $n \leq 101$ & 45.45 & \textcolor{cPOS}{+14.33} \\
 & Learned encoder & 50 & 75 & 0.12 & never & 47.81 & \textcolor{cPOS}{+11.97} \\
 & \textcolor{cINS}{INSID3} & 52 & 417 & 0.47 & $n \geq 20$ & 48.45 & \textcolor{cPOS}{+11.33} \\
 & \textcolor{cSAN}{SANSA$^\ast$} & -- & 208 & 0.21 & $n \geq 84$ & 51.10 & \textcolor{cPOS}{+8.68} \\
 & \textcolor{cPOSL}{AwSAM-lite} & 5{,}278 & 76 & 5.35 & -- & 56.93 & \textcolor{cPOS}{+2.85} \\
 & \textcolor{cPOS}{AwSAM} & 5{,}456 & 143 & 5.60 & -- & 59.78 &  \\
\midrule
\multirow{8}{*}{\rotatebox{90}{\textit{\textbf{Five-shot}}}} & \textcolor{cGF}{GF-SAM} & -- & 698 & 0.70 & $n \geq 15$ & 49.60 & \textcolor{cPOS}{+18.47} \\
 & Learned encoder & 247 & 75 & 0.32 & never & 51.12 & \textcolor{cPOS}{+16.95} \\
 & \textcolor{cFSS}{FSS-SAM3} & -- & 321 & 0.32 & $n \geq 46$ & 53.98 & \textcolor{cPOS}{+14.09} \\
 & \textcolor{cINS}{INSID3} & 320 & 353 & 0.67 & $n \geq 37$ & 54.66 & \textcolor{cPOS}{+13.41} \\
 & \textcolor{cSAN}{SANSA$^\ast$} & -- & 628 & 0.63 & $n \geq 17$ & 57.16 & \textcolor{cPOS}{+10.92} \\
 & \textcolor{cM2C}{M2C} & 45{,}838 & 87 & 45.92 & $n \leq 631$ & 60.71 & \textcolor{cPOS}{+7.36} \\
 & \textcolor{cPOSL}{AwSAM-lite} & 7{,}248 & 76 & 7.32 & -- & 65.51 & \textcolor{cPOS}{+2.57} \\
 & \textcolor{cPOS}{AwSAM} & 7{,}913 & 147 & 8.06 & -- & 68.07 &  \\
\bottomrule
\end{tabular}
\caption{\textbf{Inference cost of every method.} Mean wall-clock time on one NVIDIA L40S, COCO-20$^i$ fold 0. Total at 1 query = reference + one query. \ours{} cheaper for: the $n$ queries per support for which its total is the lower one. $^\ast$Trained on labeled classes. $^\dagger$Re-timed.}
\label{tab:supp-latency}
\end{table}

\subsection{Total Cost against Queries per Support}
\label{app:latency-cost}

Table~\ref{tab:supp-cost-curve} reports the total cost of one reference and $n$ queries, $T(n) = R + n\,q$, with $R$ the reference cost and $q$ the per-query cost of Table~\ref{tab:supp-latency}. \ours{} is cheaper than INSID3 from 20 queries per support at one shot and from 37 at five, cheaper than SANSA from 84 and 17, and cheaper than FSS-SAM3 from 268 and 46. Against M2C, which also fits at test time, \ours{} is cheaper up to 101 and 631 queries, and \ours{}-lite at every $n$. The learned prompt encoder of Section~\ref{app:abl-exenc} is cheaper at every $n$, at 11.97 lower mIoU. The fit thus pays off only when one enrolled concept serves many queries. Our evaluation refits the tokens for every episode, so every reported accuracy is at $n=1$.

\begin{table}[!htbp]
\centering
\scriptsize
\setlength{\tabcolsep}{4pt}
\renewcommand{\arraystretch}{1.08}
\begin{tabular}{@{}cl r rrrrrr cc@{}}
\toprule
 & & & \multicolumn{6}{c}{Total time for $n$ queries (s)} & \multicolumn{2}{c}{Break-even} \\
\cmidrule(lr){4-9}\cmidrule(l){10-11}
 & Method & mIoU & $n=1$ & $n=5$ & $n=10$ & $n=25$ & $n=100$ & $n=1000$ & \ours{} & \ours{}-lite \\
\midrule
\multirow{9}{*}{\rotatebox{90}{\textit{\textbf{One-shot}}}} & \textcolor{cGF}{GF-SAM} & 43.40 & 0.47 & 2.35 & 4.71 & 11.77 & 47.08 & 470.80 & $n \geq 17$ & $n \geq 14$ \\
 & \textcolor{cFSS}{FSS-SAM3} & 43.69 & \underline{0.16} & \underline{0.82} & \underline{1.63} & \underline{4.08} & 16.33 & 163.28 & $n \geq 268$ & $n \geq 61$ \\
 & \textcolor{cINS}{INSID3} & 48.45 & 0.47 & 2.14 & 4.22 & 10.47 & 41.74 & 416.91 & $n \geq 20$ & $n \geq 16$ \\
 & \textcolor{cSAN}{SANSA$^\ast$} & 51.10 & 0.21 & 1.04 & 2.08 & 5.21 & 20.84 & 208.43 & $n \geq 84$ & $n \geq 40$ \\
 & SegIC$^\ast$ & 41.36 & 0.33 & 1.66 & 3.33 & 8.32 & 33.27 & 332.72 & $n \geq 29$ & $n \geq 21$ \\
 & \textcolor{cM2C}{M2C} & 45.45 & 11.32 & 11.66 & 12.09 & 13.38 & 19.83 & 97.17 & $n \leq 101$ & all $n$ \\
 & Learned encoder & 47.81 & \textbf{0.12} & \textbf{0.42} & \textbf{0.80} & \textbf{1.92} & \textbf{7.53} & \textbf{74.82} & never & never \\
 & \textcolor{cPOSL}{AwSAM-lite} & \underline{56.93} & 5.35 & 5.66 & 6.04 & 7.19 & \underline{12.91} & \underline{81.61} & -- & -- \\
 & \textcolor{cPOS}{AwSAM} & \textbf{59.78} & 5.60 & 6.17 & 6.88 & 9.03 & 19.74 & 148.33 & -- & -- \\
\midrule
\multirow{8}{*}{\rotatebox{90}{\textit{\textbf{Five-shot}}}} & \textcolor{cGF}{GF-SAM} & 49.60 & 0.70 & 3.49 & 6.98 & 17.46 & 69.85 & 698.49 & $n \geq 15$ & $n \geq 12$ \\
 & \textcolor{cFSS}{FSS-SAM3} & 53.98 & \textbf{0.32} & \underline{1.60} & \underline{3.21} & \underline{8.02} & 32.07 & 320.73 & $n \geq 46$ & $n \geq 30$ \\
 & \textcolor{cINS}{INSID3} & 54.66 & 0.67 & 2.09 & 3.85 & 9.15 & 35.64 & 353.53 & $n \geq 37$ & $n \geq 26$ \\
 & \textcolor{cSAN}{SANSA$^\ast$} & 57.16 & \underline{0.63} & 3.14 & 6.28 & 15.70 & 62.79 & 627.86 & $n \geq 17$ & $n \geq 14$ \\
 & \textcolor{cM2C}{M2C} & 60.71 & 45.92 & 46.27 & 46.70 & 48.00 & 54.49 & 132.35 & $n \leq 631$ & all $n$ \\
 & Learned encoder & 51.12 & \textbf{0.32} & \textbf{0.62} & \textbf{0.99} & \textbf{2.11} & \textbf{7.72} & \textbf{74.95} & never & never \\
 & \textcolor{cPOSL}{AwSAM-lite} & \underline{65.51} & 7.32 & 7.63 & 8.01 & 9.16 & \underline{14.88} & \underline{83.57} & -- & -- \\
 & \textcolor{cPOS}{AwSAM} & \textbf{68.07} & 8.06 & 8.65 & 9.38 & 11.58 & 22.57 & 154.52 & -- & -- \\
\bottomrule
\end{tabular}
\caption{\textbf{Total cost against queries per support.} Reference + $n\times$ per query, from the means of Table~\ref{tab:supp-latency}; mIoU: twelve-benchmark mean. Break-even: the $n$ for which \ours{} or \ours{}-lite has the lower total. Best in bold, second best underlined.}
\label{tab:supp-cost-curve}
\end{table}

\section{Ablations}
\label{app:ablations}

Each ablation changes one setting of the default configuration and is evaluated at one shot on fold 0 of COCO-20$^i$, LVIS-92$^i$, Chest X-ray, ISIC and RSDD (\sAbEpisodes{} episodes per arm). For every Concept Branch setting, we also evaluate its pair without localization tokens (\ours{}-lite). We ablate both branches component by component. For the Concept Branch (Section~\ref{app:abl-concept}), we vary the support views (scene views and concept-scene composites), the prompt budget (number of tokens and optimization steps) and the token initialization. For the Localization Branch (Section~\ref{app:abl-loc}), we vary the exemplar discriminant's shrinkage and the number of points.

\subsection{Concept Branch Design}
\subsubsection{Token Sets, Token Count and Optimization Steps}
\label{app:abl-concept-budget}

The Concept Branch concatenates two 16-token sets fitted from the same noise: a \emph{concept set} fitted on the scene views and the composites, and a \emph{scene set} fitted on the scene views alone (Table~\ref{tab:supp-abl-budget}). On these single-seed runs, two sets fitted on different views score above one larger set. A single concept set of 16 tokens reaches 62.26, and doubling it to 32 tokens reaches 63.26. Two sets of 16 fitted on the same views reach 63.61 (concept + concept) and 63.43 (scene + scene), and only the concept and scene pair reaches 64.27 at the same 32 tokens. These gaps are within seed spread; Table~\ref{tab:supp-tokensets-group} repeats the comparison seed-matched. The composites are useful only alongside the real scene: a set fitted on the composites alone, paired with the scene set, loses 1.51 points and gives the weakest \ours{}-lite ($-3.00$), with ISIC falling from 64.76 to 56.94. Starting the two sets from different seeds changes the mean by $-0.24$, within seed noise (standard deviation 0.48).

Sixteen tokens per set is the sweet spot. Eight lose 2.86 points, mostly on COCO-20$^i$ ($-4.65$) and ISIC ($-6.63$), and 32 add nothing to \ours{} ($-0.01$) and cost \ours{}-lite 0.60. The fit converges early: 25 steps are within 0.66 of the 100-step default and 50 steps within 0.34. The remaining gain comes from LVIS-92$^i$ ($+1.46$ from 25 to 100 steps) and RSDD ($+2.01$), while Chest X-ray and ISIC score slightly higher at 25 steps.

\label{app:abl-concept}
\begin{table}[!htbp]
\centering
\scriptsize
\setlength{\tabcolsep}{3pt}
\renewcommand{\arraystretch}{1.08}
\resizebox{\linewidth}{!}{%
\begin{tabular}{@{}lrrrrrrrrrrrrrr@{}}
\toprule
 & \multicolumn{2}{c}{COCO-20$^i$} & \multicolumn{2}{c}{LVIS-92$^i$} & \multicolumn{2}{c}{X-ray} & \multicolumn{2}{c}{ISIC} & \multicolumn{2}{c}{RSDD} & \multicolumn{2}{c}{Mean} & \multicolumn{2}{c}{$\Delta$ default} \\
\cmidrule(lr){2-3}\cmidrule(lr){4-5}\cmidrule(lr){6-7}\cmidrule(lr){8-9}\cmidrule(lr){10-11}\cmidrule(lr){12-13}\cmidrule(lr){14-15}
Setting & AwSAM & lite & AwSAM & lite & AwSAM & lite & AwSAM & lite & AwSAM & lite & AwSAM & lite & AwSAM & lite \\
\midrule
\multicolumn{15}{@{}l}{\textit{Token sets (tokens in total)}} \\
\quad concept (16) & 64.05 & 62.87 & 51.03 & 42.01 & 90.92 & 88.68 & 59.40 & 65.12 & 45.91 & 43.50 & 62.26 & 60.43 & \textcolor{cNEG}{-2.01} & \textcolor{cNEG}{-1.37} \\
\quad concept (32) & 67.13 & 63.18 & 50.24 & 41.90 & 90.84 & 89.32 & 61.87 & 64.71 & 46.21 & 43.50 & 63.26 & 60.52 & \textcolor{cNEG}{-1.02} & \textcolor{cNEG}{-1.28} \\
\quad concept + concept (32) & 66.92 & 64.84 & 51.08 & 42.30 & 90.51 & 89.34 & 63.04 & 65.57 & 46.50 & 44.23 & 63.61 & 61.26 & \textcolor{cNEG}{-0.66} & \textcolor{cNEG}{-0.55} \\
\quad scene + scene (32) & 66.27 & 63.66 & 50.76 & 42.70 & 90.68 & 89.67 & 63.45 & 66.16 & 45.97 & 43.89 & 63.43 & 61.22 & \textcolor{cNEG}{-0.85} & \textcolor{cNEG}{-0.59} \\
\quad composites only + scene (32) & 67.62 & 63.45 & 52.08 & 40.63 & 91.21 & 89.74 & 56.94 & 58.81 & 45.99 & 41.39 & 62.77 & 58.80 & \textcolor{cNEG}{-1.51} & \textcolor{cNEG}{-3.00} \\
\quad concept + scene, two seeds (32) & 66.82 & 64.64 & 51.99 & 43.64 & 90.87 & 89.63 & 64.41 & 66.09 & 46.08 & 44.32 & 64.04 & 61.66 & \textcolor{cNEG}{-0.24} & \textcolor{cNEG}{-0.14} \\
\quad concept + scene, one seed (32) \textit{(default)} & \textbf{67.37} & \textbf{65.29} & \textbf{52.10} & \textbf{43.52} & \textbf{90.42} & \textbf{89.40} & \textbf{64.76} & \textbf{66.11} & \textbf{46.72} & \textbf{44.70} & \textbf{64.27} & \textbf{61.80} & & \\
\multicolumn{15}{@{}l}{\textit{Tokens per set}} \\
\quad 8 & 62.72 & 63.18 & 50.16 & 43.62 & 90.97 & 88.48 & 58.13 & 64.71 & 45.08 & 42.99 & 61.41 & 60.60 & \textcolor{cNEG}{-2.86} & \textcolor{cNEG}{-1.21} \\
\quad 16 \textit{(default)} & \textbf{67.37} & \textbf{65.29} & \textbf{52.10} & \textbf{43.52} & \textbf{90.42} & \textbf{89.40} & \textbf{64.76} & \textbf{66.11} & \textbf{46.72} & \textbf{44.70} & \textbf{64.27} & \textbf{61.80} & & \\
\quad 32 & 67.98 & 63.82 & 51.80 & 42.67 & 90.18 & 89.37 & 65.14 & 66.14 & 46.21 & 44.03 & 64.26 & 61.21 & \textcolor{cNEG}{-0.01} & \textcolor{cNEG}{-0.60} \\
\multicolumn{15}{@{}l}{\textit{Optimization steps}} \\
\quad 25 & 66.48 & 64.32 & 50.64 & 41.33 & 91.29 & 90.04 & 64.95 & 67.32 & 44.71 & 42.01 & 63.62 & 61.00 & \textcolor{cNEG}{-0.66} & \textcolor{cNEG}{-0.80} \\
\quad 50 & 66.46 & 64.77 & 51.16 & 43.09 & 90.79 & 89.51 & 65.39 & 66.62 & 45.89 & 43.58 & 63.94 & 61.51 & \textcolor{cNEG}{-0.34} & \textcolor{cNEG}{-0.29} \\
\quad 100 \textit{(default)} & \textbf{67.37} & \textbf{65.29} & \textbf{52.10} & \textbf{43.52} & \textbf{90.42} & \textbf{89.40} & \textbf{64.76} & \textbf{66.11} & \textbf{46.72} & \textbf{44.70} & \textbf{64.27} & \textbf{61.80} & & \\
\bottomrule
\end{tabular}}
\caption{\textbf{Token sets, token count and optimization steps.} mIoU (\%) at one shot on fold 0 of five benchmarks; every other setting is at its default (\textbf{bold}). \emph{Concept set}: fitted on the scene views and the composites. \emph{Scene set}: fitted on the scene views only. Where both sets see the same views, the second starts from seed 1. \emph{Tokens per set} is doubled at the decoder.}
\label{tab:supp-abl-budget}
\end{table}

\subsubsection{Fitting Budget}
\label{app:abl-budget}

The fit converges early, so fitting time can be traded for accuracy (Table~\ref{tab:supp-fit-budget}). With 25 steps, the fit takes 2.17~s, 40\% of the default time, and loses 0.66 mIoU. With 10 steps, it takes 1.52~s (28\%) and loses 4.13 mIoU, mostly on ISIC and RSDD. Even at 10 steps, \ours{} remains 7.05 mIoU above INSID3 on the same folds (60.14 against 53.09).

\begin{table}[!htbp]
\centering
\scriptsize
\setlength{\tabcolsep}{4pt}
\renewcommand{\arraystretch}{1.08}
\begin{tabular}{@{}l rr rrrrr rr@{}}
\toprule
Steps & \hd{Fit time\\(s)} & \hd{Share of\\default} & COCO-20$^i$ & LVIS-92$^i$ & X-ray & ISIC & RSDD & \hd{Mean\\\ours{}} & \hd{Mean\\\ours{}-lite} \\
\midrule
10 & 1.52 & 28\% & 62.44 & 48.49 & 91.50 & 57.28 & 40.99 & 60.14 & 56.72 \\
25 & 2.17 & 40\% & 66.48 & 50.64 & 91.29 & 64.95 & 44.71 & 63.62 & 61.00 \\
50 & 3.27 & 60\% & 66.46 & 51.16 & 90.79 & 65.39 & 45.89 & 63.94 & 61.51 \\
100 \textit{(default)} & 5.46 & 100\% & \textbf{67.37} & \textbf{52.10} & \textbf{90.42} & \textbf{64.76} & \textbf{46.72} & \textbf{64.27} & \textbf{61.80} \\
\midrule
\textcolor{cINS}{INSID3} & -- & -- & 55.54 & 39.45 & 80.36 & 56.12 & 33.97 & 53.09 & -- \\
\textcolor{cFSS}{FSS-SAM3} & -- & -- & 56.81 & 29.26 & 87.90 & 68.08 & 29.63 & 54.34 & -- \\
\bottomrule
\end{tabular}
\caption{\textbf{Fitting budget.} One-shot mIoU (\%) of \ours{} on fold 0 of five benchmarks against the number of Adam steps. Fit time: the step count's share of the 100-step fit in one timing pass, scaled to the reference cost of Table~\ref{tab:supp-latency}.}
\label{tab:supp-fit-budget}
\end{table}

\subsubsection{Token Sets by Benchmark Group}
\label{app:abl-tokensets-group}

Seed-matched on all twelve benchmarks, the concept and scene pair is not needed for \ours{}-lite, and with points it adds less than one point over a scene-only prompt of the same size (Table~\ref{tab:supp-tokensets-group}). Without points, a single 16-token set scores 54.64 (scene) or 53.92 (concept), against 56.02 for $P_s$. On the scene views, capacity alone closes this gap. One 32-token scene fit scores 55.98 (95\% CI of the difference to $P_s$ [$-0.77$, $+0.94$]), and two such fits score 56.42. On the concept views it does not, since one 32-token concept fit scores 54.35. Two 16-token fits on the same views reach 55.86 (scene + scene) and 55.19 (concept + concept). On parts, the composites do not help. The scene set is the stronger one alone (36.19 against 33.26), and scene-only prompts of 32 or more tokens score 37.65 to 38.02, against 36.52 for $P_s$. With points, $P_s$ leads one 32-token scene fit by 0.79 (95\% CI [$+0.08$, $+1.42$]) and is level with two such fits ($+0.08$ [$-0.61$, $+0.90$]).

\begin{table}[!htbp]
\centering
\scriptsize
\setlength{\tabcolsep}{4pt}
\renewcommand{\arraystretch}{1.08}
\begin{tabular}{@{}l rrrr rrrr@{}}
\toprule
 & \multicolumn{4}{c}{\ours{}-lite (no points)} & \multicolumn{4}{c}{\ours{} (with points)} \\
\cmidrule(lr){2-5}\cmidrule(l){6-9}
Token sets (tokens in total) & Natural & Part & Cross-domain & Mean & Natural & Part & Cross-domain & Mean \\
\midrule
scene set only (16) & 58.10 & 36.19 & 58.48 & 54.64 & 62.00 & 46.48 & 59.54 & 58.18 \\
concept set only (16) & 58.38 & 33.26 & 57.83 & 53.92 & 62.66 & 45.82 & 59.51 & 58.28 \\
one 32-token concept fit (32) & 58.57 & 33.91 & 58.35 & 54.35 & 64.34 & 45.53 & 60.51 & 59.29 \\
one 32-token scene fit (32) & \underline{60.11} & 37.65 & 59.33 & 55.98 & \underline{64.37} & 45.51 & 60.01 & 59.05 \\
scene + scene, two fits (32) & 59.09 & \underline{37.85} & 59.72 & 55.86 & 62.94 & \underline{47.09} & 61.35 & 59.50 \\
scene + scene, two 32-token fits (64) & \textbf{60.43} & \textbf{38.02} & 59.89 & \underline{56.42} & \textbf{64.38} & 44.85 & \underline{61.64} & 59.75 \\
concept + concept, two fits (32) & 59.66 & 34.58 & 59.09 & 55.19 & 63.84 & 46.76 & 61.26 & 59.70 \\
concept + scene, two seeds (32) & 60.10 & 37.67 & \textbf{60.36} & \textbf{56.49} & 63.86 & \textbf{47.24} & \textbf{61.79} & \textbf{60.06} \\
concept + scene, one seed (32) \textit{(default)} & 59.83 & 36.52 & \underline{59.99} & 56.02 & 64.23 & 47.03 & 61.17 & \underline{59.84} \\
\bottomrule
\end{tabular}
\caption{\textbf{Token sets by benchmark group, seed-matched.} One-shot mIoU (\%) on 100-episode subsets of fold 0 of all twelve benchmarks, averaged over seed pairs (1, 2) and (3, 4). Scene set: fitted on the scene views only (no composites). Concept set: scene views and composites. Best in bold, second best underlined.}
\label{tab:supp-tokensets-group}
\end{table}

\subsubsection{Decoding Each Token Set}
\label{app:abl-perset}

\begin{figure}[!htbp]
\centering
\includegraphics[width=\linewidth]{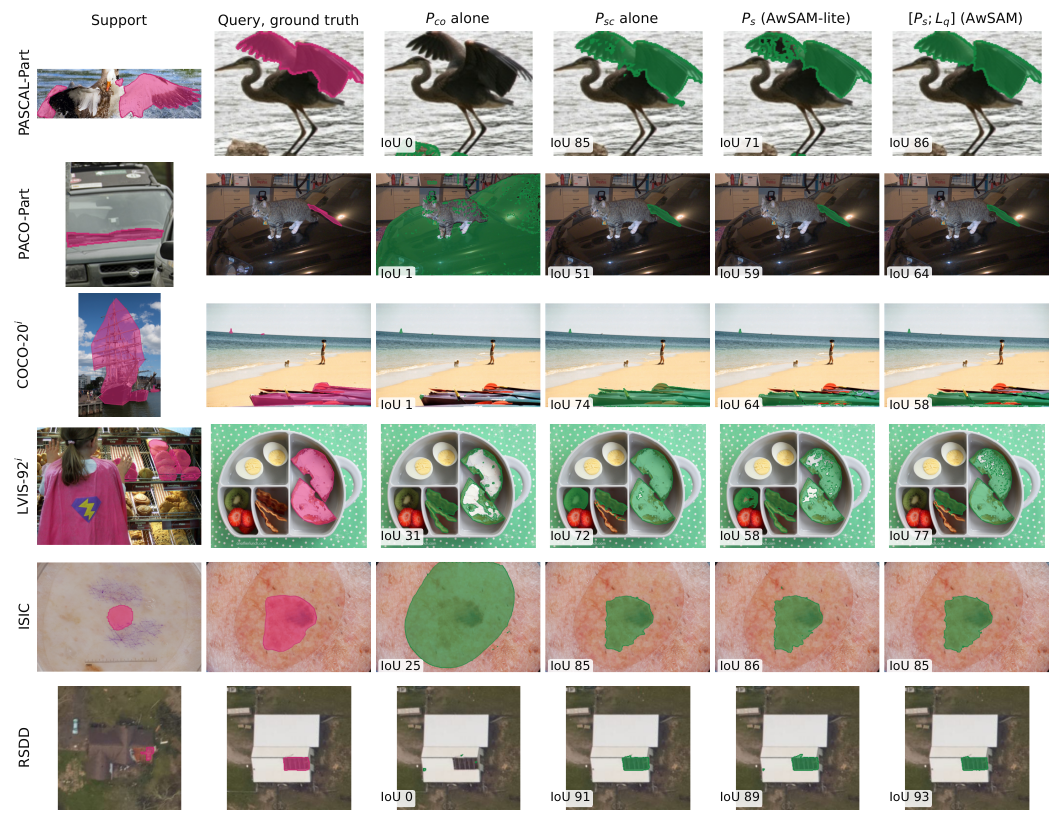}
\caption{\textbf{The mask of each token set alone.} One-shot examples from one refit of the default configuration, read through the semantic head. Per benchmark, the episode on which the masks of $P_{co}$ alone and $P_{sc}$ alone agree least, among those with an IoU of at least 50 for $P_s$. Exemplar and ground truth in pink, predictions in green.}
\label{fig:supp-perset}
\end{figure}

Each token set alone scores below the pair, and the two sets differ most on parts (Table~\ref{tab:supp-refit}, Figure~\ref{fig:supp-perset}). For this analysis, we fitted the default configuration once and decoded it with each set alone. Over seven benchmarks, $P_{co}$ alone scores 52.64, $P_{sc}$ alone 53.14 and $P_s$ 54.60. The masks of the two sets agree on Chest X-ray, with a median IoU of 0.98, and differ most on PACO-Part (0.67) and PASCAL-Part (0.59). In a second refit on 100 episodes of each of the twelve benchmarks, $P_{co}$ alone scores 54.59 and $P_{sc}$ alone 56.39. The concept set fails alone (IoU below 10\%) where the scene set succeeds (at least 50\%) in 23 of the 1{,}200 episodes, and the reverse holds in 10. For each benchmark, Figure~\ref{fig:supp-perset} shows the episode on which the two sets disagree most. In these episodes, the concept set alone follows the surrounding object or misses the target, while the scene set keeps it, and the pair recovers the target.

\begin{table}[!htbp]
\centering
\scriptsize
\setlength{\tabcolsep}{4pt}
\renewcommand{\arraystretch}{1.08}
\begin{tabular}{@{}l rrrrrrr r@{}}
\toprule
Decode & COCO-20$^i$ & LVIS-92$^i$ & P.-Part & PACO & X-ray & ISIC & RSDD & Mean \\
\midrule
$P_{co}$ alone & 63.06 & 41.85 & 33.85 & 32.50 & 88.69 & 65.09 & 43.46 & 52.64 \\
$P_{sc}$ alone & 63.50 & 40.61 & 37.45 & 34.00 & 88.80 & 64.79 & 42.82 & 53.14 \\
$P_s$ (\ours{}-lite) & 65.42 & 43.44 & 37.67 & 35.67 & 89.40 & 66.06 & 44.54 & 54.60 \\
\midrule
$P_{co}$ + C-RADIOv4 points & 64.05 & 49.96 & 48.43 & 39.61 & 90.92 & 59.40 & 45.91 & 56.90 \\
$P_{sc}$ + C-RADIOv4 points & 63.28 & 50.71 & 47.58 & 40.43 & 90.97 & 61.16 & 45.09 & 57.03 \\
\midrule
$P_s$ + SAM~3 neck points & 60.00 & 42.37 & 38.85 & 37.57 & 90.92 & 64.60 & 44.05 & 54.05 \\
$P_s$ + SAM~3 ViT trunk points & 61.34 & 45.90 & 40.36 & 38.76 & 90.88 & 67.99 & 45.80 & 55.86 \\
$P_s$ + DINOv3-L points & 65.37 & 49.91 & 46.54 & 42.35 & 90.43 & 65.46 & 45.36 & 57.92 \\
$P_s$ + C-RADIOv4 points (\ours{}) & 67.39 & 52.04 & 47.50 & 41.57 & 90.41 & 64.74 & 46.66 & 58.62 \\
\midrule
\textit{Mask agreement, $P_{co}$ vs.\ $P_{sc}$} & 0.94 & 0.85 & 0.59 & 0.67 & 0.98 & 0.92 & 0.79 & -- \\
\bottomrule
\end{tabular}
\caption{\textbf{One refit, decoded several ways.} One-shot mIoU (\%), seed 0, fold 0 of seven benchmarks. Each episode's tokens are fitted once and decoded with each set alone, with $P_s$, and with points from each backbone. Last row: median IoU between the masks of $P_{co}$ alone and $P_{sc}$ alone.}
\label{tab:supp-refit}
\end{table}

\subsubsection{Support Views}
\label{app:abl-concept-views}

The concept needs several framings, but not many (Table~\ref{tab:supp-abl-views}). With the full frame as the only scene view (the four composites kept), \ours{} loses 1.00 point and \ours{}-lite 2.13, twice as much. This suggests that the localization tokens partly compensate for a concept fitted on few frames. Four scene views match the eight of the default within noise ($+0.05$).

The composites help as a second, differently fitted set rather than on their own. Without composites the concept set has nothing to fit, so the arm reduces to one 16-token scene set ($-1.98$). At equal size, the scene + scene pair of Table~\ref{tab:supp-abl-budget} isolates their effect: $-0.85$, largest on ISIC ($-1.31$) and COCO-20$^i$ ($-1.10$), while Chest X-ray scores slightly higher without them (90.97 against 90.42). Eight composites instead of four add nothing ($+0.01$). Background diversity matters little: four composites drawn from one or two backgrounds lose 0.49 and 0.31 points, and four distinct backgrounds match the default ($-0.05$). All three are within seed noise (standard deviation 0.48).

\begin{table}[!htbp]
\centering
\scriptsize
\setlength{\tabcolsep}{3pt}
\renewcommand{\arraystretch}{1.08}
\resizebox{\linewidth}{!}{%
\begin{tabular}{@{}lrrrrrrrrrrrrrr@{}}
\toprule
 & \multicolumn{2}{c}{COCO-20$^i$} & \multicolumn{2}{c}{LVIS-92$^i$} & \multicolumn{2}{c}{X-ray} & \multicolumn{2}{c}{ISIC} & \multicolumn{2}{c}{RSDD} & \multicolumn{2}{c}{Mean} & \multicolumn{2}{c}{$\Delta$ default} \\
\cmidrule(lr){2-3}\cmidrule(lr){4-5}\cmidrule(lr){6-7}\cmidrule(lr){8-9}\cmidrule(lr){10-11}\cmidrule(lr){12-13}\cmidrule(lr){14-15}
Setting & AwSAM & lite & AwSAM & lite & AwSAM & lite & AwSAM & lite & AwSAM & lite & AwSAM & lite & AwSAM & lite \\
\midrule
\multicolumn{15}{@{}l}{\textit{Scene views}} \\
\quad 1 (full frame) & 66.06 & 61.83 & 51.28 & 41.66 & 89.49 & 86.78 & 65.29 & 66.84 & 44.23 & 41.25 & 63.27 & 59.67 & \textcolor{cNEG}{-1.00} & \textcolor{cNEG}{-2.13} \\
\quad 2 (+ 0\textdegree{} crop) & 66.39 & 64.35 & 50.69 & 43.40 & 90.07 & 87.84 & 65.13 & 67.19 & 46.38 & 43.59 & 63.73 & 61.27 & \textcolor{cNEG}{-0.54} & \textcolor{cNEG}{-0.53} \\
\quad 4 (+ 90\textdegree{}, 180\textdegree{} crops) & 66.75 & 65.17 & 51.85 & 44.46 & 90.23 & 88.92 & 65.77 & 66.24 & 47.02 & 44.89 & 64.32 & 61.93 & \textcolor{cPOS}{+0.05} & \textcolor{cPOS}{+0.13} \\
\quad 8 \textit{(default)} & \textbf{67.37} & \textbf{65.29} & \textbf{52.10} & \textbf{43.52} & \textbf{90.42} & \textbf{89.40} & \textbf{64.76} & \textbf{66.11} & \textbf{46.72} & \textbf{44.70} & \textbf{64.27} & \textbf{61.80} & & \\
\multicolumn{15}{@{}l}{\textit{Composites}} \\
\quad 0$^\dagger$ & 63.40 & 63.54 & 50.81 & 40.82 & 90.97 & 88.78 & 61.21 & 64.73 & 45.10 & 42.89 & 62.30 & 60.15 & \textcolor{cNEG}{-1.98} & \textcolor{cNEG}{-1.65} \\
\quad 4 \textit{(default)} & \textbf{67.37} & \textbf{65.29} & \textbf{52.10} & \textbf{43.52} & \textbf{90.42} & \textbf{89.40} & \textbf{64.76} & \textbf{66.11} & \textbf{46.72} & \textbf{44.70} & \textbf{64.27} & \textbf{61.80} & & \\
\quad 8 & 67.76 & 65.88 & 52.12 & 43.91 & 90.30 & 89.29 & 64.61 & 66.00 & 46.63 & 43.59 & 64.28 & 61.73 & \textcolor{cPOS}{+0.01} & \textcolor{cNEG}{-0.07} \\
\multicolumn{15}{@{}l}{\textit{Backgrounds for the four composites}} \\
\quad 1 & 66.90 & 65.15 & 51.53 & 42.89 & 90.68 & 89.45 & 63.15 & 65.62 & 46.68 & 44.16 & 63.79 & 61.45 & \textcolor{cNEG}{-0.49} & \textcolor{cNEG}{-0.35} \\
\quad 2 & 67.21 & 65.72 & 51.55 & 42.99 & 90.78 & 89.39 & 63.44 & 65.67 & 46.83 & 44.90 & 63.96 & 61.73 & \textcolor{cNEG}{-0.31} & \textcolor{cNEG}{-0.07} \\
\quad 4, one per composite & 67.21 & 65.49 & 51.91 & 43.49 & 90.69 & 89.38 & 64.56 & 66.46 & 46.76 & 43.95 & 64.23 & 61.75 & \textcolor{cNEG}{-0.05} & \textcolor{cNEG}{-0.05} \\
\quad random from 24 \textit{(default)} & \textbf{67.37} & \textbf{65.29} & \textbf{52.10} & \textbf{43.52} & \textbf{90.42} & \textbf{89.40} & \textbf{64.76} & \textbf{66.11} & \textbf{46.72} & \textbf{44.70} & \textbf{64.27} & \textbf{61.80} & & \\
\bottomrule
\end{tabular}}
\caption{\textbf{Support views.} mIoU (\%) at one shot on fold 0 of five benchmarks; every other setting is at its default (\textbf{bold}). Scene-view sets are nested, and those arms keep the four composites. Background arms limit how many of the 24 ImageNet images the composites draw from. $^\dagger$Without composites only the scene set is fitted (16 tokens); see scene + scene in Table~\ref{tab:supp-abl-budget} for the comparison at equal size.}
\label{tab:supp-abl-views}
\end{table}

\subsubsection{Token Initialization}
\label{app:abl-concept-init}

Gaussian noise is the best class-agnostic starting point (Table~\ref{tab:supp-abl-init}). A second noise seed lowers the mean by 0.96 points, consistent with the seed study, where seed 0 lies 1.02 above the eight-seed mean. Starting from SAM~3's dense encoder features at 16 farthest-point samples (FPS) of the support mask does not help ($-1.26$). Starting from SAM~3's no-text prompt, the embedding of ``visual'', is the worst start ($-7.81$). It is also the only start with which the localization tokens lower the mean (56.46 against 57.30 without them), most on ISIC (53.22 against 65.16). The fitted tokens then stay close to a generic prompt and conflict with the localization tokens rather than complementing them.

Two diagnostic arms use the episode's class name, which the protocol forbids ($^\ddagger$). Starting the fit from the class-name embedding adds 1.72 points. Appending the name's SAM~3 text tokens at decoding, after a noise-initialized fit, adds 2.35 points and helps \ours{}-lite most ($+4.48$). The gain is largest on the object benchmarks (COCO-20$^i$ $+5.50$, LVIS-92$^i$ $+5.45$) and absent on Chest X-ray, ISIC and RSDD, where the class name carries little that the exemplar does not.

\begin{table}[!htbp]
\centering
\scriptsize
\setlength{\tabcolsep}{3pt}
\renewcommand{\arraystretch}{1.08}
\resizebox{\linewidth}{!}{%
\begin{tabular}{@{}lrrrrrrrrrrrrrr@{}}
\toprule
 & \multicolumn{2}{c}{COCO-20$^i$} & \multicolumn{2}{c}{LVIS-92$^i$} & \multicolumn{2}{c}{X-ray} & \multicolumn{2}{c}{ISIC} & \multicolumn{2}{c}{RSDD} & \multicolumn{2}{c}{Mean} & \multicolumn{2}{c}{$\Delta$ default} \\
\cmidrule(lr){2-3}\cmidrule(lr){4-5}\cmidrule(lr){6-7}\cmidrule(lr){8-9}\cmidrule(lr){10-11}\cmidrule(lr){12-13}\cmidrule(lr){14-15}
Setting & AwSAM & lite & AwSAM & lite & AwSAM & lite & AwSAM & lite & AwSAM & lite & AwSAM & lite & AwSAM & lite \\
\midrule
\multicolumn{15}{@{}l}{\textit{Class-agnostic}} \\
\quad Gaussian noise, seed 0 \textit{(default)} & \textbf{67.37} & \textbf{65.29} & \textbf{52.10} & \textbf{43.52} & \textbf{90.42} & \textbf{89.40} & \textbf{64.76} & \textbf{66.11} & \textbf{46.72} & \textbf{44.70} & \textbf{64.27} & \textbf{61.80} & & \\
\quad Gaussian noise, seed 1 & 66.31 & 63.99 & 50.81 & 41.98 & 90.50 & 89.82 & 62.86 & 65.41 & 46.08 & 43.88 & 63.31 & 61.02 & \textcolor{cNEG}{-0.96} & \textcolor{cNEG}{-0.78} \\
\quad SAM~3 encoder features, 16 FPS cells & 65.59 & 61.32 & 50.99 & 42.55 & 90.38 & 89.32 & 63.46 & 65.48 & 44.63 & 43.45 & 63.01 & 60.42 & \textcolor{cNEG}{-1.26} & \textcolor{cNEG}{-1.38} \\
\quad SAM~3 no-text prompt (``visual'') & 52.31 & 55.62 & 43.76 & 37.41 & 91.04 & 90.13 & 53.22 & 65.16 & 41.99 & 38.18 & 56.46 & 57.30 & \textcolor{cNEG}{-7.81} & \textcolor{cNEG}{-4.51} \\
\multicolumn{15}{@{}l}{\textit{Class name (diagnostic)$^\ddagger$}} \\
\quad name embedding as start & 72.18 & 69.94 & 60.23 & 56.00 & 91.37 & 90.56 & 61.08 & 63.88 & 45.09 & 43.17 & 65.99 & 64.71 & \textcolor{cPOS}{+1.72} & \textcolor{cPOS}{+2.91} \\
\quad name tokens at decoding, noise start & 72.87 & 74.67 & 57.55 & 55.69 & 90.46 & 89.85 & 64.94 & 65.67 & 47.29 & 45.54 & 66.62 & 66.29 & \textcolor{cPOS}{+2.35} & \textcolor{cPOS}{+4.48} \\
\bottomrule
\end{tabular}}
\caption{\textbf{Token initialization.} mIoU (\%) at one shot on fold 0 of five benchmarks; every other setting is at its default (\textbf{bold}). FPS: farthest-point sampling over the feature cells inside the support mask. ``visual'' is the text SAM~3 itself uses when it is given no text prompt. $^\ddagger$Uses the episode's class name, which the protocol forbids; a diagnostic, not a method.}
\label{tab:supp-abl-init}
\end{table}

\subsubsection{Learned Prompt Encoder}
\label{app:abl-exenc}

A learned prompt encoder can replace the test-time fit, as in VRP-SAM~\citep{sun2024vrpsam}, but it transfers less beyond its training classes (Table~\ref{tab:supp-exenc}). We trained such an encoder for SAM~3 (3.3M parameters). Learned queries cross-attend the masked SAM~3 neck features of each support and emit the tokens in one forward pass. The encoder is trained episodically through the frozen SAM~3, with the loss of main-paper Eq.~1, on the 80 COCO classes. It leads \ours{}-lite only where its training classes are tested, on COCO-20$^i$ and, at one shot, PASCAL-5$^i$. On average, it trails \ours{}-lite by 9.12 at one shot and 14.39 at five, with the largest one-shot gaps on RSDD ($-22.20$) and OmniCrack ($-19.01$). On LVIS-92$^i$, whose query images it mostly saw in training, it still trails by 6.76 at one shot, so the gap follows the classes and not the images. The encoder needs 50~ms per support and 75~ms per query, against 5.5~s and 143~ms for \ours{} (Table~\ref{tab:supp-latency}). Amortizing the fit thus trades transfer beyond the training classes for a single forward pass.

\begin{table}[!htbp]
\centering
\scriptsize
\setlength{\tabcolsep}{3pt}
\renewcommand{\arraystretch}{1.08}
\resizebox{\linewidth}{!}{%
\begin{tabular}{@{}l rrrrrrrrrrrr r@{}}
\toprule
Method & PASCAL-5$^i$ & COCO-20$^i$ & LVIS-92$^i$ & KITTI & P.-Part & PACO & X-ray & ISIC & SUIM & iSAID & RSDD & Crack & Mean \\
\midrule
\multicolumn{14}{@{}l}{\textit{One shot}} \\
\quad Learned encoder, 4 tokens & \textbf{88.37}$^{\ast}$ & \textbf{73.17}$^{\ast}$ & 40.83 & 39.02 & 37.97 & 22.27 & 76.54 & 59.05 & 52.57 & 48.37 & 22.50 & 13.03 & 47.81 \\
\quad Learned encoder, 32 tokens & 88.36$^{\ast}$ & 72.81$^{\ast}$ & 38.76 & 33.16 & 37.31 & 22.22 & 81.71 & 65.79 & 51.53 & 48.18 & 22.62 & 12.20 & 47.89 \\
\quad \ours{}-lite & 87.97 & 66.12 & 47.59 & 49.51 & 50.67 & 36.33 & 89.40 & \textbf{66.11} & 61.21 & 51.47 & 44.70 & 32.04 & 56.93 \\
\quad \ours{} & 86.79 & 68.95 & \textbf{56.03} & \textbf{51.74} & \textbf{57.17} & \textbf{44.40} & \textbf{90.42} & 64.76 & \textbf{62.18} & \textbf{55.08} & \textbf{46.72} & \textbf{33.10} & \textbf{59.78} \\
\midrule
\multicolumn{14}{@{}l}{\textit{Five shots}} \\
\quad Learned encoder, 4 tokens & 89.70$^{\ast}$ & \textbf{76.97}$^{\ast}$ & 45.25 & 47.99 & 38.49 & 23.93 & 76.00 & 68.79 & 59.61 & 53.12 & 21.76 & 11.85 & 51.12 \\
\quad Learned encoder, 32 tokens & 89.65$^{\ast}$ & 76.62$^{\ast}$ & 43.17 & 40.99 & 37.54 & 24.05 & 81.01 & 72.43 & 58.18 & 52.60 & 21.95 & 10.92 & 50.76 \\
\quad \ours{}-lite & \textbf{91.87} & 73.96 & 60.43 & 60.39 & 60.63 & 47.67 & 91.09 & \textbf{76.32} & 70.35 & 63.09 & 51.86 & 38.41 & 65.51 \\
\quad \ours{} & 90.45 & 75.67 & \textbf{65.71} & \textbf{64.51} & \textbf{65.38} & \textbf{54.16} & \textbf{91.62} & 74.15 & \textbf{72.77} & \textbf{67.23} & \textbf{55.39} & \textbf{39.85} & \textbf{68.07} \\
\bottomrule
\end{tabular}}
\caption{\textbf{Learned prompt encoder.} mIoU (\%) on all 50 folds. The encoder predicts the tokens in one forward pass instead of fitting them; $^{\ast}$: classes seen in its training (COCO).}
\label{tab:supp-exenc}
\end{table}
\subsection{Localization Branch Design}
\label{app:abl-loc}
\subsubsection{Feature Backbone}
\label{app:abl-loc-backbone}

Every backbone improves on the concept tokens alone, but C-RADIOv4 improves most (Table~\ref{tab:supp-abl-backbone}). On the same $72\times72$ grid, the localization tokens add 2.47 points with C-RADIOv4, 1.57 with DINOv3 and 0.50 with DINOv2. The gap is widest on LVIS-92$^i$, where C-RADIOv4 adds 8.58 points and DINOv2 3.92. On Chest X-ray and ISIC the DINO backbones match or exceed C-RADIOv4, and on ISIC no backbone beats the concept tokens alone.

\begin{table}[!htbp]
\centering
\scriptsize
\setlength{\tabcolsep}{5pt}
\renewcommand{\arraystretch}{1.08}
\begin{tabular}{@{}lrrrrrrr@{}}
\toprule
Setting & COCO-20$^i$ & LVIS-92$^i$ & X-ray & ISIC & RSDD & Mean & $\Delta$ default \\
\midrule
\multicolumn{8}{@{}l}{\textit{Localization backbone}} \\
\quad none (\ours{}-lite) & 65.29 & 43.52 & 89.40 & 66.11 & 44.70 & 61.80 & \textcolor{cNEG}{-2.47} \\
\quad DINOv2-L/14 & 63.99 & 47.44 & 90.92 & 63.96 & 45.18 & 62.30 & \textcolor{cNEG}{-1.97} \\
\quad DINOv3-L/16 & 65.46 & 49.87 & 90.59 & 65.49 & 45.44 & 63.37 & \textcolor{cNEG}{-0.90} \\
\quad C-RADIOv4 \textit{(default)} & \textbf{67.37} & \textbf{52.10} & \textbf{90.42} & \textbf{64.76} & \textbf{46.72} & \textbf{64.27} & \\
\bottomrule
\end{tabular}
\caption{\textbf{Localization backbone.} mIoU (\%) at one shot on fold 0 of five benchmarks; every other setting is at its default (\textbf{bold}). Only the features the discriminant reads change, all on a $72\times72$ grid; the concept tokens are the default's.}
\label{tab:supp-abl-backbone}
\end{table}

\subsubsection{Localization Backbone: Points Only and SAM~3 Features}
\label{app:abl-loc-backbone-all}

C-RADIOv4 is not required, but it localizes best (Table~\ref{tab:supp-abl-backbone-all}). With points only and no fitted tokens, C-RADIOv4 scores 46.07 at one shot, DINOv3-L 45.44, INSID3's own DINOv3-L features 45.36 and the SAM~3 trunk 40.95 (per benchmark in Table~\ref{tab:supp-geo}). No backbone matches INSID3 (48.45), so a stronger encoder does not explain the lead of \ours{}. With the fitted tokens, localization adds 0.50 with DINOv2-L, 1.57 with DINOv3-L and 2.47 with C-RADIOv4 on the five ablation folds. The SAM~3 trunk also works. In the seven-benchmark refit, it adds 1.26, against 4.02 for C-RADIOv4. With no external encoder at all, \ours{}-lite still leads INSID3 by 8.48 over the twelve benchmarks. C-RADIOv4 counts both DINOv3 and SAM~3 among its distillation teachers~\citep{ranzinger2026cradiov4}, which may explain its edge.

\begin{table}[!htbp]
\centering
\scriptsize
\setlength{\tabcolsep}{4pt}
\renewcommand{\arraystretch}{1.08}
\begin{tabular}{@{}l rr rr rr@{}}
\toprule
 & \multicolumn{2}{c}{Points only, 12 benchmarks} & \multicolumn{2}{c}{With $P_s$, five folds} & \multicolumn{2}{c}{With $P_s$, seven folds} \\
\cmidrule(lr){2-3}\cmidrule(lr){4-5}\cmidrule(l){6-7}
Localization backbone & One shot & Five shots & mIoU & $\Delta$ none & mIoU & $\Delta$ none \\
\midrule
none (\ours{}-lite) & -- & -- & 61.80 & -- & 54.60 & -- \\
SAM~3 neck & 37.71 & 43.14 & -- & -- & 54.05 & $-0.55$ \\
SAM~3 trunk & 40.95 & 49.48 & -- & -- & 55.86 & $+1.26$ \\
DINOv2-L/14 & -- & -- & 62.30 & $+0.50$ & -- & -- \\
DINOv3-L/16 & \underline{45.44} & 52.67 & \underline{63.37} & $+1.57$ & \underline{57.92} & $+3.32$ \\
INSID3 features (DINOv3-L) & 45.36 & \underline{52.77} & -- & -- & -- & -- \\
C-RADIOv4 \textit{(default)} & \textbf{46.07} & \textbf{53.37} & \textbf{64.27} & $+2.47$ & \textbf{58.62} & $+4.02$ \\
\midrule
\textcolor{cINS}{INSID3} (reference) & 48.45 & 54.66 & 53.09 & -- & -- & -- \\
\bottomrule
\end{tabular}
\caption{\textbf{Localization backbone.} mIoU (\%). Points only: the localization tokens with no fitted tokens, all 50 folds. With $P_s$: one shot, fold 0 of the five ablation benchmarks (seven: plus PASCAL-Part and PACO-Part, one refit). $\Delta$ none: gain over \ours{}-lite. Best in bold, second best underlined.}
\label{tab:supp-abl-backbone-all}
\end{table}

\subsubsection{Discriminant Shrinkage}
\label{app:abl-loc-lda}

The discriminant is insensitive to its one hyperparameter (Table~\ref{tab:supp-abl-loc}). Shrinkage $\lambda$ of 0.5, 0.8 and 0.9 gives \sAbLamFive{}, \sAbDefault{} and \sAbLamNine{}, all within seed noise. Stronger shrinkage helps LVIS-92$^i$ monotonically, from 50.86 to 52.99, plausibly because its many small targets give few foreground cells and the least reliable covariance.

\subsubsection{Number of Points}
\label{app:abl-loc-points}

The best number of points depends on the target (Table~\ref{tab:supp-abl-loc}). Sixteen points per label help Chest X-ray, whose target spans two large lung fields. They cost almost three mIoU on COCO-20$^i$, plausibly because additional points fall on the uncertain edge of the discriminant's region. Four points cost almost two mIoU on LVIS-92$^i$, the benchmark with the most classes. Eight points per label are kept for every benchmark, although four score slightly higher on the five-benchmark mean (\sAbKFour{} against \sAbDefault{}), within seed noise.

\begin{table}[!htbp]
\centering
\scriptsize
\setlength{\tabcolsep}{5pt}
\renewcommand{\arraystretch}{1.08}
\begin{tabular}{@{}lrrrrrrr@{}}
\toprule
Setting & COCO-20$^i$ & LVIS-92$^i$ & X-ray & ISIC & RSDD & Mean & $\Delta$ default \\
\midrule
\multicolumn{8}{@{}l}{\textit{Shrinkage $\lambda$}} \\
\quad 0.5 & 67.43 & 50.86 & 90.79 & 64.82 & 46.95 & 64.17 & \textcolor{cNEG}{-0.10} \\
\quad 0.8 \textit{(default)} & \textbf{67.37} & \textbf{52.10} & \textbf{90.42} & \textbf{64.76} & \textbf{46.72} & \textbf{64.27} & \textbf{} \\
\quad 0.9 & 67.45 & 52.99 & 90.45 & 64.36 & 46.42 & 64.33 & \textcolor{cPOS}{+0.06} \\
\multicolumn{8}{@{}l}{\textit{Points per label $K$}} \\
\quad 4 & 68.26 & 50.25 & 90.63 & 66.34 & 46.55 & 64.41 & \textcolor{cPOS}{+0.13} \\
\quad 8 \textit{(default)} & \textbf{67.37} & \textbf{52.10} & \textbf{90.42} & \textbf{64.76} & \textbf{46.72} & \textbf{64.27} & \textbf{} \\
\quad 16 & 64.65 & 52.03 & 91.18 & 63.12 & 47.10 & 63.62 & \textcolor{cNEG}{-0.66} \\
\bottomrule
\end{tabular}
\caption{\textbf{Localization-branch settings.} mIoU (\%) on fold 0 of COCO-20$^i$, LVIS-92$^i$, Chest X-ray, ISIC and RSDD, one shot, every other setting at its default (\textbf{bold}). These settings only change the localization tokens, so there is no \emph{lite} column.}
\label{tab:supp-abl-loc}
\end{table}

\subsubsection{Accuracy and Coverage of the Points}
\label{app:abl-loc-points-stats}

The exemplar discriminant is partly specific to its support, but it still carries the class (Table~\ref{tab:supp-pts}). At one shot, its positive region reaches an IoU of 0.84 on the support it was fitted on, but 0.53 on the query. Pooling five supports narrows this gap, to 0.81 against 0.64. With a support of another class, the region reaches only 0.13 on the same queries. ISIC is the exception (0.53), since all its classes are skin lesions. For the points, 0.67 of the positive points fall on the target, and 0.96 of the negative points fall off it. The positive points hit 0.80 of the ground-truth components.

\begin{table}[!htbp]
\centering
\scriptsize
\setlength{\tabcolsep}{3pt}
\renewcommand{\arraystretch}{1.08}
\resizebox{\linewidth}{!}{%
\begin{tabular}{@{}l rrr rrr rrr rrr@{}}
\toprule
 & \multicolumn{6}{c}{One shot} & \multicolumn{6}{c}{Five shots} \\
\cmidrule(lr){2-7}\cmidrule(l){8-13}
 & \multicolumn{3}{c}{Region IoU} & \multicolumn{3}{c}{Points} & \multicolumn{3}{c}{Region IoU} & \multicolumn{3}{c}{Points} \\
\cmidrule(lr){2-4}\cmidrule(lr){5-7}\cmidrule(lr){8-10}\cmidrule(l){11-13}
Benchmark & Support & Query & \hd{Wrong\\class} & \hd{Pos.\\prec.} & \hd{Neg.\\prec.} & \hd{Comp.\\hit} & Support & Query & \hd{Wrong\\class} & \hd{Pos.\\prec.} & \hd{Neg.\\prec.} & \hd{Comp.\\hit} \\
\midrule
PASCAL-5$^i$ & 0.94 & 0.64 & 0.21 & 0.85 & 0.96 & 0.84 & 0.93 & 0.81 & 0.16 & 0.91 & 0.98 & 0.90 \\
COCO-20$^i$ & 0.86 & 0.55 & 0.04 & 0.72 & 0.97 & 0.84 & 0.84 & 0.68 & 0.03 & 0.79 & 0.98 & 0.90 \\
LVIS-92$^i$ & 0.76 & 0.45 & 0.01 & 0.67 & 0.99 & 0.75 & 0.75 & 0.56 & 0.01 & 0.69 & 0.99 & 0.83 \\
KITTI & 0.66 & 0.39 & 0.06 & 0.52 & 0.98 & 0.56 & 0.67 & 0.50 & 0.07 & 0.60 & 0.99 & 0.64 \\
\midrule
PASCAL-Part & 0.87 & 0.52 & 0.08 & 0.72 & 0.94 & 0.90 & 0.83 & 0.68 & 0.10 & 0.72 & 0.96 & 0.97 \\
PACO-Part & 0.86 & 0.41 & 0.02 & 0.63 & 0.96 & 0.77 & 0.82 & 0.58 & 0.03 & 0.66 & 0.97 & 0.89 \\
\midrule
Chest X-ray & 0.93 & 0.89 & -- & 0.90 & 1.00 & 1.00 & 0.91 & 0.90 & -- & 0.93 & 1.00 & 1.00 \\
ISIC & 0.92 & 0.55 & 0.53 & 0.64 & 0.93 & 0.97 & 0.89 & 0.65 & 0.62 & 0.63 & 0.94 & 0.99 \\
SUIM & 0.88 & 0.53 & 0.12 & 0.69 & 0.89 & 0.77 & 0.88 & 0.66 & 0.10 & 0.76 & 0.92 & 0.81 \\
iSAID & 0.87 & 0.51 & 0.07 & 0.70 & 0.93 & 0.72 & 0.86 & 0.63 & 0.06 & 0.75 & 0.95 & 0.78 \\
RSDD & 0.79 & 0.40 & 0.14 & 0.59 & 0.98 & 0.71 & 0.73 & 0.54 & 0.18 & 0.63 & 0.99 & 0.83 \\
OmniCrack & 0.68 & 0.50 & -- & 0.41 & 1.00 & 0.77 & 0.64 & 0.54 & -- & 0.46 & 1.00 & 0.78 \\
\midrule
\textit{Mean} & 0.84 & 0.53 & 0.13 & 0.67 & 0.96 & 0.80 & 0.81 & 0.64 & 0.14 & 0.71 & 0.97 & 0.86 \\
\bottomrule
\end{tabular}}
\caption{\textbf{Exemplar discriminant and its points} (C-RADIOv4, all 50 folds). Region IoU: the positive region $D>0$ against the ground truth on the $72\times72$ grid, on the support it was fitted on, on the query, and on the query with a support of another class. Pos./Neg.\ prec.: share of positive points on the target and of negative points off it. Comp.\ hit: share of ground-truth components hit by a positive point.}
\label{tab:supp-pts}
\end{table}

\subsubsection{Concept Prompt and Localization Evidence}
\label{app:abl-branches}

The Concept Branch alone already produces masks, so it also localizes: \ours{}-lite scores 56.93 with no points (Table~\ref{tab:supp-branches-group}). The two branches are therefore better described as a query-independent concept prompt and query-specific localization evidence. The localization tokens add most on parts ($+7.29$ at one shot), where the target must be told apart from its surrounding object, and least on cross-domain benchmarks ($+1.22$). Their evidence comes from the support. The discriminant is fitted on the C-RADIOv4 features of the support, and the IoU of its region falls from 0.49 to 0.13 when the support shows another class (Table~\ref{tab:supp-pts}, ten benchmarks with several classes). Point quality limits the branch. With no fitted tokens, oracle points drawn the same way from the query's ground truth score 61.25, against 46.07 for our points. On PASCAL-5$^i$ and ISIC, where our points lower the mIoU, oracle points raise it by 3.48 and 4.51 over $P_s$ alone (Table~\ref{tab:supp-ofit}).

\begin{table}[!htbp]
\centering
\scriptsize
\setlength{\tabcolsep}{4pt}
\renewcommand{\arraystretch}{1.08}
\begin{tabular}{@{}cl rrrr@{}}
\toprule
 & Prompt & Natural (4) & Part (2) & Cross-domain (6) & Mean of 12 \\
\midrule
\multirow{6}{*}{\rotatebox{90}{\textit{\textbf{One-shot}}}} & Only Points (localization tokens) & 48.76 & 41.82 & 45.70 & 46.07 \\
 & Only Concept (\ours{}-lite) & 62.80 & 43.50 & 57.49 & 56.93 \\
 & \textbf{\ours{}} & \textbf{65.88} & \textbf{50.79} & \textbf{58.71} & \textbf{59.78} \\
 & \quad\textit{$\Delta$ from localization} & \textcolor{cPOS}{+3.08} & \textcolor{cPOS}{+7.29} & \textcolor{cPOS}{+1.22} & \textcolor{cPOS}{+2.85} \\
 & \quad\textit{$\Delta$ from the Concept Branch} & \textcolor{cPOS}{+17.12} & \textcolor{cPOS}{+8.97} & \textcolor{cPOS}{+13.00} & \textcolor{cPOS}{+13.70} \\
 & Oracle points only (diagnostic) & 67.07 & 55.39 & 59.32 & 61.25 \\
\midrule
\multirow{6}{*}{\rotatebox{90}{\textit{\textbf{Five-shot}}}} & Only Points (localization tokens) & 58.36 & 48.02 & 51.82 & 53.37 \\
 & Only Concept (\ours{}-lite) & 71.66 & 54.15 & 65.19 & 65.51 \\
 & \textbf{\ours{}} & \textbf{74.09} & \textbf{59.77} & \textbf{66.84} & \textbf{68.07} \\
 & \quad\textit{$\Delta$ from localization} & \textcolor{cPOS}{+2.42} & \textcolor{cPOS}{+5.62} & \textcolor{cPOS}{+1.65} & \textcolor{cPOS}{+2.57} \\
 & \quad\textit{$\Delta$ from the Concept Branch} & \textcolor{cPOS}{+15.73} & \textcolor{cPOS}{+11.75} & \textcolor{cPOS}{+15.01} & \textcolor{cPOS}{+14.71} \\
 & Oracle points only (diagnostic) & 66.94 & 55.63 & 59.72 & 61.45 \\
\bottomrule
\end{tabular}
\caption{\textbf{What each branch contributes, by benchmark group.} mIoU (\%) on all 50 folds, from the runs of main-paper Table~2. Oracle points: the same $8+8$ points drawn from the query's ground truth, decoded with no fitted tokens.}
\label{tab:supp-branches-group}
\end{table}

\begin{table}[!htbp]
\centering
\scriptsize
\setlength{\tabcolsep}{4pt}
\renewcommand{\arraystretch}{1.08}
\begin{tabular}{@{}l rrrr c@{}}
\toprule
Benchmark & $P_s$ alone & \hd{+ C-RADIOv4\\points} & \hd{+ oracle\\points} & \hd{Oracle points\\alone} & \hd{Main-paper Table~1\\(\ours{}-lite / \ours{})} \\
\midrule
PASCAL-5$^i$ (4 folds) & 87.93 & 86.79 & 91.41 & 92.05 & 87.97 / 86.79 \\
ISIC & 66.11 & 64.92 & 70.62 & 45.60 & 66.11 / 64.76 \\
\bottomrule
\end{tabular}
\caption{\textbf{Our points against oracle points where localization hurts.} One-shot mIoU (\%), one refit of the default configuration. Oracle points: drawn the same way from the query's ground truth.}
\label{tab:supp-ofit}
\end{table}

\subsubsection{Localization Alone}
\label{app:abl-loc-alone}

Table~\ref{tab:supp-geo} decodes the localization tokens with no fitted tokens, so nothing is optimized at test time. With C-RADIOv4 this is Only Points of main-paper Table~2 (46.07 at one shot, 53.37 at five). DINOv3-L scores 45.44 and 52.67, INSID3's own DINOv3-L features 45.36 and 52.77, and SAM~3's own trunk 40.95 and 49.48. No backbone matches INSID3 on the mean (48.45 and 54.66), so the lead of \ours{} comes from the fitted tokens. Oracle points, drawn the same way from the query's ground truth, reach 61.25 and 61.45, so point quality is the main limit of the branch.

\begin{table}[!htbp]
\centering
\scriptsize
\setlength{\tabcolsep}{3pt}
\renewcommand{\arraystretch}{1.08}
\resizebox{\linewidth}{!}{%
\begin{tabular}{@{}l rrrrrrrrrrrr r@{}}
\toprule
Method & PASCAL-5$^i$ & COCO-20$^i$ & LVIS-92$^i$ & KITTI & P.-Part & PACO & X-ray & ISIC & SUIM & iSAID & RSDD & Crack & Mean \\
\midrule
\multicolumn{14}{@{}l}{\textit{One shot, points only}} \\
\quad C-RADIOv4 \textit{(default)} & \textbf{72.05} & \textbf{51.32} & \textbf{39.05} & \textbf{32.61} & \textbf{49.35} & \textbf{34.28} & 84.88 & 38.11 & 53.05 & \textbf{49.23} & \textbf{36.16} & 12.80 & \textbf{46.07} \\
\quad DINOv3-L & \underline{69.63} & 50.61 & \underline{37.42} & 30.58 & 47.81 & \underline{33.76} & 84.85 & 39.64 & \textbf{55.09} & 46.91 & 33.67 & \underline{15.29} & \underline{45.44} \\
\quad INSID3 features & 67.93 & \underline{50.86} & 36.59 & \underline{31.41} & \underline{48.44} & 32.89 & 86.33 & 39.61 & \underline{53.93} & \underline{49.05} & \underline{35.42} & 11.84 & 45.36 \\
\quad SAM~3 trunk & 60.92 & 38.32 & 21.54 & 25.07 & 45.54 & 29.12 & \textbf{88.13} & \textbf{49.39} & 45.85 & 42.88 & 32.72 & 11.89 & 40.95 \\
\quad SAM~3 neck & 54.56 & 33.46 & 18.33 & 21.72 & 42.07 & 26.31 & \underline{86.47} & \underline{42.54} & 41.81 & 38.62 & 29.04 & \textbf{17.56} & 37.71 \\
\quad Oracle points & 92.05 & 75.82 & 58.23 & 42.19 & 60.29 & 50.48 & 87.76 & 45.61 & 78.02 & 70.22 & 54.33 & 19.97 & 61.25 \\
\multicolumn{14}{@{}l}{\textit{One shot, reference}} \\
\quad INSID3 & 68.48 & 56.74 & 41.62 & 32.81 & 50.23 & 37.25 & 80.36 & 56.12 & 54.62 & 51.95 & 33.97 & 17.19 & 48.45 \\
\quad \ours{}-lite & 87.97 & 66.12 & 47.59 & 49.51 & 50.67 & 36.33 & 89.40 & 66.11 & 61.21 & 51.47 & 44.70 & 32.04 & 56.93 \\
\quad \ours{} & 86.79 & 68.95 & 56.03 & 51.74 & 57.17 & 44.40 & 90.42 & 64.76 & 62.18 & 55.08 & 46.72 & 33.10 & 59.78 \\
\midrule
\multicolumn{14}{@{}l}{\textit{Five shots, points only}} \\
\quad C-RADIOv4 \textit{(default)} & \textbf{84.11} & \textbf{64.04} & \textbf{44.79} & \underline{40.49} & \textbf{55.48} & \textbf{40.55} & 86.50 & 41.84 & \textbf{65.91} & \textbf{59.03} & \textbf{40.71} & 16.95 & \textbf{53.37} \\
\quad DINOv3-L & \underline{83.38} & \underline{62.93} & \underline{44.21} & \textbf{40.89} & 53.94 & 39.53 & 87.55 & 43.10 & \underline{65.48} & 56.86 & 38.05 & 16.08 & 52.67 \\
\quad INSID3 features & 83.18 & 62.30 & 43.36 & 39.68 & \underline{54.35} & \underline{39.56} & \textbf{88.35} & 43.10 & 65.27 & \underline{58.74} & \underline{39.94} & 15.37 & \underline{52.77} \\
\quad SAM~3 trunk & 74.02 & 53.70 & 29.30 & 31.47 & 52.33 & 36.63 & \underline{87.93} & \textbf{59.50} & 59.47 & 53.50 & 38.13 & \underline{17.83} & 49.48 \\
\quad SAM~3 neck & 66.32 & 43.00 & 23.82 & 27.13 & 45.80 & 30.72 & 87.21 & \underline{46.81} & 52.39 & 47.37 & 28.31 & \textbf{18.81} & 43.14 \\
\quad Oracle points & 92.05 & 75.80 & 57.15 & 42.78 & 60.84 & 50.42 & 86.61 & 50.47 & 78.35 & 70.22 & 53.72 & 18.98 & 61.45 \\
\multicolumn{14}{@{}l}{\textit{Five shots, reference}} \\
\quad INSID3 & 80.04 & 64.66 & 45.89 & 41.24 & 58.92 & 44.86 & 78.90 & 66.12 & 63.22 & 58.33 & 35.74 & 18.06 & 54.66 \\
\quad \ours{}-lite & 91.87 & 73.96 & 60.43 & 60.39 & 60.63 & 47.67 & 91.09 & 76.32 & 70.35 & 63.09 & 51.86 & 38.41 & 65.51 \\
\quad \ours{} & 90.45 & 75.67 & 65.71 & 64.51 & 65.38 & 54.16 & 91.62 & 74.15 & 72.77 & 67.23 & 55.39 & 39.85 & 68.07 \\
\bottomrule
\end{tabular}}
\caption{\textbf{Localization alone.} mIoU (\%) on all 50 folds, decoding the localization tokens of each backbone with no fitted tokens. Oracle: points from the query's ground truth. Best backbone in bold, second best underlined.}
\label{tab:supp-geo}
\end{table}

\subsection{Instance Read-Out and Absent Concepts}
\label{app:instance}
\subsubsection{Semantic and Instance Heads}
\label{app:fithead}

The fitted prompt supports an instance read-out, but the semantic head is the better target on our benchmarks (Table~\ref{tab:supp-fithead}). SAM~3's object decoder reads the same prompt sequence as its semantic head, so a prompt can be fitted against either head and read through either. For each episode, we fitted two prompts on the same views from the same noise. One is fitted against the semantic head, as in the paper, and one against the instance head, with the same loss on the union of its instance masks. Fitted and read on the semantic head, \ours{} scores 60.25. The same prompt read as instance masks scores 57.62 at the best confidence threshold of SAM~3's read-out (0.3) and 54.88 at its default of 0.5, where 20.2\% of the queries keep no mask. Fitting on the instance head calibrates these confidences. The instance read-out then reaches 58.81, the presence factor no longer matters, and 1.0\% of the queries stay empty. This score remains 1.44 below the default (95\% CI [0.43, 2.81]), with the largest loss on parts (41.79 against 46.51). Read through the semantic head, the instance-fitted prompt scores 59.14. Its fit also takes 2.4 times as long, since every step runs the object decoder.

\begin{table}[!htbp]
\centering
\scriptsize
\setlength{\tabcolsep}{4pt}
\renewcommand{\arraystretch}{1.08}
\begin{tabular}{@{}l rrrr r rr@{}}
\toprule
 & \multicolumn{4}{c}{\ours{}} & \ours{}-lite & \multicolumn{2}{c}{\ours{}} \\
\cmidrule(lr){2-5}\cmidrule(lr){6-6}\cmidrule(l){7-8}
Fit and read-out & Natural & Part & Cross-domain & Mean & Mean & \hd{Masks\\kept} & \hd{Empty\\(\%)} \\
\midrule
\multicolumn{8}{@{}l}{\textit{Fitted on the semantic head (as in the paper)}} \\
\quad Semantic head, logit $>0$ & 65.55 & \textbf{46.51} & \textbf{61.29} & \textbf{60.25} & \textbf{56.32} & -- & 0.1 \\
\quad Instance masks, score $\times$ presence $>0.1$ & 44.25 & 27.77 & 47.15 & 42.95 & 44.05 & 30.1 & 2.7 \\
\quad Instance masks, score $\times$ presence $>0.3$ & 63.93 & 40.56 & 59.11 & 57.62 & 47.07 & 3.8 & 8.3 \\
\quad Instance masks, score $\times$ presence $>0.5$ & 63.48 & 36.38 & 55.32 & 54.88 & 37.77 & 1.8 & 20.2 \\
\quad Instance masks, score $\times$ presence $>0.7$ & 47.16 & 17.93 & 39.86 & 38.64 & 24.39 & 1.0 & 46.4 \\
\quad Instance masks, score $>0.3$ (no presence) & 62.18 & 42.50 & 59.11 & 57.36 & 54.42 & 4.6 & 1.5 \\
\quad Instance masks, score $>0.5$ (no presence) & 65.56 & 43.42 & 59.27 & 58.72 & 53.33 & 2.1 & 7.3 \\
\quad Instance masks, score $>0.7$ (no presence) & 55.75 & 29.40 & 51.26 & 49.11 & 43.89 & 1.2 & 29.3 \\
\quad Semantic head, emptied if presence $\leq0.3$ & \textbf{66.08} & \underline{45.30} & \underline{60.83} & \underline{59.99} & 51.83 & -- & 3.4 \\
\quad Semantic head, emptied if presence $\leq0.5$ & 65.71 & 42.52 & 59.42 & 58.70 & 45.68 & -- & 7.5 \\
\midrule
\multicolumn{8}{@{}l}{\textit{Fitted on the instance head}} \\
\quad Semantic head, logit $>0$ & \underline{65.88} & 42.56 & 60.17 & 59.14 & 53.76 & -- & 0.0 \\
\quad Instance masks, score $\times$ presence $>0.1$ & 61.28 & 42.71 & 58.49 & 56.79 & 54.78 & 44.3 & 0.2 \\
\quad Instance masks, score $\times$ presence $>0.3$ & 65.31 & 41.79 & 60.15 & 58.81 & \underline{55.57} & 9.3 & 1.0 \\
\quad Instance masks, score $\times$ presence $>0.5$ & 64.83 & 39.67 & 58.75 & 57.60 & 53.25 & 4.2 & 5.3 \\
\quad Instance masks, score $\times$ presence $>0.7$ & 61.23 & 32.79 & 53.77 & 52.76 & 48.18 & 2.5 & 18.3 \\
\quad Instance masks, score $>0.3$ (no presence) & 65.30 & 41.73 & 60.17 & 58.81 & 55.53 & 9.3 & 0.6 \\
\quad Instance masks, score $>0.5$ (no presence) & 64.81 & 39.96 & 58.77 & 57.65 & 53.29 & 4.2 & 4.6 \\
\quad Instance masks, score $>0.7$ (no presence) & 61.21 & 32.87 & 53.77 & 52.77 & 48.47 & 2.5 & 17.9 \\
\quad Semantic head, emptied if presence $\leq0.3$ & \underline{65.88} & 42.56 & 60.18 & 59.14 & 53.76 & -- & 0.2 \\
\quad Semantic head, emptied if presence $\leq0.5$ & \underline{65.88} & 42.56 & 60.15 & 59.13 & 53.72 & -- & 0.3 \\
\bottomrule
\end{tabular}
\caption{\textbf{Semantic and instance heads, for fitting and for reading.} One-shot mIoU (\%) on 100-episode subsets of fold 0 of all twelve benchmarks; both prompts are fitted on the same views from the same noise. Instance masks: union of the masks SAM~3's instance read-out keeps. Masks kept: mean per query. Empty: share of queries with no mask. Best in bold, second best underlined.}
\label{tab:supp-fithead}
\end{table}

\subsubsection{Presence and Absent Concepts}
\label{app:presence}

None of the signals we tested can reject queries without the concept at no cost, so absent concepts remain a limitation of \ours{} (Tables~\ref{tab:supp-presence} and~\ref{tab:supp-gates}). An instance read-out relies on SAM~3's presence head, so we measured how well presence signals separate queries that contain the concept from queries that do not. With our fitted prompt, the presence head reaches an AUC of 0.822, and the best score of the exemplar discriminant reaches 0.937. Neither can gate the mask without a cost. Emptying the mask when the presence is below 0.5 correctly empties 91.9\% of the queries without the concept, but it also empties 30.14\% of those with it, at a cost of 14.63 mIoU. The mildest rule, a non-positive discriminant score together with a presence below 0.3, correctly empties 53.3\% and costs 0.58 mIoU.

\begin{table}[!htbp]
\centering
\scriptsize
\setlength{\tabcolsep}{4pt}
\renewcommand{\arraystretch}{1.08}
\begin{tabular}{@{}l rrr@{}}
\toprule
Signal (fitted prompt, COCO-20$^i$) & \hd{Present\\median} & \hd{Absent\\median} & AUC \\
\midrule
Presence head of SAM~3 & 0.59 & 0.12 & 0.822 \\
Exemplar discriminant, best query score & 136.9 & $-19.6$ & \textbf{0.937} \\
Semantic logit, 99.9th percentile & 7.09 & 5.19 & 0.755 \\
\bottomrule
\end{tabular}
\caption{\textbf{Does a signal tell that the concept is absent?} 400 queries that contain the support's class against 400 that do not (COCO-20$^i$). AUC: probability that a present query scores above an absent one.}
\label{tab:supp-presence}
\end{table}

\begin{table}[!htbp]
\centering
\scriptsize
\setlength{\tabcolsep}{4pt}
\renewcommand{\arraystretch}{1.08}
\begin{tabular}{@{}l rrrr@{}}
\toprule
Rule that empties the mask & \hd{Absent queries\\correctly empty (\%)} & \hd{Present queries\\wrongly emptied (\%)} & \hd{mIoU on\\present} & $\Delta$ \\
\midrule
none \textit{(default)} & 0.0 & 0.00 & 51.45 & \\
presence $<0.5$ & 91.9 & 30.14 & 36.82 & \textcolor{cNEG}{$-14.63$} \\
presence $<0.3$ & 81.8 & 16.39 & 43.59 & \textcolor{cNEG}{$-7.85$} \\
presence $<0.1$ & 46.2 & 4.32 & 49.34 & \textcolor{cNEG}{$-2.11$} \\
discriminant score $\leq 0$ & 62.2 & 4.99 & 50.14 & \textcolor{cNEG}{$-1.31$} \\
discriminant score $\leq 0$ and presence $<0.3$ & 53.3 & 1.87 & 50.87 & \textcolor{cNEG}{$-0.58$} \\
\midrule
\textcolor{cINS}{INSID3} (no gate) & 29.1 & -- & -- & \\
\textcolor{cGF}{GF-SAM} (no gate) & 0.0 & -- & -- & \\
\bottomrule
\end{tabular}
\caption{\textbf{Gating the mask on an absence signal.} 4{,}000 COCO queries without the support's class and 7{,}911 one-shot episodes of the twelve benchmarks, where the class is present.}
\label{tab:supp-gates}
\end{table}
\section{Class Name versus Exemplar}
\label{app:vocab}

Section~4.3 of the main paper separates the exemplar's contribution from that of SAM~3's vocabulary for FSS-SAM3, M2C and \ours{}, on six benchmarks at one shot. This section gives the criterion behind its known and unknown vocabulary groups, extends the comparison to all twelve benchmarks and to five shots, resolves it by class, and asks whether exemplars can achieve same level of accuracy as the SAM-3 with name. \ours{} receives the name at decoding time as SAM~3's own text tokens placed before $[P_s;L_q]$, so one enrollment serves both settings.

\subsection{Grouping Benchmarks by Vocabulary}
\label{app:vocab-groups}

A benchmark is grouped by two independent tests (Table~\ref{tab:supp-vocab-criteria}). The measured test asks whether SAM~3, prompted with the name alone, segments a class at IoU~$\geq$~50 over the class's one-shot query images. It uses no exemplar method's output, so the grouping does not select on the margins we report.

The lexical test asks whether the class name is a COCO, LVIS or PASCAL category (common object vocabulary). A benchmark is \emph{known} if both shares are at least 70\%, \emph{unknown} if both are at most 30\%, and \emph{intermediate} otherwise. This rule yields the three known and three unknown benchmarks of main paper Table~3. On KITTI, Chest X-ray, SUIM and iSAID the tests disagree: SAM~3 segments most of their classes from the name alone, although fewer than half of the names are COCO, LVIS or PASCAL categories, so SAM~3's vocabulary extends beyond these category lists. ISIC and OmniCrack fall between the thresholds, with low shares on both tests.

\begin{table}
\centering
\scriptsize
\setlength{\tabcolsep}{5pt}
\renewcommand{\arraystretch}{1.08}
\begin{tabular}{@{}llrrrr@{}}
\toprule
Group & Benchmark & Classes & Measured (\%) & Lexical (\%) & SAM~3 + name \\
\midrule
\multirow{3}{*}{Known} & PASCAL-5$^i$ & 20 & 100.0 & 90.0 & 90.92 \\
 & COCO-20$^i$ & 80 & 96.2 & 83.8 & 78.81 \\
 & LVIS-92$^i$ & 920 & 84.5 & 100.0 & 70.80 \\
\midrule
\multirow{6}{*}{Intermediate} & KITTI & 19 & 84.2 & 47.4 & 68.96 \\
 & Chest X-ray & 1 & 100.0 & 0.0 & 86.16 \\
 & ISIC & 3 & 33.3 & 0.0 & 40.75 \\
 & SUIM & 7 & 57.1 & 14.3 & 55.59 \\
 & iSAID & 15 & 60.0 & 13.3 & 53.19 \\
 & OmniCrack & 16 & 37.5 & 0.0 & 40.74 \\
\midrule
\multirow{3}{*}{Unknown} & PASCAL-Part & 56 & 28.6 & 0.0 & 26.76 \\
 & PACO-Part & 303 & 29.4 & 0.0 & 35.77 \\
 & RSDD & 7 & 14.3 & 14.3 & 29.61 \\
\bottomrule
\end{tabular}
\caption{\textbf{Assigning benchmarks to vocabulary groups.} \emph{Measured}: share of classes that SAM~3 prompted with the name alone segments at IoU~$\geq$~50 on a held-out half of the class's query images. \emph{Lexical}: share of class names that are COCO, LVIS or PASCAL categories. Known: both $\geq$70\%; unknown: both $\leq$30\%. Last column: name-only SAM~3 mIoU on the evaluation episodes.}
\label{tab:supp-vocab-criteria}
\end{table}

\subsection{All Twelve Benchmarks at One and Five Shots}
\label{app:text}  

On the six intermediate benchmarks of Table~\ref{tab:supp-vocab-criteria}, which Table~\ref{tab:supp-text1} adds to w, \ours{} without the name exceeds name-only SAM~3 on average (\sTxtMidAwEx{} against \sTxtMidRef{}) but not on KITTI or OmniCrack. The name raises this average to \sTxtMidAwNm{}. For the priors, the name can instead override the exemplar or lift them above \ours{}. On Chest X-ray, the class name ``lung field'' drops FSS-SAM3 from \sFssXrayEx{} to \sFssXrayNm{}. On KITTI, M2C with the name (\sKittiMtwocNm{}) exceeds \ours{} with it (\sKittiAwNm{}). This is consistent with M2C optimizing its concept on top of text embedding, where KITTI's driving classes are well represented.

\begin{table}[!htbp]
\centering
\scriptsize
\setlength{\tabcolsep}{1.6pt}
\renewcommand{\arraystretch}{1.0}
\resizebox{\linewidth}{!}{%
\begin{tabular}{@{}c l r cccc !{\color{black!25}\vrule} c cccc !{\color{black!25}\vrule} c@{}}
\toprule
 & & \textit{\textbf{Name}} & \multicolumn{5}{c}{\textit{\textbf{Exemplar}}} & \multicolumn{5}{c}{\textit{\textbf{Exemplar + name}}} \\
\cmidrule(lr){3-3}\cmidrule(lr){4-8}\cmidrule(l){9-13}
 & Benchmark & \textcolor{cREF}{SAM~3} & \textcolor{cFSS}{FSS-SAM3} & \textcolor{cM2C}{M2C} & \textcolor{cPOSL}{AwSAM-lite} & \textcolor{cPOS}{AwSAM} & \textcolor{cPOS}{vs.\ M2C} & \textcolor{cFSS}{FSS-SAM3} & \textcolor{cM2C}{M2C} & \textcolor{cPOSL}{AwSAM-lite} & \textcolor{cPOS}{AwSAM} & \textcolor{cPOS}{vs.\ M2C} \\
\midrule
\multirow{5}{*}{\rotatebox{90}{\hd{\textit{\textbf{Known}}\\\textit{\textbf{vocabulary}}}}} & PASCAL-5$^i$ & \textcolor{cREF}{90.92} & \textcolor{cFSS}{\underline{80.57}} & \textcolor{cM2C}{71.21} & \textcolor{cPOSL}{87.97} & \textcolor{cPOS}{\textbf{86.79}} & \textcolor{cPOS}{\textbf{+15.58}} & \textcolor{cFSS}{\underline{89.11}} & \textcolor{cM2C}{85.65} & \textcolor{cPOSL}{90.23} & \textcolor{cPOS}{\textbf{89.39}} & \textcolor{cPOS}{\textbf{+3.73}} \\
 & COCO-20$^i$ & \textcolor{cREF}{78.81} & \textcolor{cFSS}{\underline{55.53}} & \textcolor{cM2C}{50.59} & \textcolor{cPOSL}{66.12} & \textcolor{cPOS}{\textbf{68.95}} & \textcolor{cPOS}{\textbf{+18.35}} & \textcolor{cFSS}{\textbf{74.31}} & \textcolor{cM2C}{71.44} & \textcolor{cPOSL}{74.47} & \textcolor{cPOS}{\underline{74.15}} & \textcolor{cPOS}{\textbf{+2.70}} \\
 & LVIS-92$^i$ & \textcolor{cREF}{70.80} & \textcolor{cFSS}{31.25} & \textcolor{cM2C}{\underline{34.43}} & \textcolor{cPOSL}{47.59} & \textcolor{cPOS}{\textbf{56.03}} & \textcolor{cPOS}{\textbf{+21.60}} & \textcolor{cFSS}{52.35} & \textcolor{cM2C}{\underline{57.68}} & \textcolor{cPOSL}{59.58} & \textcolor{cPOS}{\textbf{61.67}} & \textcolor{cPOS}{\textbf{+3.99}} \\
\cmidrule(l){2-13}
 & \textit{Mean} & \textcolor{cREF}{80.17} & \textcolor{cFSS}{\underline{55.78}} & \textcolor{cM2C}{52.08} & \textcolor{cPOSL}{67.22} & \textcolor{cPOS}{\textbf{70.59}} & \textcolor{cPOS}{\textbf{+18.51}} & \textcolor{cFSS}{\underline{71.92}} & \textcolor{cM2C}{71.59} & \textcolor{cPOSL}{74.76} & \textcolor{cPOS}{\textbf{75.07}} & \textcolor{cPOS}{\textbf{+3.47}} \\
\cmidrule(l){2-13}
 & $\Delta_{\text{SAM-3}}$ & \textcolor{cREF}{0.00} & \textcolor{cNEG}{-24.39} & \textcolor{cNEG}{-28.10} & \textcolor{cNEG}{-12.95} & \textcolor{cNEG}{-9.59} &  & \textcolor{cNEG}{-8.25} & \textcolor{cNEG}{-8.58} & \textcolor{cNEG}{-5.41} & \textcolor{cNEG}{-5.11} &  \\
\midrule
\multirow{8}{*}{\rotatebox{90}{\hd{\textit{\textbf{Intermediate}}\\\textit{\textbf{vocabulary}}}}} & KITTI & \textcolor{cREF}{68.96} & \textcolor{cFSS}{30.74} & \textcolor{cM2C}{\underline{34.58}} & \textcolor{cPOSL}{49.51} & \textcolor{cPOS}{\textbf{51.74}} & \textcolor{cPOS}{\textbf{+17.16}} & \textcolor{cFSS}{\underline{62.20}} & \textcolor{cM2C}{\textbf{65.26}} & \textcolor{cPOSL}{57.95} & \textcolor{cPOS}{57.43} & \textcolor{cNEG}{\textbf{-7.83}} \\
 & Chest X-ray & \textcolor{cREF}{86.16} & \textcolor{cFSS}{\underline{87.90}} & \textcolor{cM2C}{82.82} & \textcolor{cPOSL}{89.40} & \textcolor{cPOS}{\textbf{90.42}} & \textcolor{cPOS}{\textbf{+7.59}} & \textcolor{cFSS}{1.01} & \textcolor{cM2C}{\underline{85.21}} & \textcolor{cPOSL}{89.85} & \textcolor{cPOS}{\textbf{90.46}} & \textcolor{cPOS}{\textbf{+5.25}} \\
 & ISIC & \textcolor{cREF}{40.75} & \textcolor{cFSS}{\textbf{68.08}} & \textcolor{cM2C}{54.13} & \textcolor{cPOSL}{66.11} & \textcolor{cPOS}{\underline{64.76}} & \textcolor{cPOS}{\textbf{+10.63}} & \textcolor{cFSS}{18.87} & \textcolor{cM2C}{\underline{61.31}} & \textcolor{cPOSL}{65.67} & \textcolor{cPOS}{\textbf{64.94}} & \textcolor{cPOS}{\textbf{+3.63}} \\
 & SUIM & \textcolor{cREF}{55.59} & \textcolor{cFSS}{39.29} & \textcolor{cM2C}{\underline{45.98}} & \textcolor{cPOSL}{61.21} & \textcolor{cPOS}{\textbf{62.18}} & \textcolor{cPOS}{\textbf{+16.20}} & \textcolor{cFSS}{42.23} & \textcolor{cM2C}{\underline{48.69}} & \textcolor{cPOSL}{64.67} & \textcolor{cPOS}{\textbf{64.28}} & \textcolor{cPOS}{\textbf{+15.59}} \\
 & iSAID & \textcolor{cREF}{53.19} & \textcolor{cFSS}{30.20} & \textcolor{cM2C}{\underline{43.00}} & \textcolor{cPOSL}{51.47} & \textcolor{cPOS}{\textbf{55.08}} & \textcolor{cPOS}{\textbf{+12.08}} & \textcolor{cFSS}{41.54} & \textcolor{cM2C}{\underline{48.93}} & \textcolor{cPOSL}{55.51} & \textcolor{cPOS}{\textbf{57.20}} & \textcolor{cPOS}{\textbf{+8.27}} \\
 & OmniCrack & \textcolor{cREF}{40.74} & \textcolor{cFSS}{14.00} & \textcolor{cM2C}{\underline{30.11}} & \textcolor{cPOSL}{32.04} & \textcolor{cPOS}{\textbf{33.10}} & \textcolor{cPOS}{\textbf{+2.99}} & \textcolor{cFSS}{31.67} & \textcolor{cM2C}{\underline{37.24}} & \textcolor{cPOSL}{36.69} & \textcolor{cPOS}{\textbf{37.37}} & \textcolor{cPOS}{\textbf{+0.13}} \\
\cmidrule(l){2-13}
 & \textit{Mean} & \textcolor{cREF}{57.56} & \textcolor{cFSS}{45.04} & \textcolor{cM2C}{\underline{48.44}} & \textcolor{cPOSL}{58.29} & \textcolor{cPOS}{\textbf{59.55}} & \textcolor{cPOS}{\textbf{+11.11}} & \textcolor{cFSS}{32.92} & \textcolor{cM2C}{\underline{57.77}} & \textcolor{cPOSL}{61.72} & \textcolor{cPOS}{\textbf{61.95}} & \textcolor{cPOS}{\textbf{+4.17}} \\
\cmidrule(l){2-13}
 & $\Delta_{\text{SAM-3}}$ & \textcolor{cREF}{0.00} & \textcolor{cNEG}{-12.53} & \textcolor{cNEG}{-9.13} & \textcolor{cPOS}{+0.73} & \textcolor{cPOS}{+1.98} &  & \textcolor{cNEG}{-24.64} & \textcolor{cPOS}{+0.21} & \textcolor{cPOS}{+4.16} & \textcolor{cPOS}{+4.38} &  \\
\midrule
\multirow{5}{*}{\rotatebox{90}{\hd{\textit{\textbf{Unknown}}\\\textit{\textbf{vocabulary}}}}} & PASCAL-Part & \textcolor{cREF}{26.76} & \textcolor{cFSS}{36.48} & \textcolor{cM2C}{\underline{40.33}} & \textcolor{cPOSL}{50.67} & \textcolor{cPOS}{\textbf{57.17}} & \textcolor{cPOS}{\textbf{+16.84}} & \textcolor{cFSS}{6.51} & \textcolor{cM2C}{\underline{46.13}} & \textcolor{cPOSL}{50.11} & \textcolor{cPOS}{\textbf{57.02}} & \textcolor{cPOS}{\textbf{+10.89}} \\
 & PACO-Part & \textcolor{cREF}{35.77} & \textcolor{cFSS}{20.63} & \textcolor{cM2C}{\underline{29.05}} & \textcolor{cPOSL}{36.33} & \textcolor{cPOS}{\textbf{44.40}} & \textcolor{cPOS}{\textbf{+15.35}} & \textcolor{cFSS}{11.48} & \textcolor{cM2C}{\underline{40.44}} & \textcolor{cPOSL}{38.73} & \textcolor{cPOS}{\textbf{45.90}} & \textcolor{cPOS}{\textbf{+5.46}} \\
 & RSDD & \textcolor{cREF}{29.61} & \textcolor{cFSS}{\underline{29.63}} & \textcolor{cM2C}{29.19} & \textcolor{cPOSL}{44.70} & \textcolor{cPOS}{\textbf{46.72}} & \textcolor{cPOS}{\textbf{+17.53}} & \textcolor{cFSS}{26.82} & \textcolor{cM2C}{\underline{34.92}} & \textcolor{cPOSL}{45.54} & \textcolor{cPOS}{\textbf{47.29}} & \textcolor{cPOS}{\textbf{+12.37}} \\
\cmidrule(l){2-13}
 & \textit{Mean} & \textcolor{cREF}{30.71} & \textcolor{cFSS}{28.91} & \textcolor{cM2C}{\underline{32.86}} & \textcolor{cPOSL}{43.90} & \textcolor{cPOS}{\textbf{49.43}} & \textcolor{cPOS}{\textbf{+16.57}} & \textcolor{cFSS}{14.94} & \textcolor{cM2C}{\underline{40.50}} & \textcolor{cPOSL}{44.79} & \textcolor{cPOS}{\textbf{50.07}} & \textcolor{cPOS}{\textbf{+9.57}} \\
\cmidrule(l){2-13}
 & $\Delta_{\text{SAM-3}}$ & \textcolor{cREF}{0.00} & \textcolor{cNEG}{-1.80} & \textcolor{cPOS}{+2.14} & \textcolor{cPOS}{+13.18} & \textcolor{cPOS}{+18.72} &  & \textcolor{cNEG}{-15.78} & \textcolor{cPOS}{+9.78} & \textcolor{cPOS}{+14.08} & \textcolor{cPOS}{+19.36} &  \\
\midrule
\multicolumn{2}{@{}l}{\textit{Mean (all 12)}} & \textcolor{cREF}{56.50} & \textcolor{cFSS}{43.69} & \textcolor{cM2C}{\underline{45.45}} & \textcolor{cPOSL}{56.93} & \textcolor{cPOS}{\textbf{59.78}} & \textcolor{cPOS}{\textbf{+14.33}} & \textcolor{cFSS}{38.18} & \textcolor{cM2C}{\underline{56.91}} & \textcolor{cPOSL}{60.75} & \textcolor{cPOS}{\textbf{62.26}} & \textcolor{cPOS}{\textbf{+5.35}} \\
\bottomrule
\end{tabular}}
\caption{\textbf{Class name vs.\ exemplar on all twelve benchmarks, one shot (mIoU, \%, $\uparrow$).} Groups follow Table~\ref{tab:supp-vocab-criteria}; SAM~3 is prompted with the name alone; \textbf{bold} best and \underline{underline} second per row within each prompt group (AwSAM-lite not ranked); $\Delta_{\text{SAM-3}}$ relative to name-only SAM~3; \emph{vs.\ M2C} is AwSAM minus M2C under the same prompt.}
\label{tab:supp-text1}
\end{table}

At five shots (Table~\ref{tab:supp-text5}), the exemplars alone lift every method above name-only SAM~3 on the unknown group: FSS-SAM3 by +13.28, M2C by +20.94 and \ours{} by +27.60. The main paper's finding that the priors stay near name-only SAM~3 on unknown vocabulary therefore holds at one shot only. \ours{}'s lead over M2C on that group narrows from +16.57 to +6.66. On the known group, \ours{} without the name comes within three points of name-only SAM~3 on average. Table~\ref{tab:supp-text5} repeats the name-only scores of Table~\ref{tab:supp-text1}, so on LVIS-92$^i$ this comparison may also mix accuracy with class composition (Section~\ref{app:benchmarks}).

\begin{table}[!htbp]
\centering
\scriptsize
\setlength{\tabcolsep}{1.6pt}
\renewcommand{\arraystretch}{1.0}
\resizebox{\linewidth}{!}{%
\begin{tabular}{@{}c l r cccc !{\color{black!25}\vrule} c ccc@{}}
\toprule
 & & \textit{\textbf{Name}} & \multicolumn{5}{c}{\textit{\textbf{Exemplar}}} & \multicolumn{3}{c}{\textit{\textbf{Exemplar + name}}} \\
\cmidrule(lr){3-3}\cmidrule(lr){4-8}\cmidrule(l){9-11}
 & Benchmark & \textcolor{cREF}{SAM~3} & \textcolor{cFSS}{FSS-SAM3} & \textcolor{cM2C}{M2C} & \textcolor{cPOSL}{AwSAM-lite} & \textcolor{cPOS}{AwSAM} & \textcolor{cPOS}{vs.\ M2C} & \textcolor{cFSS}{FSS-SAM3} & \textcolor{cPOSL}{AwSAM-lite} & \textcolor{cPOS}{AwSAM} \\
\midrule
\multirow{5}{*}{\rotatebox{90}{\hd{\textit{\textbf{Known}}\\\textit{\textbf{vocabulary}}}}} & PASCAL-5$^i$ & \textcolor{cREF}{90.92} & \textcolor{cFSS}{\underline{87.06}} & \textcolor{cM2C}{83.35} & \textcolor{cPOSL}{91.87} & \textcolor{cPOS}{\textbf{90.45}} & \textcolor{cPOS}{\textbf{+7.10}} & \textcolor{cFSS}{\underline{88.73}} & \textcolor{cPOSL}{91.63} & \textcolor{cPOS}{\textbf{91.12}} \\
 & COCO-20$^i$ & \textcolor{cREF}{78.81} & \textcolor{cFSS}{\underline{68.99}} & \textcolor{cM2C}{65.59} & \textcolor{cPOSL}{73.96} & \textcolor{cPOS}{\textbf{75.67}} & \textcolor{cPOS}{\textbf{+10.08}} & \textcolor{cFSS}{\underline{74.55}} & \textcolor{cPOSL}{76.73} & \textcolor{cPOS}{\textbf{77.21}} \\
 & LVIS-92$^i$ & \textcolor{cREF}{70.80} & \textcolor{cFSS}{47.07} & \textcolor{cM2C}{\underline{54.94}} & \textcolor{cPOSL}{60.43} & \textcolor{cPOS}{\textbf{65.71}} & \textcolor{cPOS}{\textbf{+10.77}} & \textcolor{cFSS}{\underline{60.34}} & \textcolor{cPOSL}{65.39} & \textcolor{cPOS}{\textbf{68.04}} \\
\cmidrule(l){2-11}
 & \textit{Mean} & \textcolor{cREF}{80.17} & \textcolor{cFSS}{67.71} & \textcolor{cM2C}{\underline{67.96}} & \textcolor{cPOSL}{75.42} & \textcolor{cPOS}{\textbf{77.28}} & \textcolor{cPOS}{\textbf{+9.32}} & \textcolor{cFSS}{\underline{74.54}} & \textcolor{cPOSL}{77.92} & \textcolor{cPOS}{\textbf{78.79}} \\
\cmidrule(l){2-11}
 & $\Delta_{\text{SAM-3}}$ & \textcolor{cREF}{0.00} & \textcolor{cNEG}{-12.47} & \textcolor{cNEG}{-12.21} & \textcolor{cNEG}{-4.75} & \textcolor{cNEG}{-2.90} &  & \textcolor{cNEG}{-5.63} & \textcolor{cNEG}{-2.26} & \textcolor{cNEG}{-1.39} \\
\midrule
\multirow{8}{*}{\rotatebox{90}{\hd{\textit{\textbf{Intermediate}}\\\textit{\textbf{vocabulary}}}}} & KITTI & \textcolor{cREF}{68.96} & \textcolor{cFSS}{42.63} & \textcolor{cM2C}{\underline{59.37}} & \textcolor{cPOSL}{60.39} & \textcolor{cPOS}{\textbf{64.51}} & \textcolor{cPOS}{\textbf{+5.14}} & \textcolor{cFSS}{\underline{60.93}} & \textcolor{cPOSL}{67.66} & \textcolor{cPOS}{\textbf{68.22}} \\
 & Chest X-ray & \textcolor{cREF}{86.16} & \textcolor{cFSS}{71.96} & \textcolor{cM2C}{\underline{87.97}} & \textcolor{cPOSL}{91.09} & \textcolor{cPOS}{\textbf{91.62}} & \textcolor{cPOS}{\textbf{+3.65}} & \textcolor{cFSS}{\underline{1.52}} & \textcolor{cPOSL}{91.25} & \textcolor{cPOS}{\textbf{91.59}} \\
 & ISIC & \textcolor{cREF}{40.75} & \textcolor{cFSS}{\textbf{75.06}} & \textcolor{cM2C}{70.60} & \textcolor{cPOSL}{76.32} & \textcolor{cPOS}{\underline{74.15}} & \textcolor{cPOS}{\textbf{+3.55}} & \textcolor{cFSS}{\underline{42.60}} & \textcolor{cPOSL}{76.04} & \textcolor{cPOS}{\textbf{74.18}} \\
 & SUIM & \textcolor{cREF}{55.59} & \textcolor{cFSS}{56.93} & \textcolor{cM2C}{\underline{60.80}} & \textcolor{cPOSL}{70.35} & \textcolor{cPOS}{\textbf{72.77}} & \textcolor{cPOS}{\textbf{+11.97}} & \textcolor{cFSS}{\underline{51.23}} & \textcolor{cPOSL}{71.26} & \textcolor{cPOS}{\textbf{73.38}} \\
 & iSAID & \textcolor{cREF}{53.19} & \textcolor{cFSS}{45.20} & \textcolor{cM2C}{\underline{57.94}} & \textcolor{cPOSL}{63.09} & \textcolor{cPOS}{\textbf{67.23}} & \textcolor{cPOS}{\textbf{+9.29}} & \textcolor{cFSS}{\underline{51.13}} & \textcolor{cPOSL}{64.01} & \textcolor{cPOS}{\textbf{67.35}} \\
 & OmniCrack & \textcolor{cREF}{40.74} & \textcolor{cFSS}{20.89} & \textcolor{cM2C}{\underline{33.03}} & \textcolor{cPOSL}{38.41} & \textcolor{cPOS}{\textbf{39.85}} & \textcolor{cPOS}{\textbf{+6.82}} & \textcolor{cFSS}{\underline{31.18}} & \textcolor{cPOSL}{38.89} & \textcolor{cPOS}{\textbf{40.32}} \\
\cmidrule(l){2-11}
 & \textit{Mean} & \textcolor{cREF}{57.56} & \textcolor{cFSS}{52.11} & \textcolor{cM2C}{\underline{61.62}} & \textcolor{cPOSL}{66.61} & \textcolor{cPOS}{\textbf{68.36}} & \textcolor{cPOS}{\textbf{+6.74}} & \textcolor{cFSS}{\underline{39.76}} & \textcolor{cPOSL}{68.19} & \textcolor{cPOS}{\textbf{69.17}} \\
\cmidrule(l){2-11}
 & $\Delta_{\text{SAM-3}}$ & \textcolor{cREF}{0.00} & \textcolor{cNEG}{-5.45} & \textcolor{cPOS}{+4.06} & \textcolor{cPOS}{+9.05} & \textcolor{cPOS}{+10.79} &  & \textcolor{cNEG}{-17.80} & \textcolor{cPOS}{+10.62} & \textcolor{cPOS}{+11.61} \\
\midrule
\multirow{5}{*}{\rotatebox{90}{\hd{\textit{\textbf{Unknown}}\\\textit{\textbf{vocabulary}}}}} & PASCAL-Part & \textcolor{cREF}{26.76} & \textcolor{cFSS}{56.32} & \textcolor{cM2C}{\underline{61.35}} & \textcolor{cPOSL}{60.63} & \textcolor{cPOS}{\textbf{65.38}} & \textcolor{cPOS}{\textbf{+4.03}} & \textcolor{cFSS}{\underline{17.93}} & \textcolor{cPOSL}{59.84} & \textcolor{cPOS}{\textbf{66.07}} \\
 & PACO-Part & \textcolor{cREF}{35.77} & \textcolor{cFSS}{38.37} & \textcolor{cM2C}{\underline{46.31}} & \textcolor{cPOSL}{47.67} & \textcolor{cPOS}{\textbf{54.16}} & \textcolor{cPOS}{\textbf{+7.86}} & \textcolor{cFSS}{\underline{28.54}} & \textcolor{cPOSL}{49.52} & \textcolor{cPOS}{\textbf{55.29}} \\
 & RSDD & \textcolor{cREF}{29.61} & \textcolor{cFSS}{37.30} & \textcolor{cM2C}{\underline{47.30}} & \textcolor{cPOSL}{51.86} & \textcolor{cPOS}{\textbf{55.39}} & \textcolor{cPOS}{\textbf{+8.10}} & \textcolor{cFSS}{\underline{40.11}} & \textcolor{cPOSL}{51.63} & \textcolor{cPOS}{\textbf{55.07}} \\
\cmidrule(l){2-11}
 & \textit{Mean} & \textcolor{cREF}{30.71} & \textcolor{cFSS}{44.00} & \textcolor{cM2C}{\underline{51.65}} & \textcolor{cPOSL}{53.39} & \textcolor{cPOS}{\textbf{58.31}} & \textcolor{cPOS}{\textbf{+6.66}} & \textcolor{cFSS}{\underline{28.86}} & \textcolor{cPOSL}{53.66} & \textcolor{cPOS}{\textbf{58.81}} \\
\cmidrule(l){2-11}
 & $\Delta_{\text{SAM-3}}$ & \textcolor{cREF}{0.00} & \textcolor{cPOS}{+13.28} & \textcolor{cPOS}{+20.94} & \textcolor{cPOS}{+22.67} & \textcolor{cPOS}{+27.60} &  & \textcolor{cNEG}{-1.86} & \textcolor{cPOS}{+22.95} & \textcolor{cPOS}{+28.09} \\
\midrule
\multicolumn{2}{@{}l}{\textit{Mean (all 12)}} & \textcolor{cREF}{56.50} & \textcolor{cFSS}{53.98} & \textcolor{cM2C}{\underline{60.71}} & \textcolor{cPOSL}{65.51} & \textcolor{cPOS}{\textbf{68.07}} & \textcolor{cPOS}{\textbf{+7.36}} & \textcolor{cFSS}{\underline{45.73}} & \textcolor{cPOSL}{66.99} & \textcolor{cPOS}{\textbf{68.99}} \\
\bottomrule
\end{tabular}}
\caption{\textbf{Class name vs.\ exemplar on all twelve benchmarks, five shots (mIoU, \%, $\uparrow$).} Groups follow Table~\ref{tab:supp-vocab-criteria}; SAM~3 is prompted with the name alone; \textbf{bold} best and \underline{underline} second per row within each prompt group (AwSAM-lite not ranked); $\Delta_{\text{SAM-3}}$ relative to name-only SAM~3; \emph{vs.\ M2C} is AwSAM minus M2C under the same prompt. M2C + name has not completed every fold at five shots and is omitted.}
\label{tab:supp-text5}
\end{table}

\FloatBarrier
\subsection{Every Class on One Axis}
\label{app:vocab-classes}

\begin{figure}[!htbp]
\centering
\includegraphics[width=\linewidth]{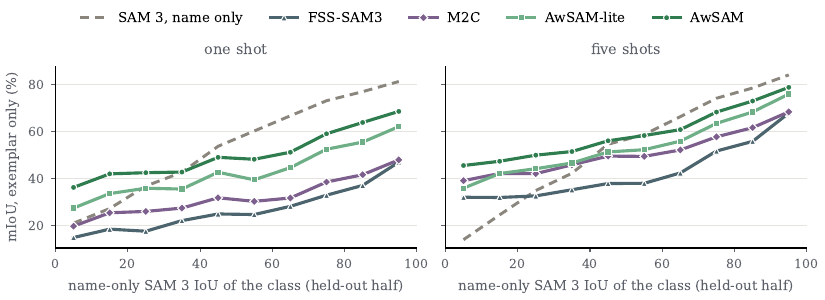}
\caption{\textbf{Exemplar alone along the nameability axis.} mIoU from the exemplar alone in each bin of name-only SAM~3 IoU, at one shot (left, 2{,}687 class halves) and five shots (right, 2{,}193 class halves, those with five-shot episodes). Dashed: SAM~3 prompted with the class name alone, on the same class halves.}
\label{fig:supp-bins}
\end{figure}

Benchmark groups are coarse, because one benchmark mixes classes the vocabulary knows and classes it does not; LVIS-92$^i$ alone holds 920 classes of every kind. We therefore place every class of the twelve benchmarks on one axis: the IoU that SAM~3 prompted with the name alone reaches on one half of the class's query images. FSS-SAM3, M2C, \ours{}-lite and \ours{}, each with and without the name, are scored on the other half, so no image is used both to place a class and to score it. Both directions are kept, giving 2{,}687 class halves from 1{,}447 classes (Tables~\ref{tab:supp-bins-abs} and~\ref{tab:supp-bins-delta}, Figure~\ref{fig:supp-bins}).

With one exemplar, only \ours{} beats the class name where the name is weak (Figure~\ref{fig:supp-bins}, left). On classes whose name-only SAM~3 IoU is below 40, \ours{} matches or exceeds name-only SAM~3 in every bin (36.2 against 21.0 in the lowest), while FSS-SAM3 and M2C stay below it in every bin. Across all class halves, \ours{} still trails the name (55.0 against 62.5), because the name wins on the classes SAM~3 knows. Five exemplars close this gap (right). Every exemplar method now beats the name on the least-nameable classes, and \ours{} matches or exceeds it up to a name-only IoU of 50 and trails by at most 5.9 above. Averaged over all class halves, \ours{} overtakes the name (64.2 against 63.6). \ours{} leads every other method in every bin at both shot counts.

\begin{table}
\centering
\scriptsize
\setlength{\tabcolsep}{2pt}
\renewcommand{\arraystretch}{1.08}
\resizebox{\linewidth}{!}{%
\begin{tabular}{@{}lrrrrrrrrrrrrrr@{}}
\toprule
 & \multicolumn{4}{c}{\textit{name alone fails}} & \multicolumn{4}{c}{\textit{name alone gets halfway}} & \multicolumn{5}{c}{\textit{name alone nearly solves it}} &  \\
\cmidrule(lr){2-5}\cmidrule(lr){6-9}\cmidrule(lr){10-14}
SAM~3 + name IoU & 0--10 & 10--20 & 20--30 & \textbf{mean} & 30--40 & 40--50 & 50--60 & \textbf{mean} & 60--70 & 70--80 & 80--90 & 90--100 & \textbf{mean} & all \\
\midrule
\textit{class halves} & \textit{170} & \textit{162} & \textit{164} & \textit{496} & \textit{136} & \textit{185} & \textit{226} & \textit{547} & \textit{268} & \textit{384} & \textit{535} & \textit{457} & \textit{1644} & \textit{2687} \\
\midrule 
\textcolor{cREF}{SAM~3, name only} & \textcolor{cREF}{20.99} & \textcolor{cREF}{27.22} & \textcolor{cREF}{36.81} & \textcolor{cREF}{\textbf{28.26}} & \textcolor{cREF}{42.68} & \textcolor{cREF}{53.77} & \textcolor{cREF}{60.29} & \textcolor{cREF}{\textbf{53.71}} & \textcolor{cREF}{66.78} & \textcolor{cREF}{73.19} & \textcolor{cREF}{77.07} & \textcolor{cREF}{81.39} & \textcolor{cREF}{\textbf{75.69}} & \textcolor{cREF}{62.46} \\
\midrule
\textcolor{cFSS}{FSS-SAM3} & \textcolor{cFSS}{14.87} & \textcolor{cFSS}{18.43} & \textcolor{cFSS}{17.56} & \textcolor{cFSS}{\textbf{16.92}} & \textcolor{cFSS}{22.07} & \textcolor{cFSS}{24.91} & \textcolor{cFSS}{24.67} & \textcolor{cFSS}{\textbf{24.10}} & \textcolor{cFSS}{28.16} & \textcolor{cFSS}{32.91} & \textcolor{cFSS}{37.08} & \textcolor{cFSS}{47.02} & \textcolor{cFSS}{\textbf{37.42}} & \textcolor{cFSS}{30.92} \\
\textcolor{cM2C}{M2C} & \textcolor{cM2C}{19.70} & \textcolor{cM2C}{25.42} & \textcolor{cM2C}{26.00} & \textcolor{cM2C}{\textbf{23.65}} & \textcolor{cM2C}{27.42} & \textcolor{cM2C}{31.80} & \textcolor{cM2C}{30.29} & \textcolor{cM2C}{\textbf{30.09}} & \textcolor{cM2C}{31.73} & \textcolor{cM2C}{38.53} & \textcolor{cM2C}{41.65} & \textcolor{cM2C}{47.98} & \textcolor{cM2C}{\textbf{41.06}} & \textcolor{cM2C}{35.62} \\
\textcolor{cPOSL}{AwSAM-lite} & \textcolor{cPOSL}{27.43} & \textcolor{cPOSL}{33.60} & \textcolor{cPOSL}{35.89} & \textcolor{cPOSL}{\textbf{32.24}} & \textcolor{cPOSL}{35.53} & \textcolor{cPOSL}{42.71} & \textcolor{cPOSL}{39.47} & \textcolor{cPOSL}{\textbf{39.58}} & \textcolor{cPOSL}{44.67} & \textcolor{cPOSL}{52.51} & \textcolor{cPOSL}{55.56} & \textcolor{cPOSL}{62.15} & \textcolor{cPOSL}{\textbf{54.90}} & \textcolor{cPOSL}{47.60} \\
\textcolor{cPOS}{AwSAM} & \textcolor{cPOS}{36.24} & \textcolor{cPOS}{42.01} & \textcolor{cPOS}{42.51} & \textcolor{cPOS}{\textbf{40.20}} & \textcolor{cPOS}{42.79} & \textcolor{cPOS}{49.06} & \textcolor{cPOS}{48.23} & \textcolor{cPOS}{\textbf{47.16}} & \textcolor{cPOS}{51.25} & \textcolor{cPOS}{59.11} & \textcolor{cPOS}{63.93} & \textcolor{cPOS}{68.65} & \textcolor{cPOS}{\textbf{62.05}} & \textcolor{cPOS}{54.98} \\
\midrule
\textcolor{cFSS}{FSS-SAM3 + name} & \textcolor{cFSS}{7.79} & \textcolor{cFSS}{10.40} & \textcolor{cFSS}{15.51} & \textcolor{cFSS}{\textbf{11.20}} & \textcolor{cFSS}{19.96} & \textcolor{cFSS}{32.21} & \textcolor{cFSS}{35.11} & \textcolor{cFSS}{\textbf{30.36}} & \textcolor{cFSS}{44.49} & \textcolor{cFSS}{51.73} & \textcolor{cFSS}{59.80} & \textcolor{cFSS}{65.27} & \textcolor{cFSS}{\textbf{56.94}} & \textcolor{cFSS}{43.09} \\
\textcolor{cM2C}{M2C + name} & \textcolor{cM2C}{30.72} & \textcolor{cM2C}{38.23} & \textcolor{cM2C}{38.36} & \textcolor{cM2C}{\textbf{35.70}} & \textcolor{cM2C}{39.28} & \textcolor{cM2C}{48.66} & \textcolor{cM2C}{49.25} & \textcolor{cM2C}{\textbf{46.57}} & \textcolor{cM2C}{53.55} & \textcolor{cM2C}{60.74} & \textcolor{cM2C}{65.52} & \textcolor{cM2C}{69.87} & \textcolor{cM2C}{\textbf{63.66}} & \textcolor{cM2C}{55.02} \\
\textcolor{cPOSL}{AwSAM-lite + name} & \textcolor{cPOSL}{29.83} & \textcolor{cPOSL}{36.60} & \textcolor{cPOSL}{38.81} & \textcolor{cPOSL}{\textbf{35.01}} & \textcolor{cPOSL}{41.85} & \textcolor{cPOSL}{49.56} & \textcolor{cPOSL}{49.44} & \textcolor{cPOSL}{\textbf{47.60}} & \textcolor{cPOSL}{55.22} & \textcolor{cPOSL}{62.53} & \textcolor{cPOSL}{67.83} & \textcolor{cPOSL}{72.15} & \textcolor{cPOSL}{\textbf{65.74}} & \textcolor{cPOSL}{56.37} \\
\textcolor{cPOS}{AwSAM + name} & \textcolor{cPOS}{39.16} & \textcolor{cPOS}{43.52} & \textcolor{cPOS}{44.58} & \textcolor{cPOS}{\textbf{42.38}} & \textcolor{cPOS}{45.62} & \textcolor{cPOS}{52.87} & \textcolor{cPOS}{52.58} & \textcolor{cPOS}{\textbf{50.95}} & \textcolor{cPOS}{56.58} & \textcolor{cPOS}{64.69} & \textcolor{cPOS}{68.85} & \textcolor{cPOS}{73.53} & \textcolor{cPOS}{\textbf{67.18}} & \textcolor{cPOS}{59.30} \\
\midrule
\textcolor{cPOS}{\textit{AwSAM $-$ best prior}} & \textcolor{cPOS}{+12.83} & \textcolor{cPOS}{+12.55} & \textcolor{cPOS}{+13.21} & \textcolor{cPOS}{+12.86} & \textcolor{cPOS}{+11.31} & \textcolor{cPOS}{+12.57} & \textcolor{cPOS}{+12.21} & \textcolor{cPOS}{+12.11} & \textcolor{cPOS}{+13.36} & \textcolor{cPOS}{+14.70} & \textcolor{cPOS}{+14.67} & \textcolor{cPOS}{+12.07} & \textcolor{cPOS}{+13.74} & \textcolor{cPOS}{+13.25} \\
\textcolor{cPOS}{\textit{AwSAM $-$ best prior, + name}} & \textcolor{cPOS}{+6.17} & \textcolor{cPOS}{+3.77} & \textcolor{cPOS}{+3.65} & \textcolor{cPOS}{+4.55} & \textcolor{cPOS}{+3.00} & \textcolor{cPOS}{+0.23} & \textcolor{cNEG}{-0.62} & \textcolor{cPOS}{+0.57} & \textcolor{cNEG}{-1.60} & \textcolor{cPOS}{+0.01} & \textcolor{cNEG}{-1.40} & \textcolor{cNEG}{-1.22} & \textcolor{cNEG}{-1.05} & \textcolor{cPOS}{+0.31} \\
\bottomrule
\end{tabular}}
\caption{\textbf{Every class, ordered by how far its name alone gets SAM~3} (one shot, mIoU). Each class half is placed by name-only SAM~3's IoU on one half of its query images, and every row is scored on the other half; both directions are kept as separate class halves, 2{,}687 from all twelve benchmarks. Band means are over class halves. Best prior: the better of FSS-SAM3 and M2C on each class half.}
\label{tab:supp-bins-abs}
\end{table}

\begin{table}
\centering
\scriptsize
\setlength{\tabcolsep}{2pt}
\renewcommand{\arraystretch}{1.08}
\resizebox{\linewidth}{!}{%
\begin{tabular}{@{}lrrrrrrrrrrrrrr@{}}
\toprule
 & \multicolumn{4}{c}{\textit{name alone fails}} & \multicolumn{4}{c}{\textit{name alone gets halfway}} & \multicolumn{5}{c}{\textit{name alone nearly solves it}} &  \\
\cmidrule(lr){2-5}\cmidrule(lr){6-9}\cmidrule(lr){10-14}
name-only SAM~3 IoU & 0--10 & 10--20 & 20--30 & \textbf{mean} & 30--40 & 40--50 & 50--60 & \textbf{mean} & 60--70 & 70--80 & 80--90 & 90--100 & \textbf{mean} & all \\
\midrule
\multicolumn{15}{@{}l}{\textbf{\textit{One shot}}} \\
\quad \textit{class halves} & \textit{170} & \textit{162} & \textit{164} & \textit{496} & \textit{136} & \textit{185} & \textit{226} & \textit{547} & \textit{268} & \textit{384} & \textit{535} & \textit{457} & \textit{1644} & \textit{2687} \\
\quad \textcolor{cREF}{SAM~3, name only} & \textcolor{cREF}{20.99} & \textcolor{cREF}{27.22} & \textcolor{cREF}{36.81} & \textcolor{cREF}{\textbf{28.26}} & \textcolor{cREF}{42.68} & \textcolor{cREF}{53.77} & \textcolor{cREF}{60.29} & \textcolor{cREF}{\textbf{53.71}} & \textcolor{cREF}{66.78} & \textcolor{cREF}{73.19} & \textcolor{cREF}{77.07} & \textcolor{cREF}{81.39} & \textcolor{cREF}{\textbf{75.69}} & \textcolor{cREF}{62.46} \\
\quad \textcolor{cFSS}{$\Delta_{\text{SAM-3}}$ FSS-SAM3} & \textcolor{cNEG}{-6.13} & \textcolor{cNEG}{-8.79} & \textcolor{cNEG}{-19.25} & \textcolor{cNEG}{\textbf{-11.34}} & \textcolor{cNEG}{-20.61} & \textcolor{cNEG}{-28.86} & \textcolor{cNEG}{-35.62} & \textcolor{cNEG}{\textbf{-29.60}} & \textcolor{cNEG}{-38.62} & \textcolor{cNEG}{-40.28} & \textcolor{cNEG}{-39.99} & \textcolor{cNEG}{-34.36} & \textcolor{cNEG}{\textbf{-38.27}} & \textcolor{cNEG}{-31.53} \\
\quad \textcolor{cM2C}{$\Delta_{\text{SAM-3}}$ M2C} & \textcolor{cNEG}{-1.29} & \textcolor{cNEG}{-1.80} & \textcolor{cNEG}{-10.81} & \textcolor{cNEG}{\textbf{-4.61}} & \textcolor{cNEG}{-15.26} & \textcolor{cNEG}{-21.97} & \textcolor{cNEG}{-29.99} & \textcolor{cNEG}{\textbf{-23.62}} & \textcolor{cNEG}{-35.05} & \textcolor{cNEG}{-34.66} & \textcolor{cNEG}{-35.42} & \textcolor{cNEG}{-33.41} & \textcolor{cNEG}{\textbf{-34.62}} & \textcolor{cNEG}{-26.84} \\
\quad \textcolor{cPOSL}{$\Delta_{\text{SAM-3}}$ AwSAM-lite} & \textcolor{cPOS}{+6.43} & \textcolor{cPOS}{+6.38} & \textcolor{cNEG}{-0.92} & \textcolor{cPOS}{\textbf{+3.99}} & \textcolor{cNEG}{-7.15} & \textcolor{cNEG}{-11.06} & \textcolor{cNEG}{-20.82} & \textcolor{cNEG}{\textbf{-14.12}} & \textcolor{cNEG}{-22.11} & \textcolor{cNEG}{-20.68} & \textcolor{cNEG}{-21.51} & \textcolor{cNEG}{-19.23} & \textcolor{cNEG}{\textbf{-20.78}} & \textcolor{cNEG}{-14.85} \\
\quad \textcolor{cPOS}{$\Delta_{\text{SAM-3}}$ AwSAM} & \textcolor{cPOS}{+15.24} & \textcolor{cPOS}{+14.79} & \textcolor{cPOS}{+5.70} & \textcolor{cPOS}{\textbf{+11.94}} & \textcolor{cPOS}{+0.11} & \textcolor{cNEG}{-4.71} & \textcolor{cNEG}{-12.05} & \textcolor{cNEG}{\textbf{-6.55}} & \textcolor{cNEG}{-15.53} & \textcolor{cNEG}{-14.08} & \textcolor{cNEG}{-13.14} & \textcolor{cNEG}{-12.74} & \textcolor{cNEG}{\textbf{-13.64}} & \textcolor{cNEG}{-7.47} \\
\quad \textcolor{cPOS}{\textit{AwSAM $-$ best prior}} & \textcolor{cPOS}{+12.83} & \textcolor{cPOS}{+12.55} & \textcolor{cPOS}{+13.21} & \textcolor{cPOS}{\textbf{+12.86}} & \textcolor{cPOS}{+11.31} & \textcolor{cPOS}{+12.57} & \textcolor{cPOS}{+12.21} & \textcolor{cPOS}{\textbf{+12.11}} & \textcolor{cPOS}{+13.36} & \textcolor{cPOS}{+14.70} & \textcolor{cPOS}{+14.67} & \textcolor{cPOS}{+12.07} & \textcolor{cPOS}{\textbf{+13.74}} & \textcolor{cPOS}{+13.25} \\
\midrule
\multicolumn{15}{@{}l}{\textbf{\textit{Five shots}}} \\
\quad \textit{class halves} & \textit{97} & \textit{126} & \textit{130} & \textit{353} & \textit{115} & \textit{156} & \textit{198} & \textit{469} & \textit{235} & \textit{334} & \textit{459} & \textit{343} & \textit{1371} & \textit{2193} \\
\quad \textcolor{cREF}{SAM~3, name only} & \textcolor{cREF}{13.95} & \textcolor{cREF}{24.52} & \textcolor{cREF}{34.91} & \textcolor{cREF}{\textbf{25.44}} & \textcolor{cREF}{42.27} & \textcolor{cREF}{54.64} & \textcolor{cREF}{58.77} & \textcolor{cREF}{\textbf{53.35}} & \textcolor{cREF}{66.42} & \textcolor{cREF}{74.26} & \textcolor{cREF}{78.62} & \textcolor{cREF}{84.19} & \textcolor{cREF}{\textbf{76.86}} & \textcolor{cREF}{63.56} \\
\quad \textcolor{cFSS}{$\Delta_{\text{SAM-3}}$ FSS-SAM3} & \textcolor{cPOS}{+18.08} & \textcolor{cPOS}{+7.42} & \textcolor{cNEG}{-2.30} & \textcolor{cPOS}{\textbf{+6.77}} & \textcolor{cNEG}{-7.03} & \textcolor{cNEG}{-16.76} & \textcolor{cNEG}{-20.78} & \textcolor{cNEG}{\textbf{-16.07}} & \textcolor{cNEG}{-24.01} & \textcolor{cNEG}{-22.52} & \textcolor{cNEG}{-22.76} & \textcolor{cNEG}{-16.28} & \textcolor{cNEG}{\textbf{-21.29}} & \textcolor{cNEG}{-15.66} \\
\quad \textcolor{cM2C}{$\Delta_{\text{SAM-3}}$ M2C} & \textcolor{cPOS}{+25.17} & \textcolor{cPOS}{+17.66} & \textcolor{cPOS}{+7.19} & \textcolor{cPOS}{\textbf{+15.87}} & \textcolor{cPOS}{+3.60} & \textcolor{cNEG}{-5.07} & \textcolor{cNEG}{-9.30} & \textcolor{cNEG}{\textbf{-4.73}} & \textcolor{cNEG}{-14.21} & \textcolor{cNEG}{-16.47} & \textcolor{cNEG}{-16.91} & \textcolor{cNEG}{-15.73} & \textcolor{cNEG}{\textbf{-16.05}} & \textcolor{cNEG}{-8.49} \\
\quad \textcolor{cPOSL}{$\Delta_{\text{SAM-3}}$ AwSAM-lite} & \textcolor{cPOS}{+21.96} & \textcolor{cPOS}{+17.63} & \textcolor{cPOS}{+9.30} & \textcolor{cPOS}{\textbf{+15.75}} & \textcolor{cPOS}{+4.37} & \textcolor{cNEG}{-3.27} & \textcolor{cNEG}{-6.46} & \textcolor{cNEG}{\textbf{-2.74}} & \textcolor{cNEG}{-10.46} & \textcolor{cNEG}{-10.72} & \textcolor{cNEG}{-10.22} & \textcolor{cNEG}{-8.16} & \textcolor{cNEG}{\textbf{-9.87}} & \textcolor{cNEG}{-4.22} \\
\quad \textcolor{cPOS}{$\Delta_{\text{SAM-3}}$ AwSAM} & \textcolor{cPOS}{+31.62} & \textcolor{cPOS}{+22.86} & \textcolor{cPOS}{+15.08} & \textcolor{cPOS}{\textbf{+22.40}} & \textcolor{cPOS}{+9.27} & \textcolor{cPOS}{+1.47} & \textcolor{cNEG}{-0.43} & \textcolor{cPOS}{\textbf{+2.58}} & \textcolor{cNEG}{-5.54} & \textcolor{cNEG}{-5.90} & \textcolor{cNEG}{-5.55} & \textcolor{cNEG}{-5.28} & \textcolor{cNEG}{\textbf{-5.57}} & \textcolor{cPOS}{+0.68} \\
\quad \textcolor{cPOS}{\textit{AwSAM $-$ best prior}} & \textcolor{cPOS}{+2.50} & \textcolor{cPOS}{+1.57} & \textcolor{cPOS}{+5.10} & \textcolor{cPOS}{\textbf{+3.13}} & \textcolor{cPOS}{+2.52} & \textcolor{cPOS}{+3.71} & \textcolor{cPOS}{+5.36} & \textcolor{cPOS}{\textbf{+4.11}} & \textcolor{cPOS}{+5.10} & \textcolor{cPOS}{+5.62} & \textcolor{cPOS}{+6.61} & \textcolor{cPOS}{+3.97} & \textcolor{cPOS}{\textbf{+5.45}} & \textcolor{cPOS}{+4.79} \\
\bottomrule
\end{tabular}}
\caption{\textbf{Exemplar alone against the class name, one and five shots.} $\Delta_{\text{SAM-3}}$: each method with the exemplar alone minus name-only SAM~3 on the same class halves. Best prior: the better of FSS-SAM3 and M2C on each class half. Bins and class halves as in Table~\ref{tab:supp-bins-abs}; the five-shot block covers the class halves that have five-shot episodes. Band means (\textbf{bold}) are over class halves.}
\label{tab:supp-bins-delta}
\end{table}

Tables~\ref{tab:supp-bins-abs} and~\ref{tab:supp-bins-delta} report the one-shot values per bin and isolate what the name adds to each method. Without the name, \ours{} leads the best prior by 11.31 to 14.70 mIoU across bins. The name adds far less to \ours{} than to M2C: 2.18 against 12.05 on classes the name fails, and 5.13 against 22.60 on classes it nearly solves. On classes the name fails, it even lowers FSS-SAM3 by 5.72. The exemplar therefore carries most of what the name would add, and \ours{} without the name matches M2C with it (54.98 against 55.02).

\subsection{How Many Exemplars Overtake the Name}
\label{app:vocab-shots}

\begin{figure}[!htbp]
\centering
\includegraphics[width=\linewidth]{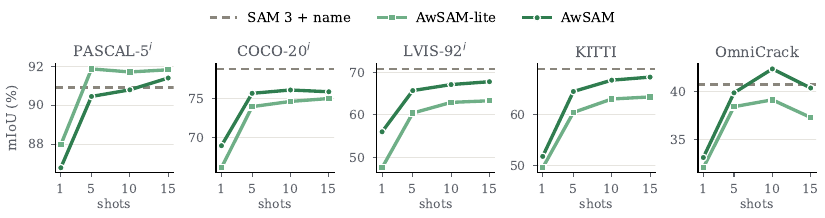}
\caption{\textbf{Exemplars against the class name.} mIoU of \ours{} and \ours{}-lite with 1, 5, 10 and 15 supports on the five benchmarks where name-only SAM~3 (dashed) beats one-shot \ours{}. Values in Table~\ref{tab:supp-shots}.}
\label{fig:supp-shots}
\end{figure}

On five benchmarks, name-only SAM~3 beats one-shot \ours{}: PASCAL-5$^i$, COCO-20$^i$, LVIS-92$^i$, KITTI and OmniCrack (Figure~\ref{fig:supp-shots}, Table~\ref{tab:supp-shots}). More exemplars close most of this gap. \ours{} trails the name by 4.1 to 17.2 points at one shot and by at most 3.0 at its best shot count, and it overtakes the name on PASCAL-5$^i$ ($+0.48$) and OmniCrack ($+1.62$). Most of the gain comes from the first five exemplars. The localization tokens matter most where the name is strongest: at fifteen exemplars \ours{}-lite trails the name by 7.5 points on LVIS-92$^i$ and 5.5 on KITTI, against 3.0 and 1.6 for \ours{}. PASCAL-5$^i$ is the exception, where \ours{}-lite leads at every shot count. Per fold, \ours{} beats the name on 4 of 35 folds at one shot and 14 at fifteen, including 9 of the 16 OmniCrack datasets.

\begin{table}[!htbp]
\centering
\scriptsize
\setlength{\tabcolsep}{4pt}
\renewcommand{\arraystretch}{1.08}
\begin{tabular}{@{}lrlrrrrrr@{}}
\toprule
Benchmark & SAM~3, name only & Method & 1 & 5 & 10 & 15 & $\Delta_{\text{SAM-3}}$, best & Folds won \\
\midrule
\multirow{2}{*}{PASCAL-5$^i$} & \multirow{2}{*}{\textcolor{cREF}{90.92}} & \textcolor{cPOSL}{AwSAM-lite} & \textcolor{cPOSL}{87.97} & \textcolor{cPOSL}{\textbf{91.87}} & \textcolor{cPOSL}{\textbf{91.71}} & \textcolor{cPOSL}{\textbf{91.82}} & \textcolor{cPOS}{+0.95} (5) & 1/4 \\
 &  & \textcolor{cPOS}{AwSAM} & \textcolor{cPOS}{86.79} & \textcolor{cPOS}{90.45} & \textcolor{cPOS}{90.79} & \textcolor{cPOS}{\textbf{91.40}} & \textcolor{cPOS}{+0.48} (15) & 2/4 \\
\cmidrule(l){3-9}
\multirow{2}{*}{COCO-20$^i$} & \multirow{2}{*}{\textcolor{cREF}{78.81}} & \textcolor{cPOSL}{AwSAM-lite} & \textcolor{cPOSL}{66.12} & \textcolor{cPOSL}{73.96} & \textcolor{cPOSL}{74.63} & \textcolor{cPOSL}{75.01} & \textcolor{cNEG}{-3.80} (15) & 0/4 \\
 &  & \textcolor{cPOS}{AwSAM} & \textcolor{cPOS}{68.95} & \textcolor{cPOS}{75.67} & \textcolor{cPOS}{76.10} & \textcolor{cPOS}{75.87} & \textcolor{cNEG}{-2.71} (10) & 1/4 \\
\cmidrule(l){3-9}
\multirow{2}{*}{LVIS-92$^i$} & \multirow{2}{*}{\textcolor{cREF}{70.80}} & \textcolor{cPOSL}{AwSAM-lite} & \textcolor{cPOSL}{47.59} & \textcolor{cPOSL}{60.43} & \textcolor{cPOSL}{62.94} & \textcolor{cPOSL}{63.32} & \textcolor{cNEG}{-7.48} (15) & 0/10 \\
 &  & \textcolor{cPOS}{AwSAM} & \textcolor{cPOS}{56.03} & \textcolor{cPOS}{65.71} & \textcolor{cPOS}{67.12} & \textcolor{cPOS}{67.80} & \textcolor{cNEG}{-3.00} (15) & 2/10 \\
\cmidrule(l){3-9}
\multirow{2}{*}{KITTI} & \multirow{2}{*}{\textcolor{cREF}{68.96}} & \textcolor{cPOSL}{AwSAM-lite} & \textcolor{cPOSL}{49.51} & \textcolor{cPOSL}{60.39} & \textcolor{cPOSL}{63.04} & \textcolor{cPOSL}{63.44} & \textcolor{cNEG}{-5.51} (15) & 0/1 \\
 &  & \textcolor{cPOS}{AwSAM} & \textcolor{cPOS}{51.74} & \textcolor{cPOS}{64.51} & \textcolor{cPOS}{66.74} & \textcolor{cPOS}{67.34} & \textcolor{cNEG}{-1.61} (15) & 0/1 \\
\cmidrule(l){3-9}
\multirow{2}{*}{OmniCrack} & \multirow{2}{*}{\textcolor{cREF}{40.74}} & \textcolor{cPOSL}{AwSAM-lite} & \textcolor{cPOSL}{32.04} & \textcolor{cPOSL}{38.41} & \textcolor{cPOSL}{39.13} & \textcolor{cPOSL}{37.28} & \textcolor{cNEG}{-1.61} (10) & 4/16 \\
 &  & \textcolor{cPOS}{AwSAM} & \textcolor{cPOS}{33.10} & \textcolor{cPOS}{39.85} & \textcolor{cPOS}{\textbf{42.35}} & \textcolor{cPOS}{40.36} & \textcolor{cPOS}{+1.62} (10) & 9/16 \\
\bottomrule
\end{tabular}
\caption{\textbf{How many exemplars overtake the class name?} mIoU over all folds with 1, 5, 10 and 15 supports on the five benchmarks where name-only SAM~3 beats one-shot \ours{}; \textbf{bold} marks a score above name-only SAM~3. $\Delta_{\text{SAM-3}}$, best: the best of the four shot counts minus name-only SAM~3, with that shot count in parentheses.}
\label{tab:supp-shots}
\end{table}

\section{Qualitative Results}
\label{app:Qualitative Results}

\begin{figure}[p]
\centering
\includegraphics[width=\linewidth,height=0.9\textheight,keepaspectratio]{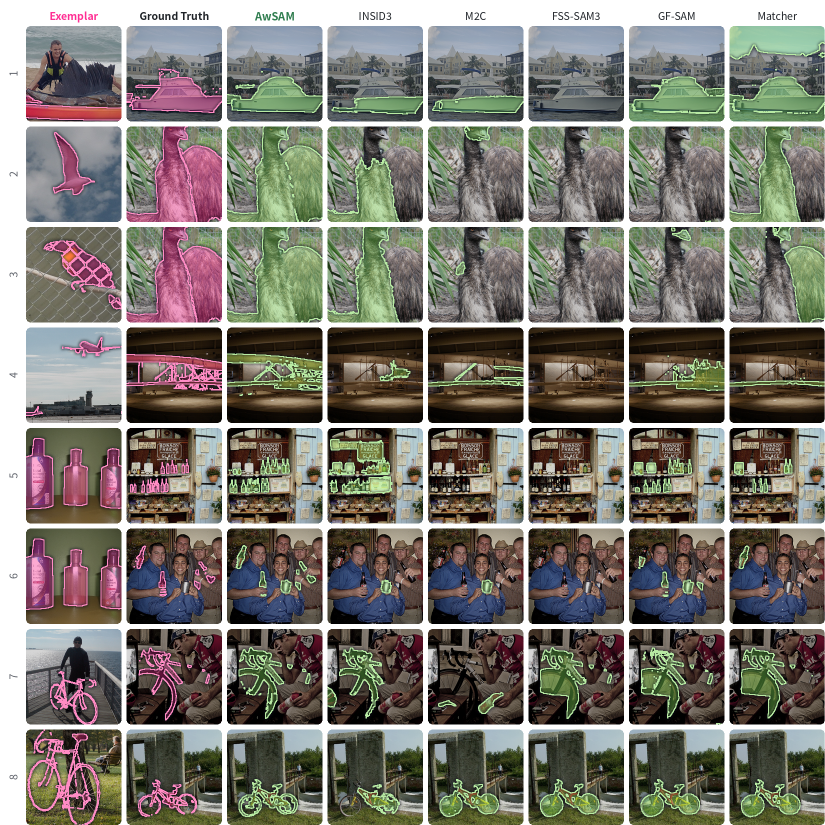}
\caption{\textbf{PASCAL-5$^i$, one shot.} Exemplar and ground truth in pink, predictions in green.}
\label{fig:supp-qual-pascal5i}
\end{figure}

\begin{figure}[p]
\centering
\includegraphics[width=\linewidth,height=0.9\textheight,keepaspectratio]{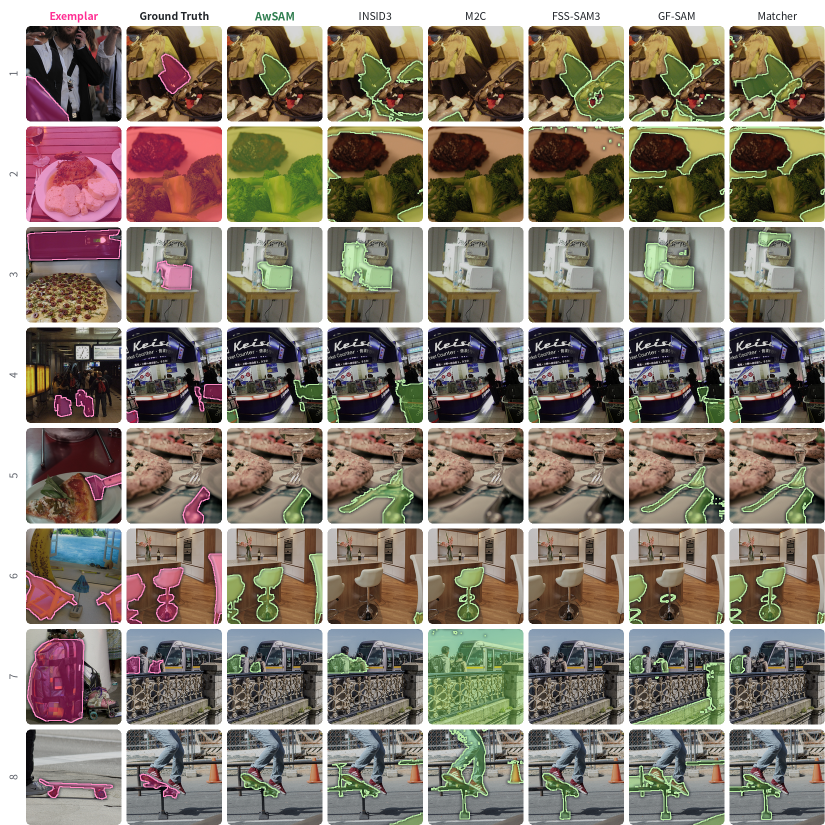}
\caption{\textbf{COCO-20$^i$, one shot.} Exemplar and ground truth in pink, predictions in green.}
\label{fig:supp-qual-coco20i}
\end{figure}

\begin{figure}[p]
\centering
\includegraphics[width=\linewidth,height=0.9\textheight,keepaspectratio]{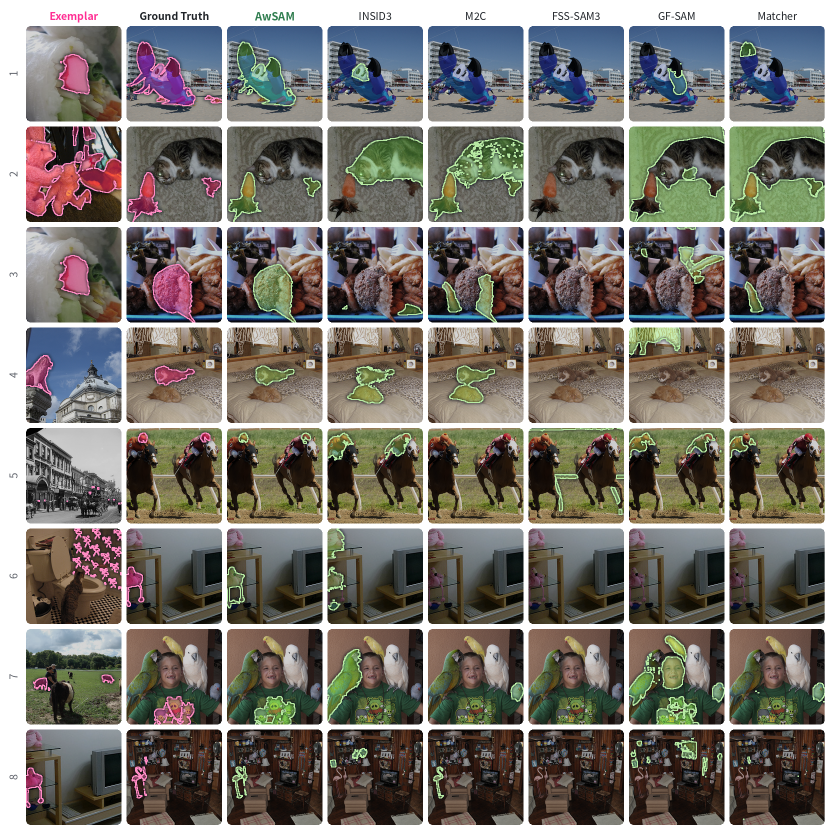}
\caption{\textbf{LVIS-92$^i$, one shot.} Exemplar and ground truth in pink, predictions in green.}
\label{fig:supp-qual-lvis92i}
\end{figure}

\begin{figure}[p]
\centering
\includegraphics[width=\linewidth,height=0.9\textheight,keepaspectratio]{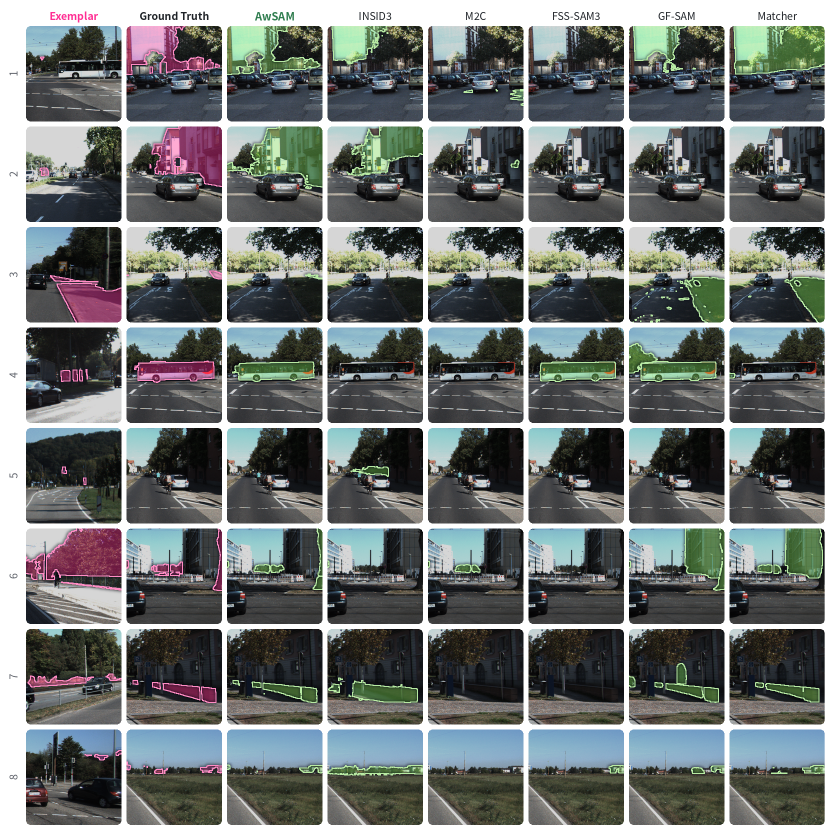}
\caption{\textbf{KITTI, one shot.} Exemplar and ground truth in pink, predictions in green.}
\label{fig:supp-qual-kitti}
\end{figure}

\begin{figure}[p]
\centering
\includegraphics[width=\linewidth,height=0.9\textheight,keepaspectratio]{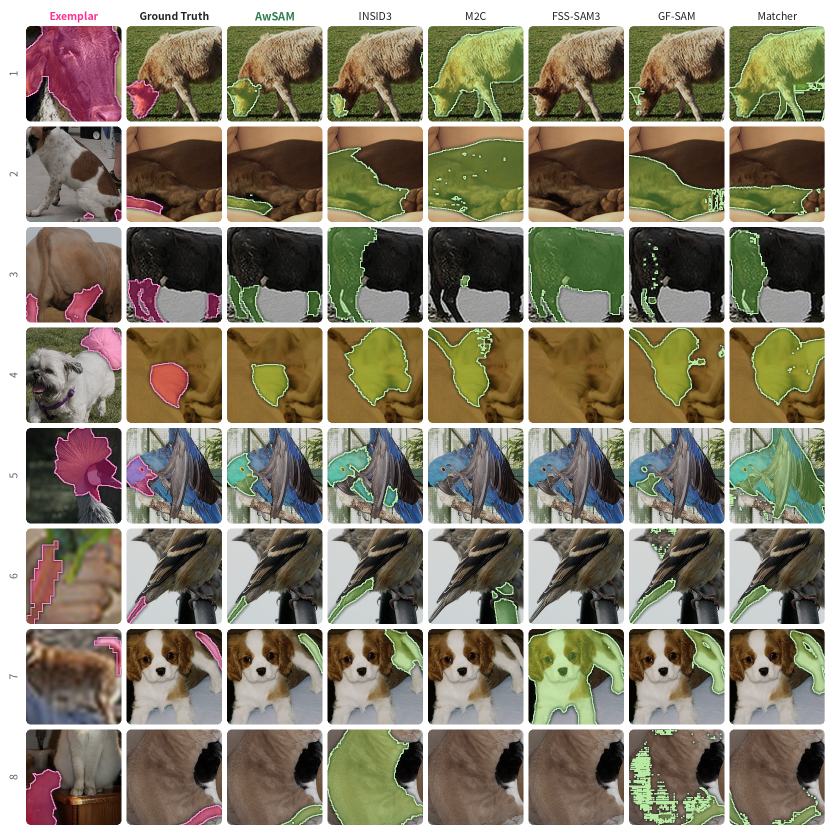}
\caption{\textbf{PASCAL-Part, one shot.} Exemplar and ground truth in pink, predictions in green.}
\label{fig:supp-qual-pascal_part}
\end{figure}

\begin{figure}[p]
\centering
\includegraphics[width=\linewidth,height=0.9\textheight,keepaspectratio]{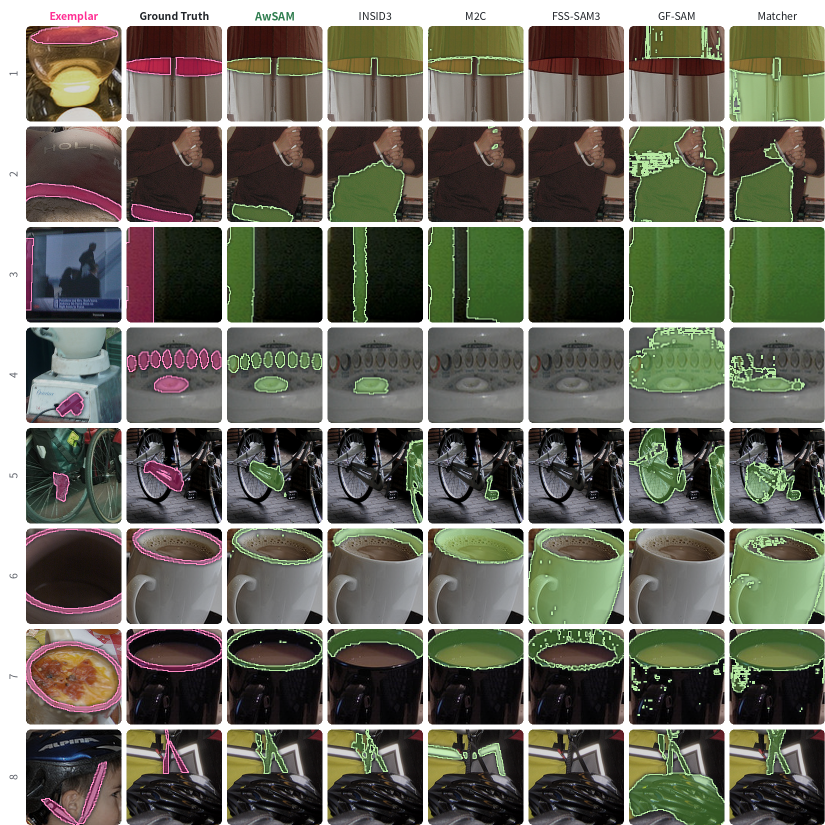}
\caption{\textbf{PACO-Part, one shot.} Exemplar and ground truth in pink, predictions in green.}
\label{fig:supp-qual-paco_part}
\end{figure}

\begin{figure}[p]
\centering
\includegraphics[width=\linewidth,height=0.9\textheight,keepaspectratio]{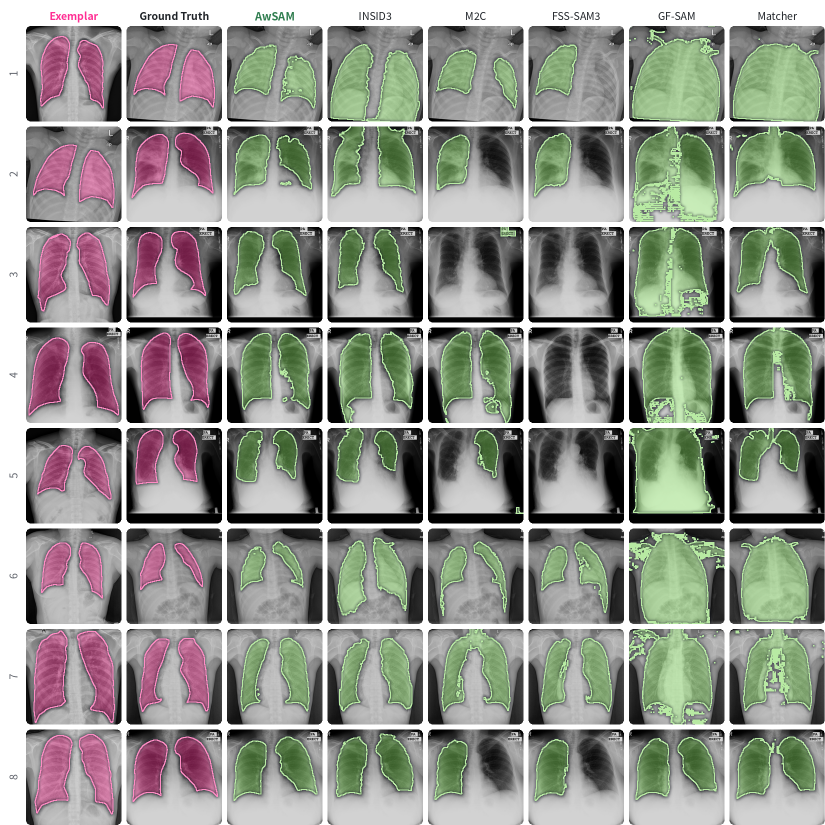}
\caption{\textbf{Chest X-ray, one shot.} Exemplar and ground truth in pink, predictions in green.}
\label{fig:supp-qual-chestxray}
\end{figure}

\begin{figure}[p]
\centering
\includegraphics[width=\linewidth,height=0.9\textheight,keepaspectratio]{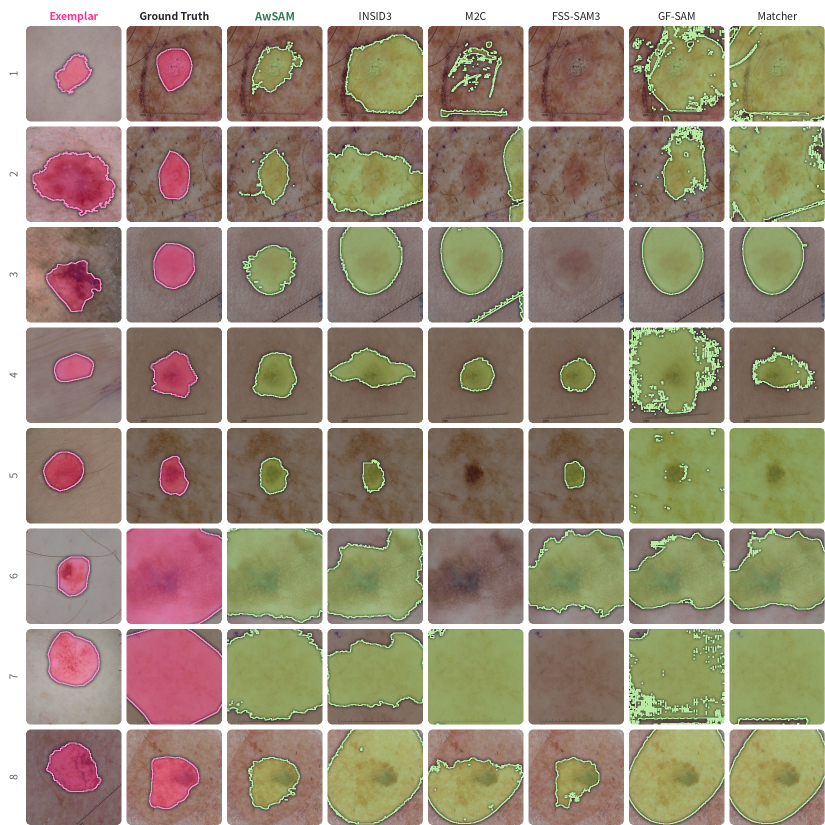}
\caption{\textbf{ISIC, one shot.} Exemplar and ground truth in pink, predictions in green.}
\label{fig:supp-qual-isic}
\end{figure}

\begin{figure}[p]
\centering
\includegraphics[width=\linewidth,height=0.9\textheight,keepaspectratio]{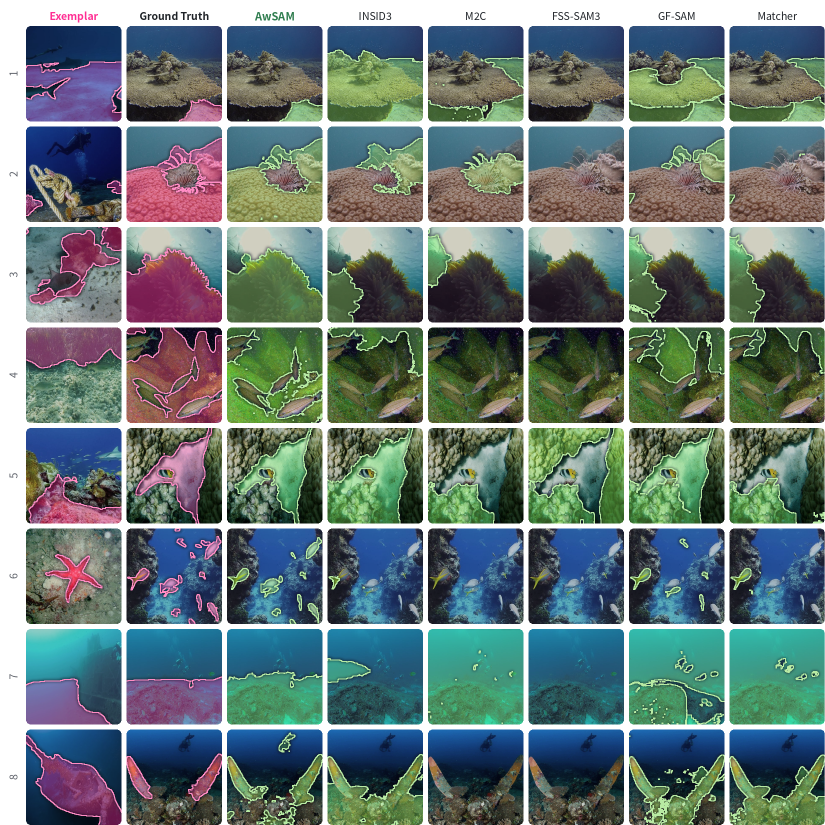}
\caption{\textbf{SUIM, one shot.} Exemplar and ground truth in pink, predictions in green.}
\label{fig:supp-qual-suim}
\end{figure}

\begin{figure}[p]
\centering
\includegraphics[width=\linewidth,height=0.9\textheight,keepaspectratio]{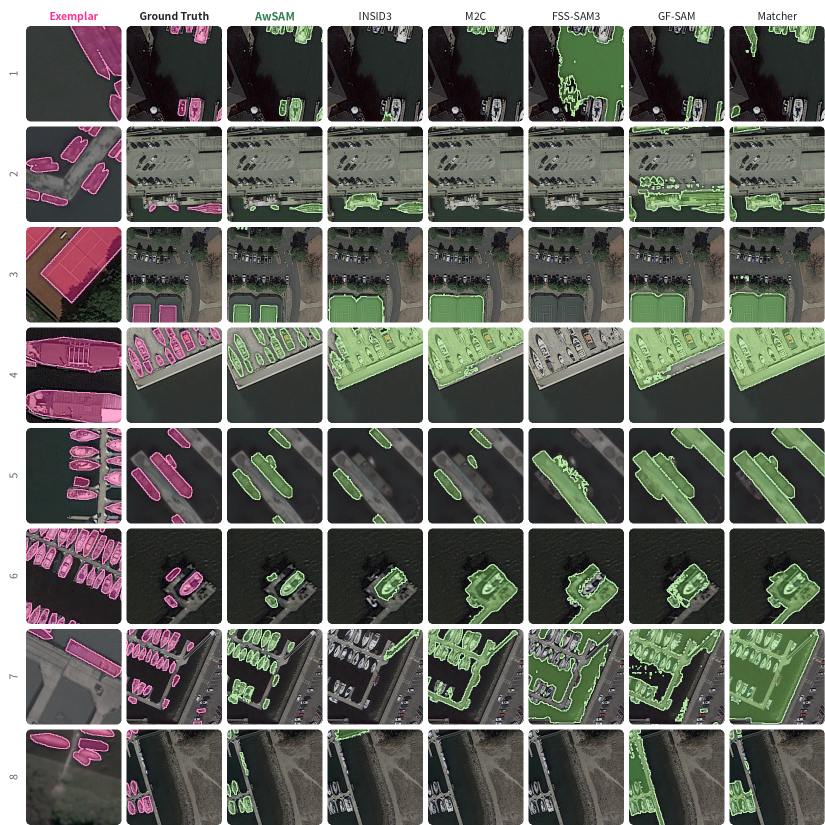}
\caption{\textbf{iSAID, one shot.} Exemplar and ground truth in pink, predictions in green.}
\label{fig:supp-qual-isaid}
\end{figure}

\begin{figure}[p]
\centering
\includegraphics[width=\linewidth,height=0.9\textheight,keepaspectratio]{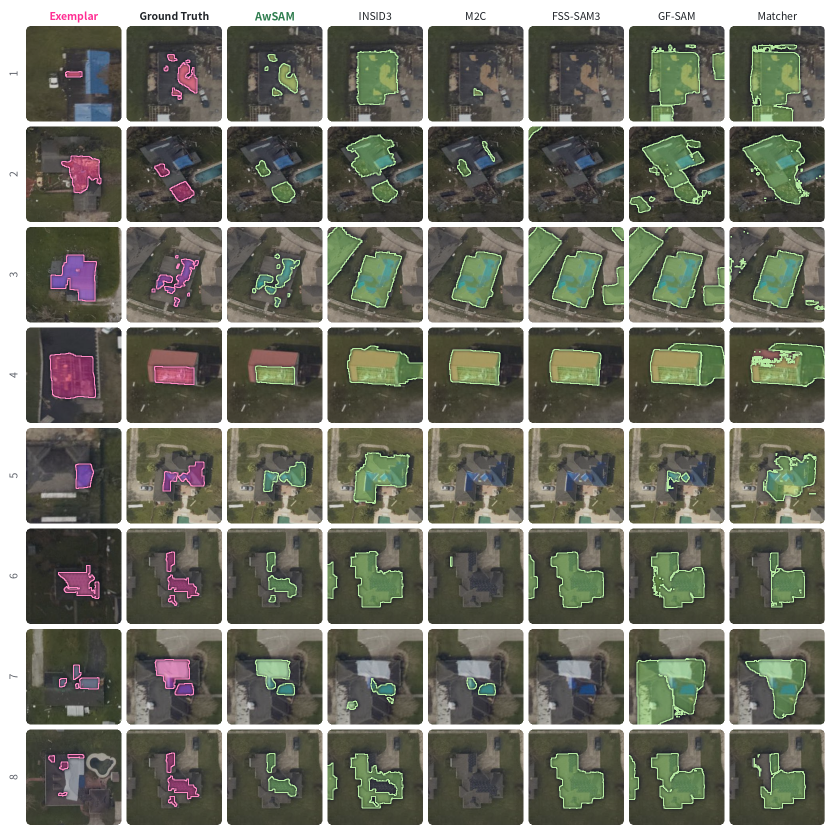}
\caption{\textbf{RSDD, one shot.} Exemplar and ground truth in pink, predictions in green.}
\label{fig:supp-qual-nehri}
\end{figure}

\begin{figure}[p]
\centering
\includegraphics[width=\linewidth,height=0.9\textheight,keepaspectratio]{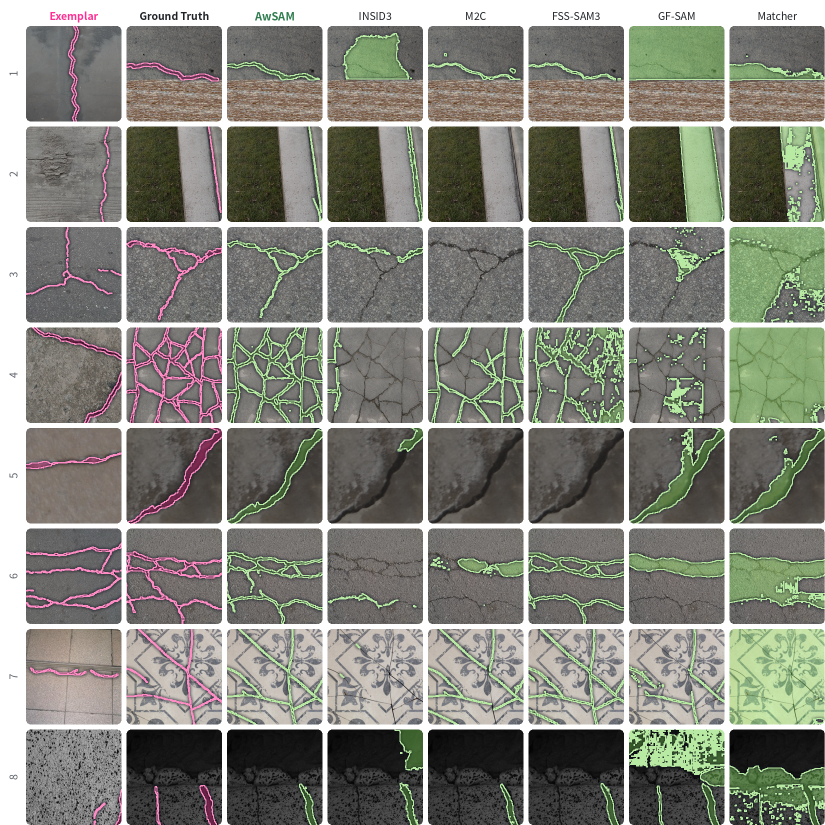}
\caption{\textbf{OmniCrack (BCL), one shot.} Exemplar and ground truth in pink, predictions in green.}
\label{fig:supp-qual-omnicrack}
\end{figure}

Figures~\ref{fig:supp-qual-pascal5i}--\ref{fig:supp-qual-omnicrack} show eight one-shot episodes per benchmark across prior FSS methods. Four observations across shown examples. First, when the support marks an object part, prior methods often segment the whole object, such as a sheep instead of its face or a dog instead of its ear (PASCAL-Part), and the full roof instead of the damaged region (RSDD). Second, predictions often overextend beyond the target, covering surrounding skin in ISIC (rows) or pavement around cracks in OmniCrack. Third, FSS-SAM3 frequently produces empty masks, including several cases in PASCAL-Part and LVIS-92$^i$. Fourth, large appearance differences between support and query, such as a flying bird versus a closeup shot of a bird or a single bottle versus a shelf of small bottles, challenge prior methods. In contrast, \ours{} mostly recovers the intended support-defined concept.

\bibliography{refs}
\bibliographystyle{iclr2027_conference}